\documentclass[11pt,a4paper]{article}
\ifdefined\pdfminorversion\pdfminorversion=7\relax\fi

\usepackage[T1]{fontenc}
\usepackage{lmodern}
\usepackage[margin=25mm,headheight=14pt]{geometry}
\usepackage{microtype}
\usepackage{amsmath,amssymb}
\usepackage{booktabs,tabularx,array,longtable}
\usepackage{graphicx}
\usepackage{float}
\usepackage{flafter,placeins}
\usepackage{xcolor}
\usepackage{tikz}
\usetikzlibrary{arrows.meta,positioning}
\usepackage{pgfplots}
\pgfplotsset{compat=1.18}
\usepackage[numbers,sort&compress]{natbib}
\usepackage{fontawesome5}
\usepackage{fancyhdr}

\makeatletter
\long\def\report@tablecaption#1#2{%
  \par
  \begingroup
    \normalsize
    \parindent\z@
    \parskip\z@
    \leftskip\z@
    \rightskip\z@
    \parfillskip\z@ plus 1fil
    \noindent#1: #2\strut\par
  \endgroup
  \vskip6pt
}
\AddToHook{env/table/begin}{\let\@makecaption\report@tablecaption}
\AddToHook{env/table*/begin}{\let\@makecaption\report@tablecaption}
\makeatother

\definecolor{linkblue}{HTML}{214E7B}
\definecolor{reportnavy}{HTML}{17345B}
\definecolor{reportgray}{HTML}{5B6573}
\definecolor{draftbrown}{HTML}{784420}

\usepackage[
  colorlinks=true,
  allcolors=linkblue,
  bookmarksdepth=2
]{hyperref}

\newcommand{\model}{Lattice}
\newcommand{\mini}{\model-tiny}
\newcommand{\mt}{\model{}-MT}

\newsavebox{\latticebrandreference}
\newcommand{\latticebrandtitle}{%
  \begingroup
  \sbox{\latticebrandreference}{\model{}}%
  \raisebox{-4pt}[\ht\latticebrandreference][\dp\latticebrandreference]{%
    \kern-2.3875bp%
    \includegraphics[height=42pt]{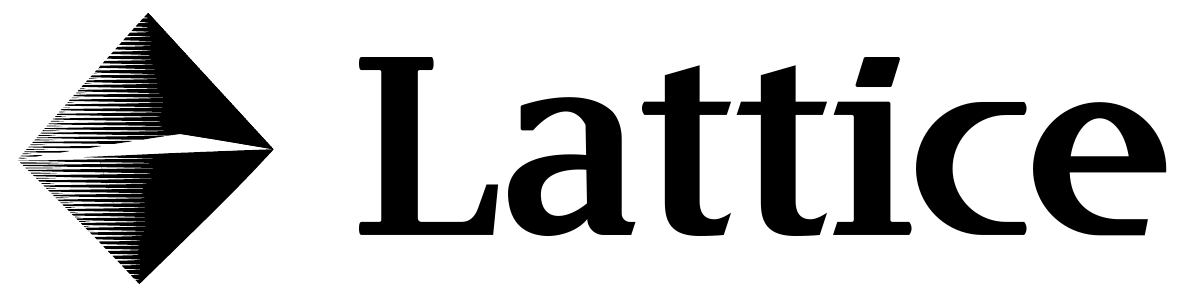}%
    \kern2.3875bp}%
  \endgroup
}
\newcommand{\latticebrandheader}{%
  \begingroup\small
  \sbox{\latticebrandreference}{\model{}}%
  \raisebox{-1pt}[\ht\latticebrandreference][\dp\latticebrandreference]{%
    \includegraphics[height=12pt]{figures/brand/lattice-lockup-black-selectable.pdf}}%
  \endgroup
}

\newcommand{\hficon}{\raisebox{-0.15em}{\includegraphics[height=1em]{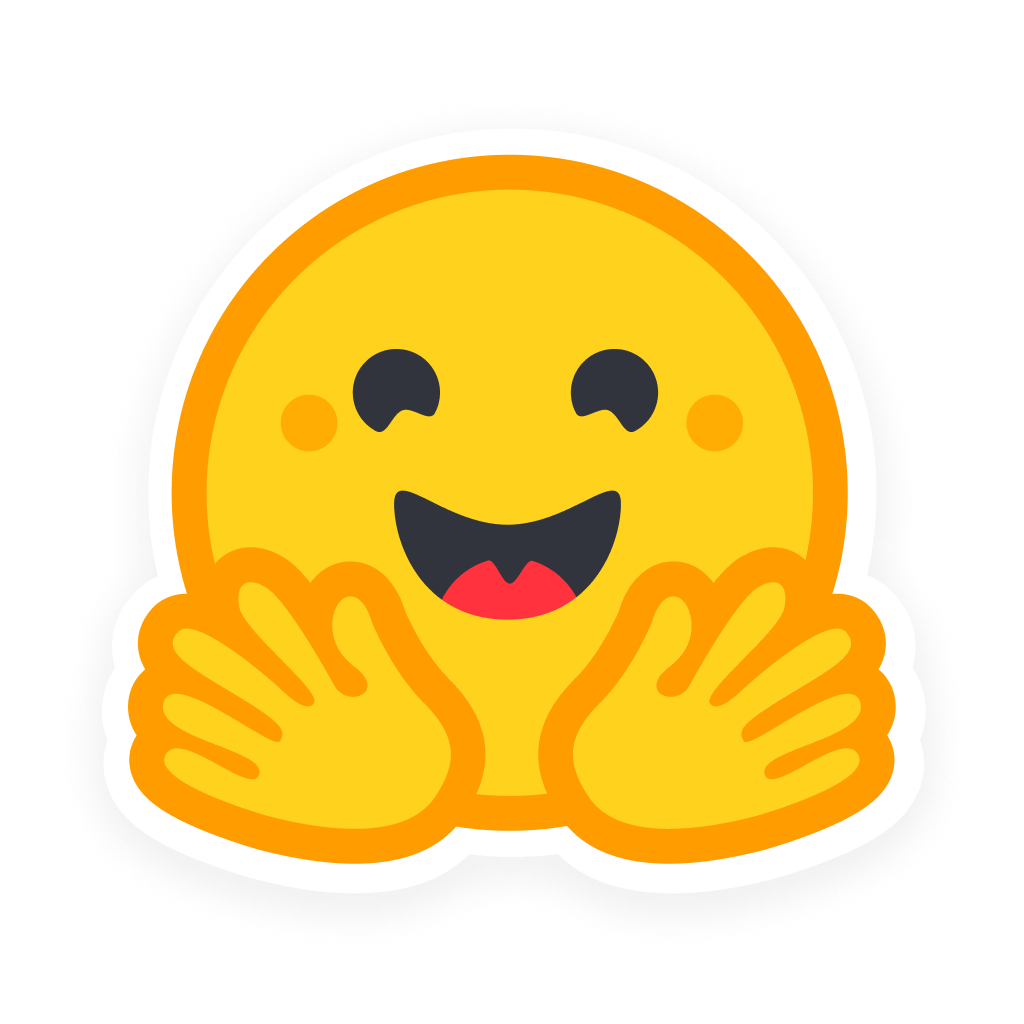}}}

\newcommand{\reportsubtitle}{%
  From Tabular Foundation Models to
  General-Purpose Predictive Systems%
}

\newcommand{\latticereportsubtitle}{%
  \begingroup
  \sbox{\latticebrandreference}{\reportsubtitle}%
  \raisebox{-4bp}[\ht\latticebrandreference][\dp\latticebrandreference]{%
    \includegraphics{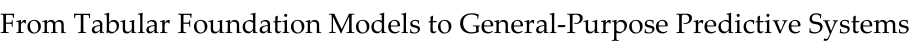}}%
  \endgroup
}

\hypersetup{
  pdftitle={Lattice: From Tabular Foundation Models to General-Purpose Predictive Systems}
}

\newcommand{\ctx}{\mathcal D_{\mathrm{ctx}}}
\newcommand{\qry}{\mathcal D_{\mathrm{query}}}
\newcommand{\preds}{\widehat{\mathcal Y}_{\mathrm{query}}}

\begin{document}

\thispagestyle{empty}
\vspace*{-41pt}
{
  \centering
  {\fontsize{36}{40}\selectfont\bfseries\latticebrandtitle\par}
  \vspace{6pt}
  {\fontsize{14}{17}\selectfont\latticereportsubtitle\par}
  \vspace{10pt}
  {\fontsize{10}{13.2}\selectfont
    \mbox{Si-Yang Liu},\enspace \mbox{Hao-Run Cai},\enspace \mbox{Yi-Chen Zhu},\enspace \mbox{Wei-Xiang Mao},\enspace \mbox{Guo Yu},\\
    \mbox{Zhen Xu},\enspace \mbox{Heng-Zhuang Li},\enspace \mbox{Guannan Lai},\enspace \mbox{Di-Fei Song},\enspace \mbox{Yu-Sheng Li},\\
    \mbox{Zi-Rong Li},\enspace \mbox{Hong-Lin Ren},\enspace \mbox{Jin-Hao Sheng},\enspace \mbox{Shao-De Dong},\enspace \mbox{Zhanli Li},\\
    \mbox{An-Yang Ji},\enspace \mbox{De-Chuan Zhan},\enspace \mbox{Lan-Zhe Guo},\enspace \mbox{Jun-Peng Jiang},\enspace \mbox{Han-Jia Ye}\par}
  \vspace{6pt}
  {\small\sffamily
    \textcolor{reportgray}{Lattice Team, Nanjing University}%
    \quad\textcolor{black!30}{\textbar}\quad
    \href{https://github.com/hachure-ai/Lattice}{\faGithub\;GitHub}%
    \quad
    \href{https://huggingface.co/hachure-ai/Lattice}{\hficon\;Hugging Face}\par}
}

\begin{center}
\setlength{\fboxsep}{8pt}
\fcolorbox{linkblue!55}{linkblue!4}{%
  \begin{minipage}{0.94\linewidth}
  \small\textbf{Abstract.}
Large-scale pretraining has enabled foundation models to acquire transferable generative capabilities. Complementing content generation, prediction aims to infer unknown outcomes from observed data and constitutes a fundamental capability of intelligent systems. In this work, we present \model{}, a family of tabular foundation models designed to serve as the predictive core of general-purpose predictive systems. 
Through large-scale synthetic pretraining, \model{} acquires transferable predictive capabilities and adapts to new tasks via in-context learning without fine-tuning.
We develop classification and regression models at two scales, with approximately 10M and 38M parameters. Extensive evaluations on TabArena, TALENT, BeyondArena, and TabBench-Bio demonstrate that \model{} outperforms strong task-specific tabular learning methods and achieves competitive performance against other tabular foundation models of comparable size, while offering favorable trade-offs between predictive accuracy and inference efficiency. We further extend \model{} to native multi-output prediction through \mt{}, which shares computation across targets to substantially reduce inference costs while maintaining competitive predictive quality. Pretrained solely on synthetic tabular tasks, \model{} also transfers directly to frozen image and audio embeddings for few-shot classification without modality-specific training. To extend these predictive capabilities to broader applications, we introduce the \emph{Predictive Harness}, which maps domain-specific problems to a unified context--query prediction interface and converts predictions into application-specific outputs or decisions. We demonstrate its effectiveness in robotic manipulation, game-based decision making, EEG decoding, SAT solver selection, causal effect estimation, and black-box optimization. Together, these results demonstrate the reusability of pretrained predictive capabilities across target structures, input modalities, and application domains, providing a foundation for general-purpose predictive systems.\looseness=-1
  \end{minipage}%
}
\end{center}

\noindent\begin{minipage}{\textwidth}
\vspace{-5pt}
{\centering
\begin{minipage}[t]{0.45\textwidth}
  \centering\includegraphics[width=\linewidth]{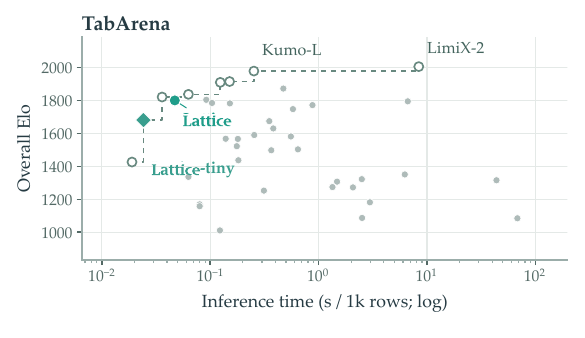}
\end{minipage}\hspace{0.01\textwidth}
\begin{minipage}[t]{0.45\textwidth}
  \centering\includegraphics[width=\linewidth]{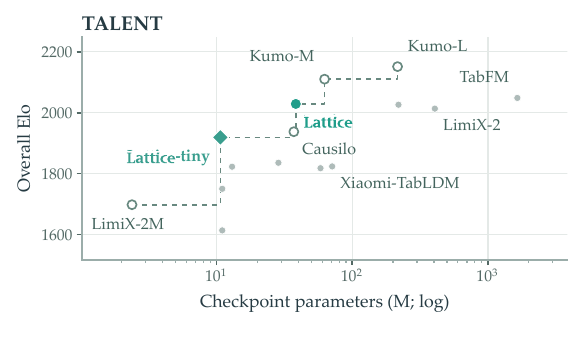}
\end{minipage}
\par\vspace{-5pt}
\includegraphics[width=0.8\textwidth]{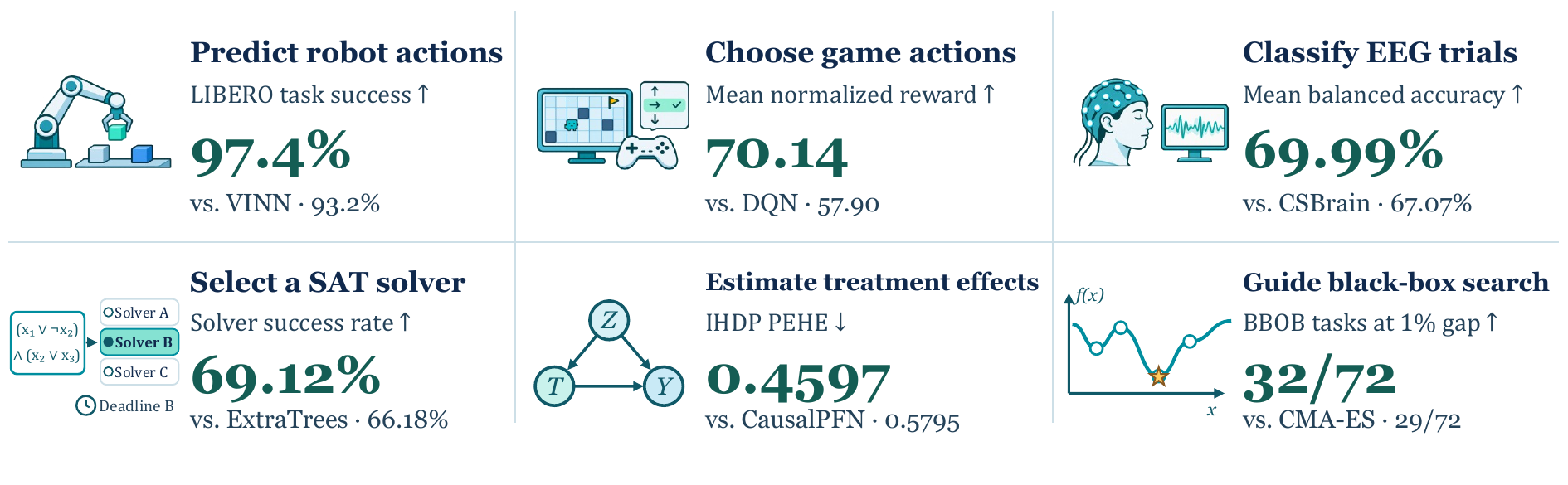}
\par}
\vspace{2pt}
\refstepcounter{figure}\label{fig:homepage-overview}
{\footnotesize\noindent\textbf{Figure~\thefigure.}
  \textbf{Overview of \model{} across benchmarks and predictive applications.} Top: Overall Elo versus inference time on TabArena and model parameters on TALENT. Dashed lines indicate the Pareto frontiers of the displayed models.  Bottom: Six applications of the Predictive Harness with representative performance comparisons. From left to right, the upper row shows robotic manipulation using our model to predict motion and gripper states, game-based decision making from predicted action returns, and EEG decoding from predicted class probabilities. The lower row shows SAT solver selection from predicted success probabilities, causal effect estimation from treatment-conditioned outcome predictions, and black-box optimization from predicted objective values. \looseness=-1
  \par}
\end{minipage}\par

\clearpage

\setcounter{tocdepth}{1}

\clearpage

\section{Introduction}
\label{sec:intro}

Large-scale pretraining has fundamentally transformed machine learning, enabling models to acquire transferable capabilities that can be reused across diverse tasks. This paradigm has been particularly successful in generative foundation models, supporting applications such as text generation~\citep{radford2019gpt2}, code generation~\citep{chen2021codex}, and image synthesis~\citep{rombach2022latent}, as well as adaptation to new tasks through instructions~\citep{ouyang2022instruct} and in-context examples~\citep{brown2020}. Complementing content generation, \emph{prediction} constitutes another fundamental capability of intelligent systems, aiming to infer unknown outcomes from observed data. Fundamental discriminative tasks such as classification and regression lie at the core of prediction, arising in applications including visual recognition~\citep{radford2021clip}, forecasting~\citep{ansari2024chronos}, and scientific prediction~\citep{jumper2021alphafold}. Predictive capabilities can further support more complex procedures such as optimization~\citep{muller2023pfns4bo} and decision making~\citep{chen2021decision}. These predictive tasks often require accurate estimates, efficient adaptation to new problems, and effective use of limited data and computational resources. This motivates a central question: \emph{Can large-scale pretraining enable foundation models to acquire reusable predictive capabilities across heterogeneous data, tasks, and application domains?}

Tabular data provide a natural starting point for investigating this question. Tabular datasets exhibit substantial variation in feature semantics, data types, dimensionalities, distributions, and prediction objectives, posing considerable challenges for learning transferable predictive mechanisms~\citep{grinsztajn2022tabular,mcelfresh2023tabzilla,jiang2026tabularsurvey}. More importantly, the tabular formulation provides a general abstraction of supervised prediction, in which observations are represented by feature vectors and targets specify the quantities to be predicted. Such a formulation is not restricted to conventional tabular data: embeddings extracted from diverse modalities can also be treated as tabular representations. Furthermore, predictive components of complex real-world problems can be formulated as tabular prediction tasks through appropriate feature and target construction.

Recent tabular foundation models (TFMs), including TabPFN~\citep{hollmann2023tabpfn,hollmann2025}, TabICL~\citep{qu2025,qu2026},  LimiX~\citep{zhang2025limix}, and Kumo Tabular~\citep{kumo2026technical}, have demonstrated the effectiveness of large-scale pretraining and in-context learning (ICL) for transferable prediction. By conditioning on labeled examples, these models adapt to new datasets without task-specific parameter updates. Building on this paradigm, we investigate how to develop accurate and efficient tabular foundation models as reusable predictive cores for \textit{general-purpose predictive systems}.

In this work, we present \model{}, a family of tabular foundation models designed to serve as the predictive core of general-purpose predictive systems. We develop two model scales, \model{} and \mini{}, with approximately 38M and 10M parameters, respectively, and dedicated classification and regression checkpoints. \model{} combines value-based and distribution-aware feature encoding, interleaved column--row representation learning, and dataset-level ICL with gated attention and block attention residuals. Through large-scale pretraining on synthetic tasks generated by graph-based structural causal models, it learns reusable predictive relationships that can be adapted to new tasks through labeled context.

\begin{figure}[t]
  \centering
  \includegraphics[width=\linewidth]{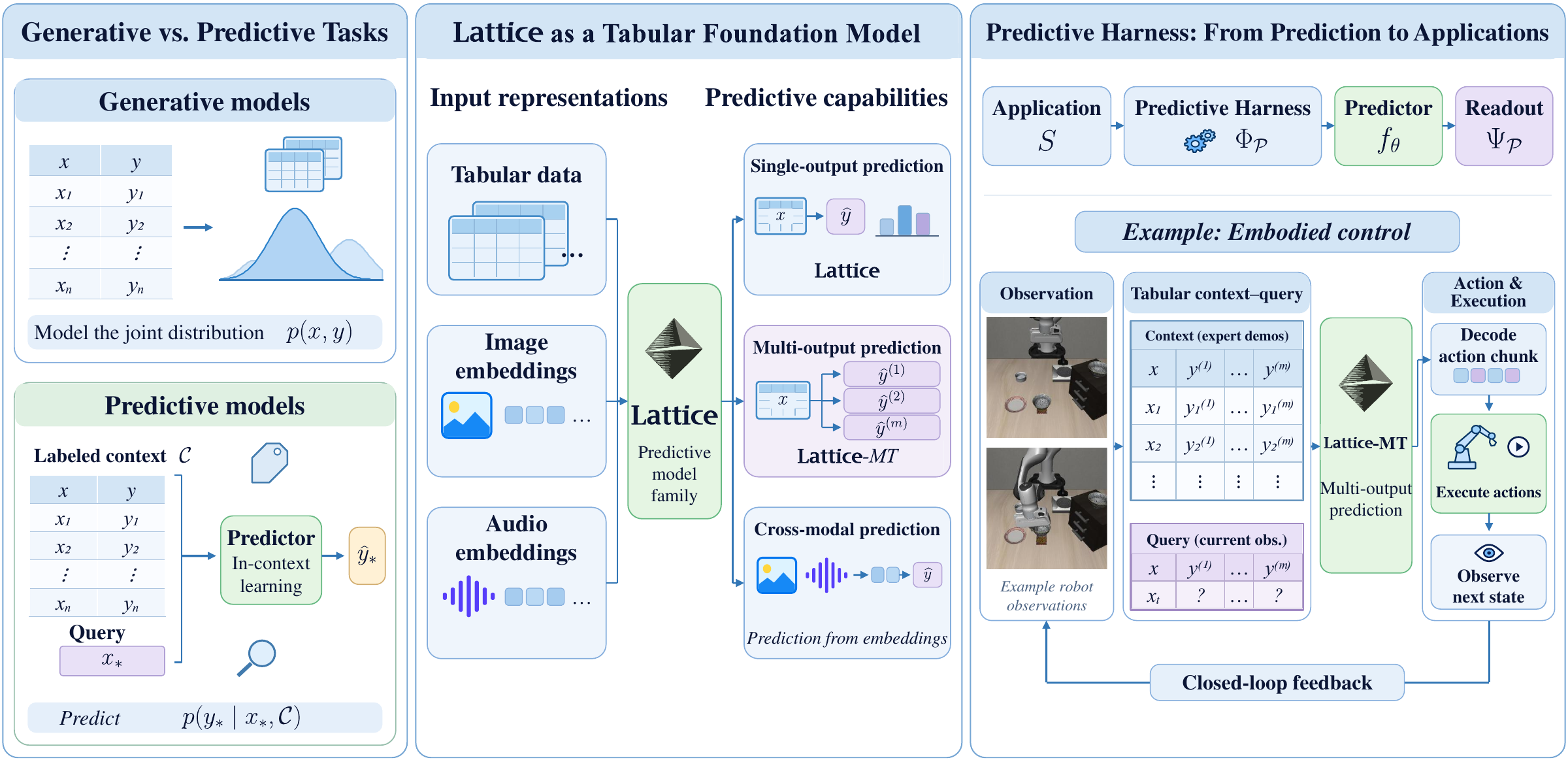}
  \caption{
    From tabular foundation models to general-purpose predictive systems.
    The left panel illustrates joint-distribution modeling as one generative
    approach, while predictive models can estimate a target conditioned on
    the input and labeled context.
    \model{} supports single-output prediction, with \mt{} extending the
    interface to multiple targets. The same interface accepts tabular, image,
    and audio representations. For robot control, the Predictive Harness
    builds labeled context from expert demonstrations and a query from
    the current observation. \mt{} predicts motion and gripper targets,
    which the harness decodes into an action chunk. Executing that chunk
    produces the next observation.
  }
  \label{fig:intro-prediction-overview}
\end{figure}

On TabArena~\citep{erickson2025}, TALENT~\citep{liu2024talent}, and BeyondArena~\citep{beyondarena2026}, we evaluate predictive performance across diverse datasets, parameter budgets, and split structures. Both \model{} and \model{}-tiny outperform several tabular foundation models of comparable or larger size, demonstrating favorable trade-offs between predictive accuracy and computational efficiency. \model{} outperforms tuned and ensembled CatBoost on 48 of 51 TabArena datasets and CatBoost on 233 of 262 TALENT datasets, achieving a median dataset-level relative RMSE reduction of 8.12\% on TALENT regression datasets. On TabBench-Bio~\citep{kreuer_tabbench_bio_2026}, \model{} achieves the highest overall normalized score (0.918) among the evaluated tabular foundation models (Section~\ref{sec:tabular-eval}).

Real-world predictive problems may involve multiple related targets, inputs originating from different modalities, and application-specific procedures that turn predictions into decisions. Building on \model{} as the predictive core, we address these requirements through three complementary directions: native multi-output prediction, prediction from multimodal representations, and a unified \emph{Predictive Harness} that connects domain-specific problems to a common context--query prediction interface. Figure~\ref{fig:intro-prediction-overview} illustrates the resulting framework.

\paragraph{Prediction across target structures.}
Many real-world predictive tasks involve multiple, potentially related targets~\citep{spyromitros2016mtr,ma2018mmoe}, such as continuous motion commands and discrete gripper states in robotic manipulation. Joint modeling can exploit shared information across related targets~\citep{caruana1997multitask}, and has recently been explored in tabular in-context learning~\citep{cureton2026tabpfnmt}. However, applying single-output foundation models independently to each target incurs redundant computation and limits explicit interactions across targets. To address these challenges, we extend \model{} to native multi-output prediction through \mt{}. Its architecture shares row representations and cross-row attention while maintaining target-specific predictive states, enabling joint prediction of categorical and continuous targets. A unified synthetic pretraining framework exposes the model to diverse target dependencies, while flexible target grouping balances predictive quality and computational cost. Across 25 multi-dimensional classification and 18 multi-target regression datasets, \mt{} achieves higher mean classification scores and lower mean regression error than joint multi-task baselines. On multi-target regression, predicting all targets jointly achieves comparable predictive quality to target-wise Kumo-Tabular-Small in approximately one-fifth of the recorded workflow time (Section~\ref{sec:multi-eval}).

\paragraph{Prediction across input representations.}
The predictive capabilities of \model{} extend beyond conventional tabular data to representations of other modalities, including images and audio. By directly applying its pretrained classifier to frozen image and audio embeddings, \model{} performs few-shot classification across different modalities and representation encoders, adapting through labeled context without additional training. Across six image and audio encoder panels, \model{} consistently outperforms linear probing and nearest class means at 4, 8, and 16 shots, demonstrating the transferability of predictive mechanisms learned entirely from synthetic tabular tasks (Section~\ref{sec:embedding-eval}).

\paragraph{Prediction across application domains.}
Real-world applications often involve complex observations and task-specific decision-making procedures that go beyond standard tabular prediction. To extend the predictive capabilities of \model{} to such settings, we introduce the \emph{Predictive Harness}, which connects diverse application domains to a unified context--query prediction interface. Through \emph{tabularization}, application-specific observations and objectives are transformed into tabular prediction tasks by constructing appropriate features and targets and organizing labeled context and queries. A task-specific readout then converts model predictions into domain-specific outputs or decisions. We demonstrate the effectiveness of this framework across diverse applications, including robotic manipulation through action prediction~\citep{pari2022vinn}, causal effect estimation through treatment-conditioned outcome prediction~\citep{kunzel2019metalearners}, EEG decoding through trial classification~\citep{lawhern2018eegnet}, SAT solver selection through deadline-success prediction~\citep{xu2008satzilla}, game-based decision making through future return prediction~\citep{mnih2013dqn}, and black-box optimization through surrogate prediction~\citep{muller2023pfns4bo} (Section~\ref{sec:extensions}).

Together, these contributions advance \model{} from a strong tabular predictive foundation toward a versatile family of pretrained predictors. By extending prediction across target structures, input representations, and application domains, we demonstrate how reusable predictive capabilities can form the foundation of general-purpose predictive systems.

\section{Predictive Foundation Model}
\label{sec:single}

\subsection{Problem Formulation and Preliminaries}
\label{sec:notation}

\paragraph{Predictive Tasks.}
We consider a general supervised prediction task $\mathcal{T}$, defined by an input feature space $\mathcal{X}_{\mathcal{T}}$ and a target space $\mathcal{Y}_{\mathcal{T}}$. Each observation consists of a feature vector $x_i \in \mathcal{X}_{\mathcal{T}}$ and its corresponding target $y_i \in \mathcal{Y}_{\mathcal{T}}$. The feature vector may consist of native tabular features or embeddings extracted from complex objects. The input space is characterized by a task-specific feature schema with $d$ numerical or categorical features. Different tasks may have different feature schemas, data distributions, and prediction objectives.

To accommodate both single-output and multi-output prediction, we define the target space as \looseness=-1
\begin{equation}
    \mathcal{Y}_{\mathcal{T}} = \prod_{j=1}^{m} \mathcal{Y}_j,
\end{equation}
where $m$ denotes the number of prediction targets and each $\mathcal{Y}_j$ is either a categorical space $\{1,\ldots,K_j\}$ for classification or $\mathbb{R}$ for regression. We denote the target schema by $\delta=(\delta_1,\ldots,\delta_m)$, specifying the type and metadata of each target. The single-output and multi-output settings correspond to $m=1$ and $m>1$, respectively.

For a given task $\mathcal{T}$, let
\begin{equation}
    \mathcal{D}_{\mathrm{ctx}}=\{(x_i,y_i)\}_{i=1}^{n},
    \qquad
    \mathcal{D}_{\mathrm{query}}=\{x_{n+r}\}_{r=1}^{q},
    \label{eq:request}
\end{equation}
denote the labeled context set and the query set, respectively. The two sets share the same task-specific feature schema, while the targets of query samples are unknown during prediction. Each query can be processed independently given the same labeled context, although multiple queries can be grouped together for batched inference. The goal is to learn a generalizable mapping $g_{\mathcal{T}}:\mathcal{X}_{\mathcal{T}}\rightarrow\mathcal{Y}_{\mathcal{T}}$ from $\mathcal{D}_{\mathrm{ctx}}$ and use it to predict the targets of unseen query samples, denoted by $\hat{Y}_{\mathrm{query}}$.

\paragraph{Foundation Models for Predictive Tasks.}
Rather than learning a separate predictive mapping for each task, foundation models aim to acquire reusable predictive capabilities through large-scale pretraining across diverse tasks. In-context learning (ICL) adapts predictions to a new task through examples provided at inference time~\citep{brown2020}. Prior-data fitted networks train on tasks sampled from a prior to approximate posterior predictions~\citep{muller2022pfn}. In this work, we use labeled context for in-context prediction.

Given a pretrained model $f_\theta$ with fixed parameters $\theta$, the predictions for the query samples are obtained as
\begin{equation}
    \hat{Y}_{\mathrm{query}} =
    f_\theta(\mathcal{D}_{\mathrm{ctx}},
    \mathcal{D}_{\mathrm{query}};\delta).
    \label{eq:prediction}
\end{equation}
The pretrained parameters $\theta$ remain fixed during downstream inference, allowing the same model to adapt to heterogeneous predictive tasks through different labeled contexts rather than task-specific parameter updates.

\paragraph{Unified Predictive Interface.}
The formulation above provides a basic abstraction of predictive tasks, in which labeled observations and query samples are represented through feature--target pairs. Standard tabular prediction directly follows this formulation, whereas more general real-world tasks may involve complex observations, heterogeneous prediction objectives, and application-specific decision-making procedures. To reuse pretrained predictive capabilities across such tasks, a general-purpose predictive system needs to connect application-specific inputs and outputs to a common predictive interface.

Let $\mathcal{P}$ denote an application problem and $\mathcal{S}$ represent the observations and task state available at the time of prediction. We introduce the \emph{Predictive Harness} to connect the application problem to the pretrained predictor. A task-specific transformation $\Phi_{\mathcal{P}}$ constructs a predictive request:
\begin{equation}
    (\mathcal{D}_{\mathrm{ctx}}, \mathcal{D}_{\mathrm{query}}, \delta)
    = \Phi_{\mathcal{P}}(\mathcal{S}).
\end{equation}
The resulting request is processed by a compatible pretrained predictor $f_\theta$, and its predictions are converted into an application-specific output through $\Psi_{\mathcal{P}}$:
\begin{equation}
    \hat{Y}_{\mathrm{query}}
    = f_\theta(\mathcal{D}_{\mathrm{ctx}},
    \mathcal{D}_{\mathrm{query}};\delta),
    \qquad
    a_{\mathcal{P}}
    = \Psi_{\mathcal{P}}(\hat{Y}_{\mathrm{query}};\mathcal{S}).
\end{equation}

For standard tabular prediction, the context, query, and target schema are directly available, and the model predictions can be used as task outputs. For more complex applications, $\Phi_{\mathcal{P}}$ may involve feature extraction, data organization, or predictive request construction, while $\Psi_{\mathcal{P}}$ may perform prediction aggregation, output transformation, or downstream decision making.

For example, in EEG decoding, $\Phi_{\mathcal{P}}$ extracts feature representations from EEG trials and constructs a labeled context from previously observed trials and a query from the trial to be decoded. The pretrained predictor estimates class probabilities, which $\Psi_{\mathcal{P}}$ aggregates when multiple feature views are available to determine the final trial-level prediction. For sequential applications such as black-box optimization and interactive decision making, the state $\mathcal{S}$ can be updated with newly acquired observations, allowing repeated predictions without updating the pretrained predictor.

\subsection{Model Architecture}
\label{sec:single-architecture}

\begin{figure}[!htb]
  \centering
  \vspace{-5mm}
  \includegraphics[width=150mm]{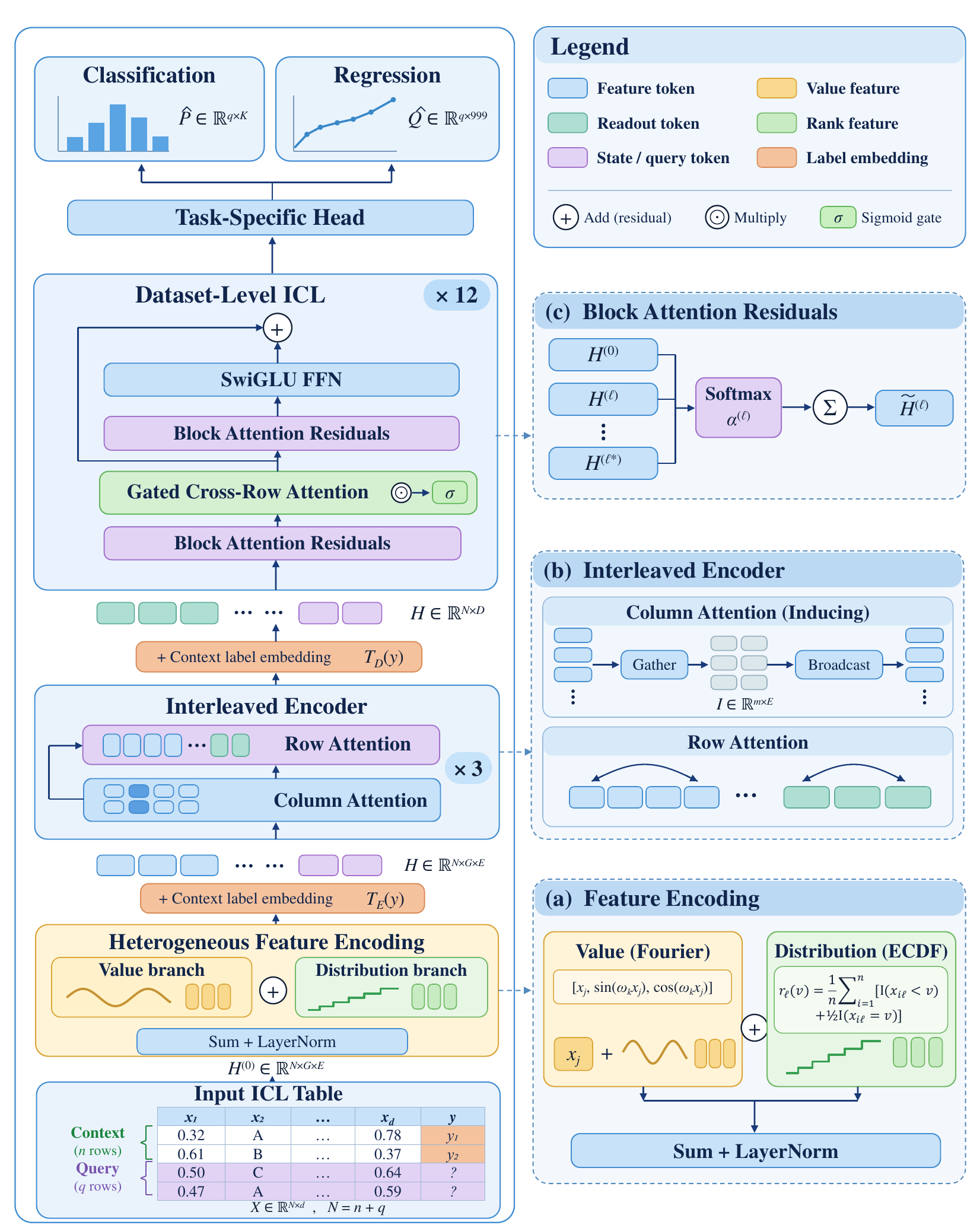}
  \vspace{-3mm}
  \caption{
    Overview of the single-output Lattice architecture. Lattice consists of heterogeneous feature encoding, interleaved table encoding, dataset-level in-context learning, and a task-specific prediction head. (a) Value-based Fourier encoding and distribution-aware ECDF encoding. (b) Interleaved column-wise inducing attention and row-wise attention. (c) Block attention residuals for adaptive information aggregation across depth. Lattice and Lattice-tiny use three and two column–row encoding rounds, respectively.
  }
  \label{fig:single}
\end{figure}

We develop \model{} to perform in-context prediction on heterogeneous tabular datasets with varying feature schemas, data types, and sample sizes. As illustrated in Figure~\ref{fig:single}, \model{} processes a table of labeled context rows and unlabeled query rows through four main components: (i) heterogeneous feature encoding, which combines value-based and distribution-aware representations; (ii) an interleaved table encoder, which constructs contextualized row representations through column-wise and row-wise attention; (iii) a dataset-level ICL module, which performs context-conditioned prediction using gated cross-row attention and block attention residuals; and (iv) a task-specific prediction head for classification or regression. Observed context labels are incorporated at both the feature-token and row-representation levels.

Given the context and query sets in Section~\ref{sec:notation}, we construct a preprocessed feature matrix $X\in\mathbb R^{N\times d}$, where $N=n+q$ and $d$ denotes the number of input features. We use $E$ for the feature-token dimension, $G$ for the number of feature groups, $c$ for the number of learned row readout tokens, and $D=cE$ for the dimension of the resulting row representations. Tensor shapes below omit batch and padding dimensions.

\paragraph{Heterogeneous Feature Encoding.}
As illustrated in Figure~\ref{fig:single}(a), we combine value-based Fourier encoding~\citep{tancik2020fourier} with distribution-aware empirical cumulative distribution function (ECDF) encoding. Periodic numerical feature embeddings have also been studied in tabular deep learning~\citep{gorishniy2022numerical}. Given $d$ input features, we construct $G=d$ feature groups through circular shifts, where each group contains three feature positions. Let $\ell_{g,a}$ denote the feature-column index at position $a\in\{1,2,3\}$ of group $g$.

For a preprocessed scalar value $v$ of type $\tau$ at group position $a$, the value-based encoding is
\begin{equation}
  \phi_{\tau,a}(v)
  =
  \left[
    v,\;
    \sin(v\boldsymbol{\omega}_{\tau,a}),\;
    \cos(v\boldsymbol{\omega}_{\tau,a})
  \right]
  \in\mathbb R^{65},
  \label{eq:value-encoding}
\end{equation}
where $\boldsymbol{\omega}_{\tau,a}\in\mathbb R^{32}$ contains learnable frequencies. Numerical and categorical features use separate frequency parameters and projections, with projection parameters shared across feature groups for the same type.

To capture the relative position of a feature value within its dataset, we additionally employ a context-based ECDF encoding, following TabPFN-3.5 \citep{tabpfn35}. For a value $v$ in feature column $\ell$, its midrank is
\begin{equation}
  r_\ell(v)
  =
  \frac{1}{n}
  \sum_{i=1}^{n}
  \left[
    \mathbb I(x_{i\ell}<v)
    +
    \frac12\mathbb I(x_{i\ell}=v)
  \right],
  \label{eq:ecdf-midrank}
\end{equation}
where $\mathbb I(\cdot)$ is the indicator function. The reference distribution uses only context samples, and the same mapping is applied to context and query values. Tied values receive half weight. Ranks are clamped to the midranks at the minimum and maximum context values, yielding $\bar r_\ell(v)$.

Each clamped rank is encoded using four fixed Fourier frequencies:
\begin{equation}
  \psi(\bar r)
  =
  \left[
    \sin(\pi k\bar r)
  \right]_{k=1}^{4}
  \mathbin{\Vert}
  \left[
    \cos(\pi k\bar r)
  \right]_{k=1}^{4}
  \in\mathbb R^8,
  \label{eq:rank-encoding}
\end{equation}
where $\Vert$ denotes concatenation. For each feature group, the three value encodings are projected and summed, while their rank encodings are concatenated into a $24$-dimensional vector and projected through a shared rank projection:
\begin{equation}
\begin{aligned}
  \mathbf h_{ig}^{(0)}
  =
  \operatorname{LN}\Bigg(
    &\sum_{a=1}^{3}
    W_{\tau_{g,a}}^{\mathrm{val}}
    \phi_{\tau_{g,a},a}(x_{i,\ell_{g,a}})
    \\
    &+
    W^{\mathrm{rank}}
    \left[
      \psi(\bar r_{\ell_{g,1}}(x_{i,\ell_{g,1}}))
      \mathbin{\Vert}
      \cdots
      \mathbin{\Vert}
      \psi(\bar r_{\ell_{g,3}}(x_{i,\ell_{g,3}}))
    \right]
  \Bigg),
\end{aligned}
\label{eq:unified-feature-encoding}
\end{equation}
where $\tau_{g,a}$ denotes the feature type at position $a$ of group $g$. The value projection $W_\tau^{\mathrm{val}}\in\mathbb R^{E\times65}$ is shared across feature groups of the same type, while the rank projection $W^{\mathrm{rank}}\in\mathbb R^{E\times24}$ is shared across all feature groups regardless of type. The resulting feature tensor is $H^{(0)}\in\mathbb R^{N\times G\times E}$.

\paragraph{Target-Aware Interleaved Table Encoding.}
To incorporate task-specific supervision, we introduce a label embedding map $T_E$ that maps observed context labels into $\mathbb{R}^E$. The resulting label embeddings are added to the corresponding feature-group tokens in each context row. Classification labels are represented through one-hot vectors, while regression targets are embedded from continuous values. Query rows receive no label embeddings.

The table encoder then alternates column-wise and row-wise attention, which is also used by Causilo~\citep{cho2026causilo} and Kumo Tabular~\citep{kumo2026technical}. In each column block, tokens belonging to the same feature group interact across samples through a two-stage inducing attention mechanism related to induced set attention~\citep{lee2019set}. Specifically, $I=128$ learned inducing queries first attend to the $n$ context tokens, producing table-dependent inducing states. All $N$ sample tokens subsequently attend to these states, allowing information aggregation across samples without constructing a full $N\times N$ attention matrix.

Each row block models interactions among the $G$ feature-group tokens within a sample, together with $c$ learned readout tokens. Intermediate row blocks apply self-attention with rotary positional embeddings~\citep{su2021roformer} and propagate both updated feature tokens and readout states to the next encoding round. This interleaving allows later column blocks to aggregate representations that already incorporate cross-feature interactions.

In the final row block, the readout tokens attend to the feature and readout states. Their outputs are concatenated to construct the representation of sample $i$:
\begin{equation}
  \mathbf h_i
  =
  \operatorname{Concat}
  \left(
    \mathbf h_{i,1}^{\mathrm{read}},
    \ldots,
    \mathbf h_{i,c}^{\mathrm{read}}
  \right)
  \in\mathbb R^D,
  \qquad D=cE.
  \label{eq:row-representation}
\end{equation}
The resulting row representations form $H\in\mathbb R^{N\times D}$ and are passed to the dataset-level ICL module.\looseness=-1

\paragraph{Dataset-Level In-Context Learning.}
Before dataset-level ICL, a separately parameterized label embedding map $T_D$ maps observed context targets into $\mathbb{R}^D$. These embeddings are added to the corresponding context row representations, while query row representations remain unchanged. The resulting sequence is processed by $L_{\mathrm{ICL}}$ Transformer blocks, where all $N$ samples serve as attention queries and only the $n$ context samples provide keys and values. Each attention head therefore computes an $N \times n$ attention-score matrix.

The cross-row attention incorporates query/key RMS normalization~\citep{zhang2019rmsnorm} and query-aware scalable softmax \citep{qu2026}, which adjusts projected queries according to their representations and the number of source tokens. In addition, each attention head employs a query-dependent sigmoid gate~\citep{qiu2025gatedattention} that modulates its output before the final attention projection, as in TabSwift~\citep{liu2026tabswift} and Retro~\cite{cai2026retro}.  \looseness=-1

\noindent\textit{Block Attention Residuals.}
As illustrated in Figure~\ref{fig:single}(c), the ICL module incorporates block attention residuals \citep{attnres2026,xiaomi2026tabldm,cai2026retro}. Rather than relying solely on sequential residual updates, the model adaptively combines the initial representation, contributions from completed blocks, and the current partial block contribution through learned depth-wise attention weights.

Separate depth-wise aggregation mechanisms are applied to the attention and feed-forward sublayers. Each attention-residual block contains one Transformer layer, and the resulting ICL stack combines cross-row information exchange with adaptive aggregation across depth. The blocks employ pre-normalization and SwiGLU~\citep{shazeer2020glu} feed-forward transformations, with a feed-forward hidden dimension of $2D$. The regression configuration omits the additive LayerNorm~\citep{ba2016layernorm} bias. \looseness=-1 %

\paragraph{Prediction Heads and Model Configurations.}
The final ICL representations of the $q$ query samples are passed to task-specific decoders, each consisting of a $D\!\to\!2D$ projection, GELU~\citep{hendrycks2016gelu} activation, and output projection.

For classification, the model produces ten logit coordinates and applies softmax over the $K_1$ active classes.
For regression, the model predicts $999$ quantiles at probability levels $\alpha_k=k/1000$, for $k=1,\ldots,999$. The quantile estimates are sorted at inference to enforce monotonicity and can be returned directly or aggregated into point predictions. The inference wrapper restores the original target scale using context-derived normalization statistics.

We develop two model configurations, \model{} and \mini{}, both using a feature-token dimension of $E=128$, eight attention heads, and twelve ICL blocks. \model{} employs three interleaved column–row rounds with four readout tokens, yielding $D=512$, while \mini{} uses two rounds with two readout tokens, yielding $D=256$. Dedicated classification and regression models are pretrained at each scale, with approximately 38M parameters for \model{} and 10M parameters for \mini{}. %

\subsection{Synthetic Prior}
\label{sec:single-prior}

\begin{figure}[!htbp]
  \centering
  \includegraphics[width=\linewidth]{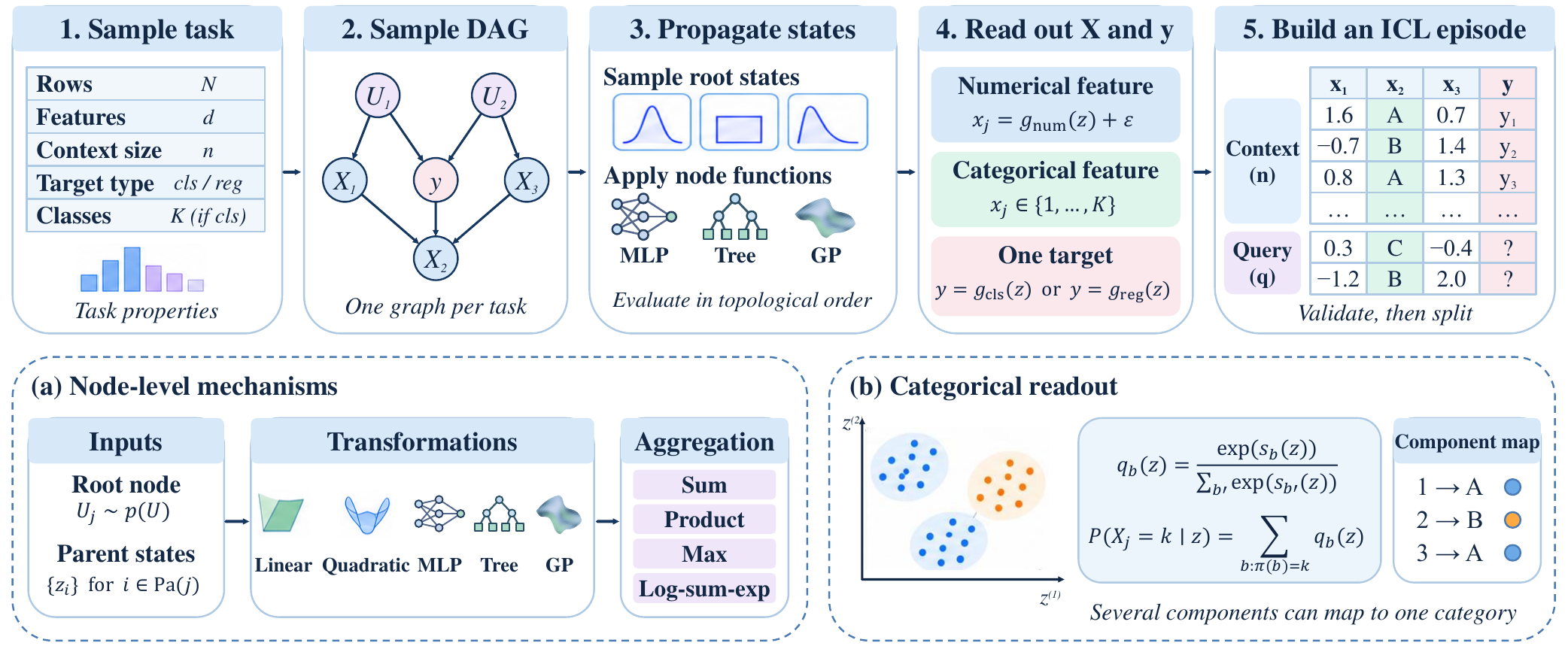}
  \caption{
    Overview of the Graph-SCM synthetic prior for pretraining.
    Each synthetic task samples dataset properties and a directed acyclic graph with diverse structural mechanisms. The graph is evaluated in topological order to generate latent representations, which are converted into numerical and categorical features and a prediction target. After validity checks, the resulting table is divided into labeled context and query samples for in-context learning.
    The lower panels illustrate representative node-level transformations and the categorical readout mechanism, where multiple latent components can map to the same observed category.
    The implemented node aggregation operators are sum, product, maximum, and log-sum-exp.
    Graph structures and mechanisms vary across tasks but remain shared across observations within each task.
  }
  \label{fig:synthetic-prior}
\end{figure}

Large-scale pretraining requires a diverse distribution of predictive tasks that enables the model to learn transferable relationships rather than dataset-specific patterns. To this end, we pretrain \model{} on synthetic supervised tasks generated online using a graph-based structural causal model (Graph-SCM) prior, related to the synthetic task generator of TabICLv2 \citep{qu2026}. Each sampled task defines a new data-generating process, while all observations within the task share the same structural mechanisms. By exposing the model to diverse feature schemas, data distributions, and predictive relationships, the prior provides a foundation for learning in-context prediction across previously unseen datasets.

As illustrated in Figure~\ref{fig:synthetic-prior}, the generation process consists of five stages: sampling task properties, constructing a directed acyclic graph (DAG), propagating latent representations through structural mechanisms, extracting observed features and targets, and constructing synthetic in-context learning episodes.

\paragraph{Graph-SCM Task Generation.}
For each synthetic task, the generator first samples dataset properties, including the number of observations $N$, context size $n$, feature dimensionality $d$, numerical and categorical feature types, and target specification. Classification tasks sample a categorical target with a specified number of classes, whereas regression tasks use a continuous target.\looseness=-1

A DAG is then sampled to define the dependencies among latent variables, observed features, and the prediction target. The graph generator uses randomly sampled structural parameters to produce diverse connectivity patterns, including Cauchy-distributed effects that control edge probabilities. When the structural validity filter is enabled, graphs are resampled if the selected feature and target readouts have no common ancestor, avoiding tasks without a shared structural source of dependence.

Given the sampled graph, root nodes generate initial latent representations from randomly sampled distributions. Non-root nodes are evaluated in topological order using structural functions drawn from a heterogeneous function family, including linear and quadratic transformations, multilayer perceptrons, tree-based functions, and Gaussian process approximations.

Depending on the sampled mechanism, a node may jointly transform the concatenated representations of its parents or transform individual parent representations before aggregating them. These operations allow the prior to generate diverse linear and nonlinear dependencies. The graph topology, node functions, and their parameters are resampled across tasks but remain fixed across observations within each task.

\paragraph{Heterogeneous Feature and Target Readout.}
After propagating representations through the graph, selected node states are converted into observed numerical and categorical features and the prediction target. Numerical converters extract continuous values from latent representations, while categorical converters assign discrete codes through component-based mappings. The resulting feature columns may depend on shared latent ancestors or interconnected structural mechanisms, producing varying degrees of statistical dependence.

For categorical features, we employ a flexible component-based assignment mechanism. Given a latent representation $\mathbf z$, the converter computes scores $\{s_b(\mathbf z)\}_{b=1}^{M}$ over $M$ latent components. These scores can be derived from distances to sampled latent centers or from transformed latent coordinates. Each component is assigned to one of $K$ observed categories through a mapping
$\pi:\{1,\ldots,M\}\rightarrow\{1,\ldots,K\}$.

The corresponding component and category probabilities are defined as
\begin{equation}
  q_b(\mathbf z)
  =
  \frac{\exp(s_b(\mathbf z))}
       {\sum_{b'=1}^{M}\exp(s_{b'}(\mathbf z))},
  \qquad
  P(X_j=k\mid\mathbf z)
  =
  \sum_{b:\pi(b)=k}q_b(\mathbf z).
  \label{eq:categorical-prior}
\end{equation}
The converter can either sample a category according to this distribution or deterministically select the category associated with the highest-scoring component.

Importantly, multiple latent components may be mapped to the same observed category. For distance-based assignments, this allows a category to correspond to multiple, potentially disconnected regions in the latent space, rather than being restricted to a single center. Such assignments introduce more complex categorical feature relationships while preserving a fixed observed category vocabulary. The assignment rules are shared across samples within each synthetic task.

The target is generated through a designated categorical or continuous readout, enabling the same Graph-SCM framework to support both classification and regression. %

\paragraph{Synthetic ICL Episode Construction.}
The generated table may undergo additional transformations, including feature permutations, numerical transformations, and target transformations, according to the sampled task configuration. Before constructing an episode, the generator applies validity checks, such as removing constant features and ensuring appropriate class coverage for classification tasks. An optional predictive-signal filter can further reject tasks on which a reference learner does not improve upon a constant predictor.

For each accepted task, the observations are partitioned into $n$ labeled context samples and $q=N-n$ query samples. The predictor receives the input features of all samples, but only the context labels are revealed. The withheld query targets provide supervision during pretraining, yielding an episode consistent with the unified formulation in Eq.~\eqref{eq:request}.

To cover heterogeneous prediction regimes, we vary dataset size, feature dimensionality, target cardinality, and task difficulty across training stages. In particular, row-count-dependent feature sampling allows the prior to include wider tables with fewer observations while controlling the computational demands of longer tables. %

\subsection{Pretraining}
\label{sec:single-training}

\paragraph{Episodic objective.}
Each synthetic table is a training episode. The model receives all feature rows, with targets revealed only in \(\ctx\). The query labels supervise the readout. A classification episode uses mean cross-entropy on the query rows. For the distributional regression line, we use quantile loss~\citep{koenker1978quantiles}: let \(\alpha_k=k/(L+1)\) for \(1\le k\le L=999\), and let \(\rho_\alpha(e)=\max(\alpha e,(\alpha-1)e)\). The regression loss for a table is
\begin{equation}
  \mathcal L_{\mathrm{reg}}
  =\frac{1}{qL}\sum_{r=1}^{q}\sum_{k=1}^{L}
  \rho_{\alpha_k}\!\left(y_{n+r}-\widehat Q_{r1}(\alpha_k)\right).
  \label{eq:pinball}
\end{equation}
Batches contain independently sampled tasks, with shape grouping and microbatch accumulation where configured. The objective is held fixed within the named classification or regression lines while the task distribution changes.

\paragraph{Curriculum and optimization.}
We adopt a progressive pretraining curriculum that gradually extends the range of table sizes and task difficulty while maintaining coverage of shorter-context tasks. The curriculum jointly varies the number of rows, feature dimensionality, and target distributions.
Training uses a global batch of 64 tables on 8 A100-40\,GB GPUs, AdamW~\citep{loshchilov2019adamw} and Muon~\citep{muon2024} learning rates of \(10^{-5}\) and \(2\cdot10^{-5}\), respectively, and cosine scheduling~\citep{loshchilov2017sgdr}. Muon applies to selected matrix groups and AdamW updates the remaining groups. \looseness=-1

\paragraph{Transfer without modality-specific training.}
The embedding studies in Section~\ref{sec:embedding-eval} reuse the single-output classification checkpoints without any image, audio, or other modality-specific training. The frozen encoder produces feature rows, and the selected predictor weights are evaluated as they are; labels enter only through the in-context support rows. This keeps the embedding comparison separate from the tabular pretraining recipe described above.

\section{Multi-Output Predictive Foundation Model}
\label{sec:multi}

\subsection{Multi-Output Architecture}
\label{sec:multi-architecture}

Many real-world predictive tasks involve multiple, potentially related targets, as in multi-dimensional classification~\citep{jia2020song} and multi-target regression~\citep{spyromitros2016mtr}. Multi-task learning exploits shared representations across related tasks~\citep{caruana1997multitask,ma2018mmoe}, and TabPFN-MT~\citep{cureton2026tabpfnmt} extends tabular in-context learning to joint prediction of multiple categorical targets. Applying a single-output foundation model independently to each target introduces redundant computation in table encoding and cross-row attention, while limiting explicit interactions among targets. To address these challenges, we develop \mt{}, a native multi-output foundation model that shares computation across targets while enabling target-specific interactions to capture their potential statistical dependencies. This design supports joint prediction of both categorical and continuous targets within the same task.

Following the problem formulation in Section~\ref{sec:notation}, multi-output prediction corresponds to the setting with $m>1$ prediction targets. Building upon the single-output architecture introduced in Section~\ref{sec:single-architecture}, \mt{} retains the heterogeneous feature encoding and interleaved column--row encoding while introducing a target token for each prediction objective. These tokens encode observed labels in context rows or learned masks in query rows, together with target-specific metadata. Inspired by the random feature embeddings in TabPFN v2~\citep{hollmann2025}, we assign each target a random identity embedding shared across all rows to distinguish different prediction targets. Through joint table encoding, the model constructs shared row representations $H\in\mathbb R^{N\times D}$ and target-specific representations $Z\in\mathbb R^{N\times m\times D}$, where $N=n+q$.

\begin{figure}[!htb]
  \centering
  \includegraphics[width=\linewidth]{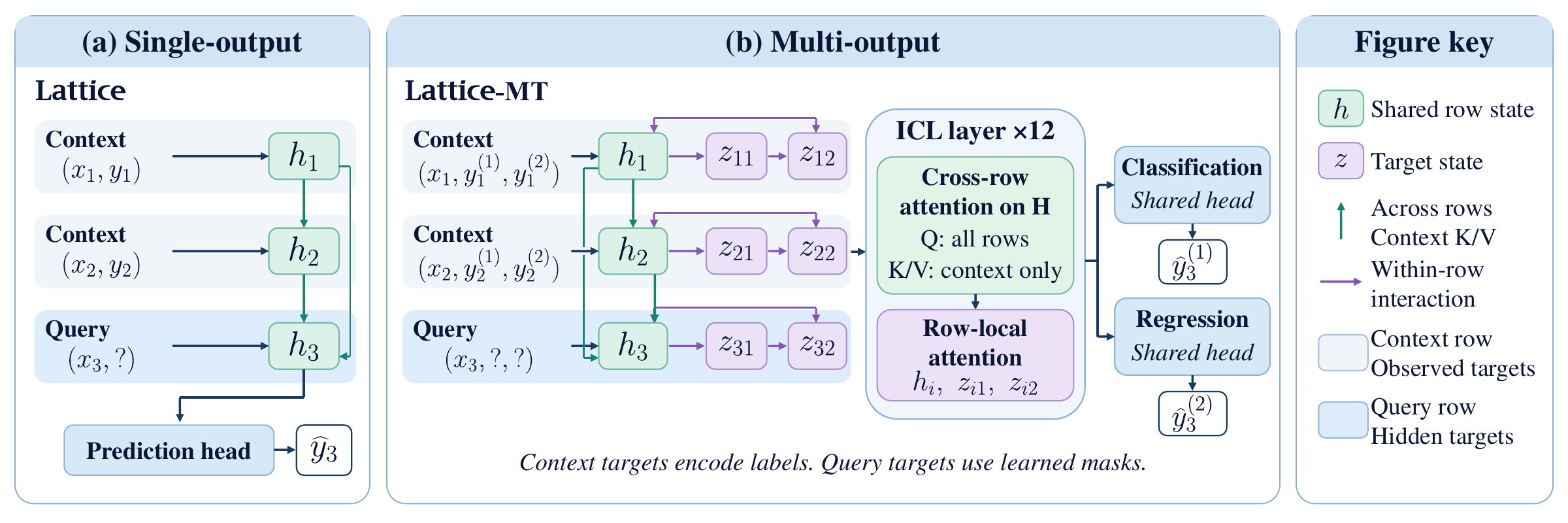}
  \caption{
    Comparison of single-output and multi-output in-context learning. \mt{} maintains shared row representations and target-specific states, alternating between cross-row information aggregation and within-row target interactions to enable efficient joint prediction.
  }
  \label{fig:multi}
\end{figure}

As illustrated in Figure~\ref{fig:multi}, the ICL module of \mt{} alternates between cross-row information aggregation and within-row interactions. Cross-row attention operates on the shared row representations, where all rows serve as queries and only context rows provide keys and values. Row-local attention jointly updates the shared representation and target-specific representations within each sample. This alternating mechanism enables information exchange across samples and prediction targets while maintaining a shared cross-row inference pathway. The resulting target-specific representations of query samples are mapped to predictions through classification and regression heads shared among targets of the corresponding type, enabling joint prediction of categorical and continuous targets within a single model.

By sharing feature processing and cross-row computation across targets, \mt{} avoids much of the redundant computation incurred by target-wise inference. In particular, the cross-row attention cost is independent of the number of prediction targets, while additional target-dependent computation is performed within each row. For tasks involving many targets, flexible target grouping provides a practical mechanism for balancing predictive quality and computational efficiency. We develop an approximately $18$M-parameter \mt{} model and evaluate its predictive performance and computational efficiency in Section~\ref{sec:multi-eval}.

\subsection{Multi-Output Synthetic Prior}
\label{sec:multi-prior}

To support heterogeneous prediction objectives, we extend the single-output Graph-SCM prior introduced in Section~\ref{sec:single-prior} to multi-output prediction. For each synthetic task, we sample the number of targets $m$ and a target schema $\delta=(\delta_1,\ldots,\delta_m)$, which specifies the type and metadata of each target. This allows the same prior to generate multi-dimensional classification, multi-target regression, and mixed-type prediction tasks within a unified framework.

Following the single-output prior, each synthetic task samples a directed acyclic graph with heterogeneous structural mechanisms. Instead of generating a single target, the multi-output prior constructs $d$ feature readouts and $m$ target readouts from the same graph, producing a feature matrix $X\in\mathbb R^{N\times d}$ and a target matrix $Y\in\mathbb R^{N\times m}$. Dependencies among features and targets can arise through shared latent variables and overlapping structural pathways. By varying graph structures, structural mechanisms, and readout assignments across tasks, the prior generates diverse predictive relationships without imposing a fixed dependency structure among targets.\looseness=-1

The generated tables undergo joint validity checks before being partitioned into $n$ context samples and $q=N-n$ query samples, with a common partition shared across all targets. All target values in the context rows are provided to the model, while those in the query rows are withheld and used as pretraining supervision. By jointly varying the numbers of samples, features, and targets, the prior exposes \mt{} to predictive tasks with diverse table sizes, target schemas, and dependency structures.

\subsection{Multi-Output Pretraining}
\label{sec:multi-training}

Following the pretraining objectives introduced in Section~\ref{sec:single-training}, \mt{} uses cross-entropy loss for categorical targets and quantile loss for continuous targets. For an episode with $m$ valid targets, the training objective aggregates the individual target losses as $\mathcal L_{\mathrm{multi}}=\frac{1}{m}\sum_{j=1}^{m}\mathcal L_j$, where $\mathcal L_j$ denotes the prediction loss for target $j$. At the batch level, the loss is averaged over all valid table--target pairs. Through joint pretraining, \mt{} learns to share predictive information across targets while accommodating heterogeneous prediction objectives.

We adopt a progressive pretraining curriculum that gradually expands the range of table sizes and the number of prediction targets, enabling \mt{} to adapt to diverse multi-output prediction tasks.

\section{Evaluation}
\label{sec:eval}

We evaluate the predictive capabilities of the \model{} family across three settings: standard tabular prediction, multi-output prediction, and few-shot classification on frozen embeddings from other modalities.

\subsection{Evaluation Overview}
\label{sec:setup}

We systematically evaluate the predictive capabilities of the Lattice model family across three complementary settings, progressively extending the scope of prediction from conventional tabular tasks to heterogeneous target structures and multimodal representations. Our evaluation investigates three central questions: (i) how effectively pretrained predictors generalize across diverse classification and regression datasets, particularly at different parameter scales; (ii) whether native multi-output modeling can provide strong predictive quality while sharing computation across targets; and (iii) whether predictive capabilities acquired through synthetic tabular pretraining can transfer directly to representations from other modalities.

\paragraph{Standard tabular prediction.}
Four complementary benchmarks assess single-output prediction. TabArena~\citep{erickson2025} compares predictive quality and inference efficiency across 51 datasets and 816 splits. TALENT~\citep{liu2024talent,ye2025talentbenchmark} tests parameter efficiency on 262 heterogeneous datasets retained from the original 300, with 15 seeds per dataset. BeyondArena~\citep{beyondarena2026} tests generalization under unstructured, grouped, and temporal splits on a common grid of 1,998 measured splits across 140 datasets. The TabBench-Bio~\citep{kreuer_tabbench_bio_2026} evaluation reports compare both Lattice sizes on high-dimensional biomedical classification and regression with limited labeled data. Both Lattice sizes use eight ensemble members on TabArena, TALENT, and BeyondArena.

Each benchmark uses its own prediction metrics; we report Elo ratings on benchmark-specific scales. We complement the ratings with comparisons on matched datasets or targets. Section~\ref{sec:tabular-eval} presents the results, and Appendix~\ref{app:protocols} details the aggregation and coverage rules.

\paragraph{Multi-output prediction.}
We next evaluate \mt{} on tasks requiring simultaneous prediction of multiple targets. The predictive evaluation covers 25 multi-dimensional classification (MDC) and 18 multi-target regression (MTR) datasets on one fixed 80/20 split per dataset, using Hamming score and macro-F1 for classification and average relative RMSE (aRRMSE) for regression.

Beyond predictive accuracy, we investigate the computational benefits of sharing inference across targets. By varying target group sizes while keeping the pretrained model fixed, we examine how joint prediction affects both predictive quality and recorded computational cost. These experiments, presented in Section~\ref{sec:multi-eval}, evaluate both the predictive capabilities and practical flexibility of the native multi-output architecture.

\paragraph{Prediction from multimodal representations.}
Finally, we investigate whether predictive capabilities learned exclusively from synthetic tabular tasks can generalize to feature representations from other modalities. We apply the pretrained single-output \model{} classifier directly to frozen image and audio embeddings, without modality-specific training or downstream parameter updates to the predictor.

We evaluate few-shot classification with 2, 4, 8, and 16 labeled examples per class across multiple visual and audio encoders. Using common encoder configurations and matched support--query episodes, we compare \model{} against linear probing and nearest class means. Section~\ref{sec:embedding-eval} examines the transfer of pretrained predictive capabilities across these representation spaces.

Together, these evaluations establish a progression from strong single-output tabular prediction to flexible multi-output inference and cross-modal predictive transfer. They provide the empirical foundation for the broader application scenarios explored in Section~\ref{sec:extensions}. Detailed evaluation protocols, including dataset selection, evaluation metrics, and experimental settings, are provided in Appendix~\ref{app:protocols}.

\subsection{Standard Tabular Prediction}
\label{sec:tabular-eval}

\newcommand{\BioTargets}{44}
\newcommand{\BioClsTargets}{32}
\newcommand{\BioRegTargets}{12}
\newcommand{\BioFolds}{220}
\newcommand{\BioLatticeElo}{1,231}
\newcommand{\BioTinyElo}{1,217}
\newcommand{\BioKumoLElo}{1,241}
\newcommand{\BioKumoMElo}{1,225}
\newcommand{\BioSampleTargets}{8}
\newcommand{\BioFeatureTargets}{32}

Table~\ref{tab:benchmark-elo} summarizes the performance of \model{} and \mini{} across four benchmarks. TabArena relates prediction quality to inference time, TALENT tests parameter efficiency across heterogeneous tasks, and BeyondArena examines generalization under random, grouped, and temporal splits. TabBench-Bio evaluates prediction in the high-dimensional, low-sample-size regime. The following subsections give each benchmark's Elo table and matched comparisons. 

\newcommand{\BioOverallRow}{%
TabBench-Bio & Overall & \BioTargets & \BioLatticeElo & \BioTinyElo \\
}

\begin{table}[!htbp]
\centering
\small
\caption{Single-output results. TabArena, TALENT, and BeyondArena report Elo (rank/pool size) under their respective protocols. TabArena refits the 20 November 2026 reference pool, TALENT uses the updated archived task pools, and BeyondArena fills missing reference scores with default RandomForest on the shared split grid. The supplied TabBench-Bio evaluation reports cover both sizes with caps of 10,000 features and 100 training samples per fold. Its row reports \BioTargets{} prediction targets and the Elo from each size's source fit. Each benchmark uses its own rating scale.}
\label{tab:benchmark-elo}
\begin{tabular}{@{}llrcc@{}}
\toprule
Benchmark & Task & Datasets/targets & \model{} & \mini{} \\
\midrule
TabArena & Classification & 38 & 1,769 (11/110) & 1,662 (16/110) \\
 & Regression & 13 & 2,147 (7/107) & 1,935 (15/107) \\
 & Overall & 51 & 1,801 (9/112) & 1,681 (15/112) \\
\addlinespace[2pt]
TALENT & Classification & 173 & 2,139.3 (4/48) & 2,015.8 (10/48) \\
 & Regression & 89 & 2,298.3 (4/50) & 2,096.2 (8/50) \\
 & Overall & 262 & 2,028.9 (5/41) & 1,919.0 (10/41) \\
\addlinespace[2pt]
BeyondArena & Classification & 97 & 1,256.2 (11/45) & 1,213.5 (14/45) \\
 & Regression & 43 & 1,335.5 (9/45) & 1,254.5 (13/45) \\
 & Overall & 140 & 1,278.1 (11/45) & 1,224.6 (14/45) \\
\addlinespace[2pt]
\BioOverallRow
\bottomrule
\end{tabular}
\end{table}

\subsubsection{TabArena}
\label{sec:tabarena-results}

We refit Elo on the 20 November 2026 TabArena snapshot (51 datasets, 816 splits) with updated results for eight-member \model{} and four-member \mini{}\footnote{The public leaderboard is available for
\href{https://huggingface.co/spaces/TabArena/leaderboard}{TabArena}.}. In the archived paired comparison (Table~\ref{tab:tabarena-task-pairs}), \model{} beats tuned and ensembled CatBoost on 48 of 51 datasets, including 27 of 30 binary and all eight multiclass datasets. Its median gain in ROC AUC is 0.58 percentage points, and its median relative reduction in multiclass log loss is 11.61\%. On all 13 regression datasets, it beats both tuned and ensembled CatBoost and TabICLv2, with median relative RMSE reductions of 5.72\% and 3.29\%, respectively.

Table~\ref{tab:tabarena-full-tfm-elo} lists the refitted ratings for default foundation-model configurations. 

\begin{figure}[!htbp]
  \centering
  \includegraphics[width=\linewidth]{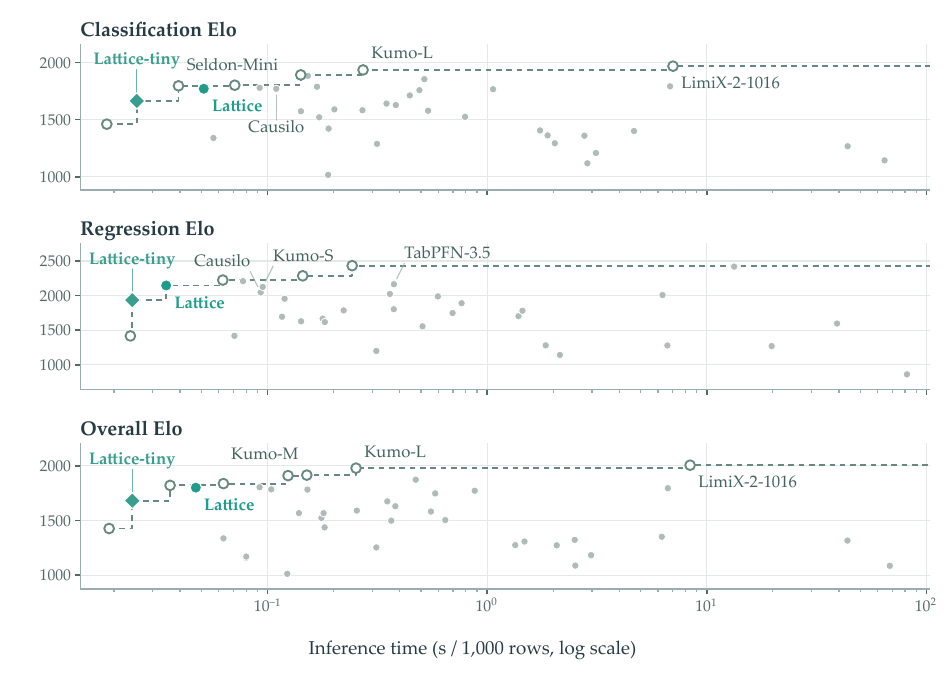}
  \caption{TabArena Elo and relative median prediction cost for the two eight-member Lattice configurations. Each panel divides the median time per 1,000 test rows by the corresponding Lattice Small median. Both sizes were evaluated in the same maintainer run (Appendix~\ref{app:protocols}).}
  \label{fig:time-tabarena}
\end{figure}

\begin{table}[!tp]
\centering
\small
\caption{Default-configuration tabular foundation models on TabArena. Elo ratings are refitted on the 20 November 2026 reference pool using updated Lattice results. The overall, classification, and regression pools contain 112, 110, and 107 entries, respectively, and retain the reference imputation policy. Parameter counts are in millions per checkpoint, averaged when classification and regression use separate checkpoints. For SAP-RPT-OSS, the count is the reported number of trainable parameters with weight sharing. A dash marks an unavailable value, $\sim$ an approximate count. \looseness=-1}
\label{tab:tabarena-full-tfm-elo}
\begin{tabular*}{0.824\linewidth}{@{}l@{\extracolsep{\fill}}rrrr@{}}
\toprule
Model & Params (M) & Overall & Classification & Regression \\
\midrule
\textbf{Lattice} & \textbf{37.85} & \textbf{1801} & \textbf{1769} & \textbf{2147} \\
\textbf{Lattice-tiny} & \textbf{10.42} & \textbf{1681} & \textbf{1662} & \textbf{1935} \\
\midrule
LimiX-2-1016 & 406.23 & 2006 & 1967 & 2419 \\
Kumo-L & 214.68 & 1979 & 1934 & 2433 \\
Kumo-M & 61.99 & 1915 & 1882 & 2286 \\
Seldon & $\sim$214.47 & 1910 & 1890 & 2209 \\
TabPFN-3.5 & 218.98 & 1873 & 1853 & 2165 \\
Inpriora & 119.57 & 1838 & 1800 & 2225 \\
Seldon-Mini & $\sim$27.91 & 1821 & 1795 & 2142 \\
Kumo-S & 27.97 & 1804 & 1777 & 2126 \\
TabFM & 1643.61 & 1795 & 1790 & 2008 \\
Causilo & 36.58 & 1785 & 1769 & 2046 \\
TabPFN-3.5-Fast & $\sim$84 & 1783 & 1786 & 1955 \\
Mitra-v2 & $\sim$76.20 & 1772 & 1765 & 1989 \\
EXAONE-Tabular & 20.96 & 1748 & 1757 & 1891 \\
TabAbax & 29.35 & 1675 & 1639 & 2024 \\
TabPFN-3 & 55.75 & 1631 & 1626 & 1803 \\
Xiaomi-TabLDM & 70.58 & 1591 & 1581 & 1786 \\
TabPFN-2.6 & 12.00 & 1582 & 1576 & 1748 \\
TabICLv2 & 28.05 & 1568 & 1572 & 1694 \\
TabH2O & $\sim$29.2 & 1567 & 1589 & 1629 \\
TabDPT-1.3 & 63.04 & 1523 & 1520 & 1667 \\
RealTabPFN-2.5 & 10.46 & 1504 & 1524 & 1556 \\
FTFM & 121.64 & 1498 & 1711 & --- \\
TabDPT-Turbo & 63.51 & 1437 & 1420 & 1618 \\
LightPFN & $\sim$4.69 & 1427 & 1459 & 1417 \\
LimiX & 16.53 & 1351 & 1399 & 1270 \\
TabSwift & 8.20 & 1336 & 1338 & 1418 \\
Mitra & 75.67 & 1323 & 1358 & 1281 \\
TabDPT & 76.87 & 1316 & 1267 & 1596 \\
TabICL & 27.05 & 1307 & 1405 & --- \\
SAP-RPT-OSS & $\sim$16 & 1273 & 1292 & 1279 \\
TabPFNv2 & 9.00 & 1253 & 1287 & 1200 \\
TabSTAR-v1.1 & 46.39 & 1182 & 1207 & 1142 \\
Nori-30M & 29.21 & 1170 & --- & 1782 \\
Nori & 5.87 & 1159 & --- & 1702 \\
iLTM & 551.35 & 1085 & 1142 & 861 \\
\bottomrule
\end{tabular*}
\end{table}

\paragraph{Prediction quality and inference efficiency.}
With the same eight-member ensemble, \mini{} reduces median prediction time per 1,000 test rows by about 35\% relative to \model{} across the 51 datasets. \model{} achieves 1,801 overall Elo and \mini{} achieves 1,681 in the same refitted pool. Figure~\ref{fig:time-tabarena} shows the relative prediction cost and Elo in each task pool. Appendix~\ref{app:full-leaderboards} reports the split-aligned paired comparisons.

\FloatBarrier

\subsubsection{TALENT}
\label{sec:talent-results}

\begin{figure}[!htbp]
  \centering
  \includegraphics[width=0.8\linewidth]{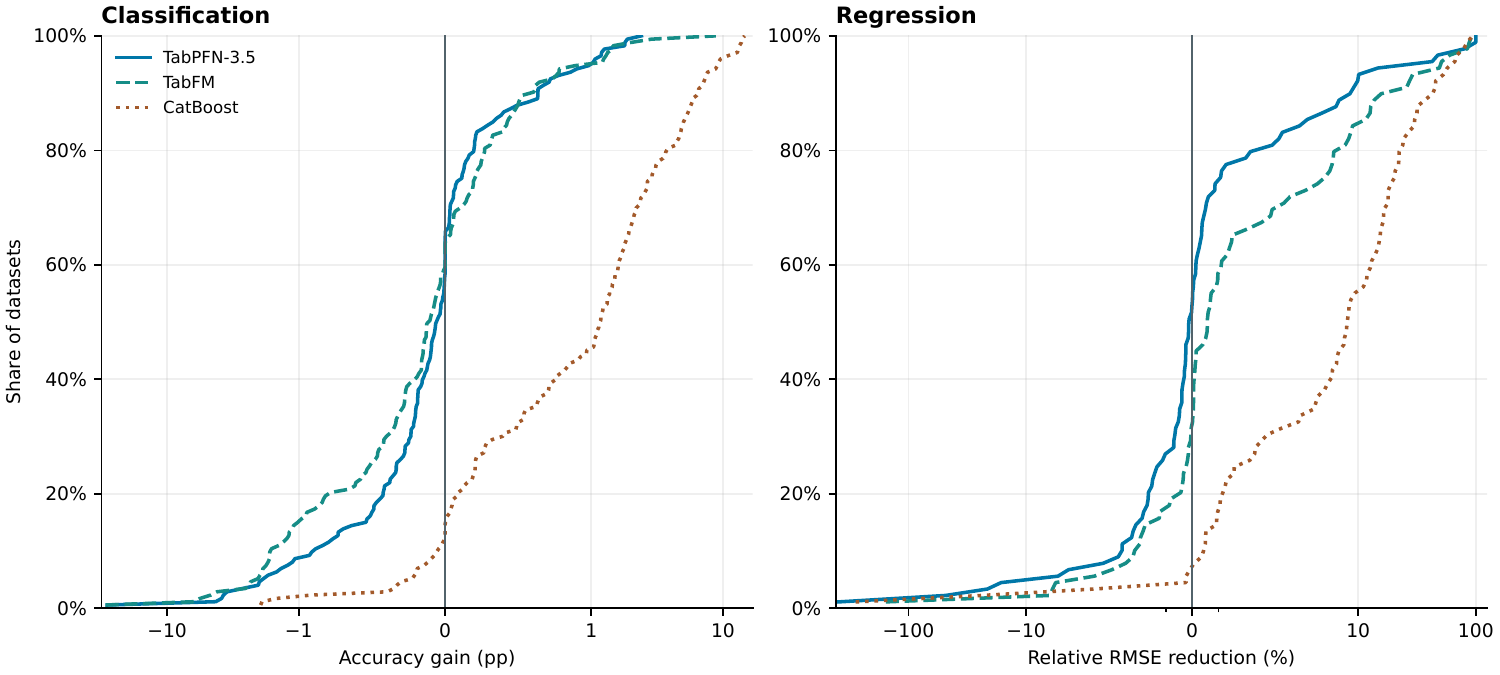}
  \caption{Distribution of paired performance gains of \model{} against representative methods on TALENT. Classification gains are measured as accuracy differences in percentage points, while regression gains are relative RMSE reductions. Each dataset contributes one score averaged over 15 seeds. Positive values indicate improvements by \model{}. Symmetric-logarithmic axes preserve the visibility of both small differences and larger performance gains.}
  \label{fig:nas-talent-effects}
\end{figure}

We evaluate both Lattice sizes with eight ensemble members and 15 seeds per dataset on 262 TALENT datasets (113 binary, 60 multiclass, and 89 regression)\footnote{The public leaderboard is available for
\href{https://huggingface.co/spaces/LAMDA-Tabular/TALENT-leaderboard}{TALENT}.}. \model{} beats CatBoost on 233 datasets, with median accuracy gains of 0.97 and 1.81 percentage points on binary and multiclass classification. On regression, it wins on 83 of 89 datasets and achieves a median dataset-level relative reduction in RMSE of 8.12\%. The gains also extend to recent foundation models: \model{} beats TabFM on 61 regression datasets, with a median RMSE reduction of 0.58\%. Table~\ref{tab:talent-task-pairs} and Figure~\ref{fig:nas-talent-effects} summarize the paired results.

Table~\ref{tab:talent-full-tfm-elo} reports the overall and task-specific ratings for the foundation models. Additional model sources include TabPFN-2.5~\citep{grinsztajn2025tabpfn25}, TabPFN-2.6, and LimiX-2M~\citep{wang2026limix2m}.

\begin{table}[!hbtp]
\centering
\small
\caption{TALENT tabular foundation-model entries from the archived sequential Elo fits on the filtered data. The overall, classification and regression pools contain 41, 48 and 50 entries. Parameters (M) are per checkpoint; where separate classification and regression checkpoints are used, their counts are averaged.}
\label{tab:talent-full-tfm-elo}
\setlength{\tabcolsep}{1.5pt}
\begin{tabular*}{\linewidth}{@{\extracolsep{\fill}}lrrrr@{\hspace{9pt}}lrrrr@{}}
\toprule
Model & \shortstack[r]{Params\\(M)} & Overall & Cls. & Reg. &
Model & \shortstack[r]{Params\\(M)} & Overall & Cls. & Reg. \\
\midrule
\textbf{Lattice} & \textbf{37.85} & \textbf{2028.9} & \textbf{2139.3} & \textbf{2298.3} & \textbf{Lattice-tiny} & \textbf{10.42} & \textbf{1919.0} & \textbf{2015.8} & \textbf{2096.2} \\
\midrule
Kumo-L & 214.68 & 2151.7 & 2192.9 & 2462.3 & Kumo-M & 61.99 & 2110.4 & 2181.4 & 2390.8 \\
TabFM & 1643.61 & 2048.7 & 2126.0 & 2003.3 & TabPFN-3.5 & 218.98 & 2026.4 & 2079.5 & 2183.8 \\
LimiX-2 & 406.22 & 2013.5 & 2140.0 & 2332.2 & Causilo & 36.58 & 1937.7 & 2020.3 & 2081.9 \\
EXAONE-Tabular & 21 & 1928.1 & 2063.2 & 2035.3 & TabICLv2 & 28.05 & 1835.6 & 1973.0 & 1902.3 \\
Xiaomi-TabLDM & 70.58 & 1823.7 & 1916.2 & 2045.2 & TabPFN-2.6 & 12.00 & 1822.7 & 1827.8 & 1829.2 \\
TabPFN-3 & 55.75 & 1817.8 & 1862.8 & 1928.1 & TabPFN-2.5 & 10.46 & 1750.0 & 1863.2 & 1721.2 \\
LimiX & 16 & 1701.1 & 1612.4 & 1669.6 & LimiX-2M & 2.38 & 1697.9 & 1624.3 & 1574.7 \\
TabPFN-v2 & 9.00 & 1613.4 & 1631.4 & 1534.9 & \multicolumn{5}{l}{} \\
\bottomrule
\end{tabular*}
\end{table}

\begin{figure}[!htbp]
  \centering
  \includegraphics[width=0.8\linewidth]{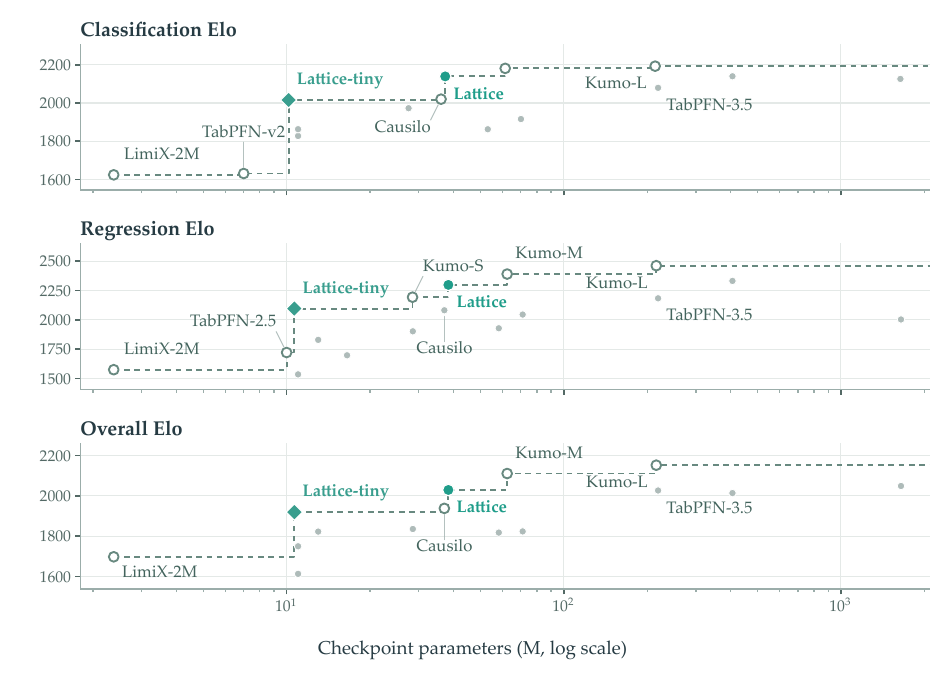}
  \caption{TALENT sequential Elo versus checkpoint parameters. Classification and regression use their respective checkpoints; Overall uses the larger checkpoint and matches the points in Figure~\ref{fig:homepage-overview}. Dashed lines mark the nondominated boundary among displayed configurations. TabPFN-3.5 uses the default eight-member ensemble. Kumo-S/M/L denote Small, Medium, and Large.\looseness=-1}
  \label{fig:parameters-talent}
\end{figure}

\paragraph{Prediction quality and checkpoint size.}
Both Lattice sizes lie on the classification, regression, and overall frontiers among the configurations shown in Figure~\ref{fig:parameters-talent}. At about 10M parameters, \mini{} exceeds the classification and regression Elo of TabICLv2 and TabPFN-3, whose checkpoints range from 28M to 58M parameters. At about 38M, \model{} exceeds the similarly sized Causilo in both tasks, with its largest gain on regression (2,298 versus 2,082 Elo). It also exceeds the regression Elo of the 219M-parameter TabPFN-3.5 using its default eight-member ensemble. Moving from \mini{} to \model{} improves RMSE on 70 of 89 datasets, with a median reduction of 1.10\%.

\begin{table}[H]
\centering
\small
\caption{TALENT by task type. Cells give \model{} wins/ties/losses and its median paired gain. Positive gains favor \model{}. Classification gains are accuracy percentage points (pp). Regression gains are relative RMSE reductions. Each comparison uses matched dataset-level scores. TabPFN-3.5 uses the default eight-member ensemble.}
\label{tab:talent-task-pairs}
\begin{tabular}{@{}lrcccc@{}}
\toprule
Task type & \(n\) & CatBoost & TabFM & TabPFN-3.5 & \mini{} \\
\midrule
Binary & 113 & \shortstack{96/3/14\\\(+0.97\,\mathrm{pp}\)} & \shortstack{45/6/62\\\(-0.06\,\mathrm{pp}\)} & \shortstack{41/7/65\\\(-0.05\,\mathrm{pp}\)} & \shortstack{73/6/34\\\(+0.08\,\mathrm{pp}\)} \\
\addlinespace[3pt]
Multiclass & 60 & \shortstack{54/0/6\\\(+1.81\,\mathrm{pp}\)} & \shortstack{18/2/40\\\(-0.16\,\mathrm{pp}\)} & \shortstack{21/4/35\\\(-0.06\,\mathrm{pp}\)} & \shortstack{43/2/15\\\(+0.12\,\mathrm{pp}\)} \\
\addlinespace[3pt]
Regression & 89 & \shortstack{83/0/6\\\(+8.12\%\)} & \shortstack{61/0/28\\\(+0.58\%\)} & \shortstack{42/0/47\\\(-0.12\%\)} & \shortstack{70/0/19\\\(+1.10\%\)} \\
\bottomrule
\end{tabular}
\end{table}

\FloatBarrier

\subsubsection{BeyondArena}
\label{sec:beyondarena-results}

BeyondArena core2k tests generalization under unstructured, grouped, and temporal splits. The evaluation covers 1,998 splits across 140 datasets measured for both Lattice sizes. Table~\ref{tab:beyondarena-full-tfm-elo} reports the fitted ratings. Dataset-level comparisons use measured results, with coverage detailed in Appendix Table~\ref{tab:beyond-coverage}.

\begin{table}[t]
\centering
\small
\caption{BeyondArena Elo for the 45-entry fit on 1,998 splits across 140 datasets. Missing reference scores are filled by default RandomForest on the same split. TabFM, LimiX-2 and EXAONE-Tabular each use 36 filled scores. All three columns use the same entrant list on their respective task partitions. [T] denotes tuned and [T+E] tuned and ensembled where shown. Parameters (M) are per checkpoint, averaged across classification and regression checkpoints where applicable; a dash denotes a non-foundation model or an unverified count.}
\label{tab:beyondarena-full-tfm-elo}
\setlength{\tabcolsep}{1.5pt}
\begin{tabularx}{\linewidth}{@{}>{\raggedright\arraybackslash}Xrrrr@{\hspace{7pt}}>{\raggedright\arraybackslash}Xrrrr@{}}
\toprule
Model & \shortstack[r]{Params\\(M)} & Overall & Cls. & Reg. &
Model & \shortstack[r]{Params\\(M)} & Overall & Cls. & Reg. \\
\midrule
\textbf{Lattice} & \textbf{37.85} & \textbf{1278.1} & \textbf{1256.2} & \textbf{1335.5} & \textbf{Lattice-tiny} & \textbf{10.42} & \textbf{1224.6} & \textbf{1213.5} & \textbf{1254.5} \\
\midrule
Kumo-L & 214.68 & 1441.2 & 1414.7 & 1515.2 & Kumo-M & 61.99 & 1388.7 & 1363.4 & 1457.6 \\
TabPFN-3.5 & 218.98 & 1383.4 & 1380.7 & 1394.9 & Seldon & $\sim$214.47 & 1370.1 & 1375.4 & 1363.5 \\
LimiX-2-1016 & 406.23 & 1342.7 & 1336.2 & 1362.6 & Causilo & 36.58 & 1332.9 & 1326.9 & 1351.6 \\
Kumo-S & 27.97 & 1327.6 & 1305.2 & 1387.5 & TabPFN-3.5-Fast & $\sim$84 & 1326.3 & 1341.0 & 1298.6 \\
Seldon-Mini & $\sim$27.91 & 1312.7 & 1297.6 & 1353.3 & TabFM & 1643.61 & 1286.6 & 1306.7 & 1246.3 \\
EXAONE-Tabular & 20.96 & 1252.6 & 1251.1 & 1260.0 & TabPFN-3 & 55.75 & 1234.7 & 1233.7 & 1240.5 \\
RealMLP [T+E] & --- & 1222.4 & 1203.6 & 1270.9 & TabPFN-2.6 & 12.00 & 1179.7 & 1176.2 & 1190.6 \\
TabICLv2 & 28.05 & 1176.6 & 1179.3 & 1173.1 & TabM [T+E] & --- & 1172.2 & 1168.5 & 1183.9 \\
CatBoost [T+E] & --- & 1170.1 & 1167.5 & 1178.8 & RealMLP [T] & --- & 1165.5 & 1144.7 & 1217.9 \\
CatBoost [T] & --- & 1156.6 & 1156.6 & 1159.1 & TabPack & --- & 1154.6 & 1140.8 & 1189.8 \\
LightGBM [T+E] & --- & 1147.6 & 1141.5 & 1164.5 & RealTabPFN-2.5 & 10.46 & 1146.1 & 1150.9 & 1137.2 \\
TabM [T] & --- & 1140.0 & 1139.3 & 1144.1 & TabDPT-1.3 & 63.04 & 1129.1 & 1141.9 & 1100.5 \\
LightGBM [T] & --- & 1120.3 & 1112.9 & 1139.8 & CatBoost & --- & 1117.2 & 1119.2 & 1114.5 \\
XGBoost [T+E] & --- & 1109.9 & 1105.5 & 1122.1 & TabM & --- & 1095.3 & 1095.5 & 1096.4 \\
XGBoost [T] & --- & 1090.2 & 1087.3 & 1098.9 & TabSwift & 8.20 & 1052.5 & 1060.1 & 1034.8 \\
RealMLP & --- & 1050.1 & 1027.7 & 1103.3 & TabDPT & --- & 1033.9 & 1015.2 & 1078.3 \\
XGBoost & --- & 1000.0 & 1000.0 & 1000.0 & ExtraTrees [T+E] & --- & 992.2 & 1000.5 & 971.6 \\
LightGBM & --- & 991.3 & 982.3 & 1012.3 & ExtraTrees [T] & --- & 963.2 & 964.9 & 958.5 \\
RandomForest [T+E] & --- & 955.4 & 964.0 & 932.7 & RandomForest [T] & --- & 940.7 & 945.3 & 927.8 \\
Linear [T+E] & --- & 913.8 & 951.2 & 804.3 & Linear [T] & --- & 879.7 & 920.9 & 753.3 \\
RandomForest & --- & 878.8 & 894.2 & 835.9 & ExtraTrees & --- & 867.9 & 860.8 & 880.8 \\
Linear & --- & 810.4 & 855.8 & 659.6 & \multicolumn{5}{l}{} \\
\bottomrule
\end{tabularx}
\end{table}

\paragraph{Performance across split structures.}
\model{} wins on most unstructured and grouped classification tasks against tuned XGBoost. On unstructured regression, it beats tuned XGBoost on 24 of 26 datasets and reduces median RMSE by 4.66\%. On grouped regression, it beats TabICLv2 on all seven datasets and Kumo-S and TabPFN-3.5 on five. Temporal regression favors tuned XGBoost on seven of 11 datasets. Table~\ref{tab:beyond-rmse-pairs} gives the comparisons by split structure, and Appendix Figure~\ref{fig:beyondarena-pairwise-winrate} shows the archived pairwise win rates.

\paragraph{Performance across model scales.}
\model{} beats \mini{} on 70 of 97 classification datasets and 35 of 43 regression datasets, including all nine temporal classification datasets. \mini{} beats \model{} on seven of 11 grouped classification datasets and exceeds TabICLv2 in both aggregate task ratings at about 10M parameters. %

\begin{table}[!htbp]
\centering
\small
\caption{BeyondArena regression by split structure. Cells give \model{} wins/ties/losses and its median paired gain. Positive gains favor \model{}. Gains are relative RMSE reductions from observed, paired splits.}
\label{tab:beyond-rmse-pairs}
\begin{tabular}{@{}lrcccc@{}}
\toprule
Split structure & \(n\) & \shortstack{XGBoost\\(tuned)} & TabICLv2 & Kumo-Tabular-Small & TabPFN-3.5 \\
\midrule
Unstructured & 26 & \shortstack{24/0/2\\\(+4.66\%\)} & \shortstack{22/0/4\\\(+1.43\%\)} & \shortstack{15/0/11\\\(+0.08\%\)} & \shortstack{12/0/14\\\(-0.04\%\)} \\
\addlinespace[3pt]
Temporal & 11 & \shortstack{4/0/7\\\(-1.22\%\)} & \shortstack{8/0/3\\\(+3.51\%\)} & \shortstack{3/0/8\\\(-0.90\%\)} & \shortstack{3/0/8\\\(-1.26\%\)} \\
\addlinespace[3pt]
Grouped & 7 & \shortstack{4/0/3\\\(+0.44\%\)} & \shortstack{7/0/0\\\(+7.62\%\)} & \shortstack{5/0/2\\\(+0.83\%\)} & \shortstack{5/0/2\\\(+4.10\%\)} \\
\bottomrule
\end{tabular}
\end{table}

\subsubsection{TabBench-Bio}
\label{sec:tabbench-bio}

\paragraph{High-dimensional prediction with limited labels.}
TabBench-Bio~\citep{kreuer_tabbench_bio_2026} evaluates supervised prediction when the number of measured features can far exceed the number of labeled examples\footnote{The public leaderboard is available for
\href{https://tabbench-bio.eu/}{TabBench-Bio}.}. Its tasks span gene expression, DNA methylation, metagenomics, molecular properties, genomic prediction, and biological sequence embeddings. The supplied evaluation reports compare \model{} and \mini{} using the feature-by-sample grid and shared five-fold cross-validation protocol. Classification is scored by macro-F1 and regression by RMSE. The reference setting caps each training fold at 10,000 features and 100 labeled rows and covers \BioClsTargets{} classification and \BioRegTargets{} regression targets.
\looseness=-1

\paragraph{Predictive performance.}
Table~\ref{tab:tabbench-bio-tfm-elo} reports Elo for the pretrained tabular models,  \model{} achieves an Elo of \BioLatticeElo{}, close to Kumo Tabular (L) at \BioKumoLElo{} and Kumo Tabular (M) at \BioKumoMElo{}. With approximately 10M parameters, \mini{} achieves a reported Elo of \BioTinyElo{} in its corresponding fit. Both models complete all \BioFolds{} folds at the reference setting, with zero failed, skipped, or imputed folds. Figure~\ref{fig:tabbench-bio-normalized-score} shows the normalized scores overall and by task type. \model{} has the highest overall normalized score among the displayed models, and both Lattice sizes have scores for all \BioTargets{} targets.

\begingroup
\newcommand{\BioTFMRows}{%
\textbf{Lattice} & \textbf{1,231} & \textbf{[1,177, 1,288]} & \textbf{Lattice-tiny}\textsuperscript{*} & \textbf{1,217} & \textbf{[1,156, 1,279]} \\
\midrule
Kumo Tabular (L) & 1,241 & [1,183, 1,302] & Kumo Tabular (M) & 1,225 & [1,159, 1,288] \\
Seldon & 1,212 & [1,149, 1,278] & FTFM-1 & 1,210 & [1,154, 1,268] \\
Seldon-Mini & 1,199 & [1,138, 1,266] & TabPFN-3.5 & 1,192 & [1,151, 1,236] \\
TabOmics (8e) & 1,162 & [1,081, 1,244] & RealTabPFN 2.5 & 1,159 & [1,109, 1,207] \\
TabOmics & 1,152 & [1,073, 1,226] & LimiX-2 & 1,114 & [1,036, 1,187] \\
LightPFN 1.5.1 & 1,106 & [1,050, 1,163] & TabPFN-3 & 1,073 & [1,026, 1,119] \\
GeneICL & 1,059 & [1,000, 1,120] & Causilo & 1,053 & [978, 1,122] \\
RealTabPFN v2 & 1,047 & [995, 1,098] & TabDPT & 1,044 & [993, 1,094] \\
TabPFN-Wide (3e) & 1,037 & [962, 1,105] & TabPFN-Wide (8k) & 1,029 & [949, 1,101] \\
TabFM & 1,020 & [958, 1,086] & MITRA & 968 & [919, 1,017] \\
TabICL v2 & 790 & [690, 878] &  &  &  \\
}
\begin{table}[!tp]
\centering
\small
\caption{Overall Elo for tabular foundation models on TabBench-Bio. Ratings are anchored to Random Forest at 1,000. Intervals are 95\% target-bootstrap confidence intervals.}
\label{tab:tabbench-bio-tfm-elo}
\setlength{\tabcolsep}{2pt}
\begin{tabular*}{\linewidth}{@{\extracolsep{\fill}}lrr@{\hspace{10pt}}lrr@{}}
\toprule
Model & Overall Elo & 95\% CI & Model & Overall Elo & 95\% CI \\
\midrule
\BioTFMRows
\bottomrule
\end{tabular*}
\par\smallskip
\end{table}
\endgroup

\paragraph{Feature and sample budgets.}
On a matched set of classification targets, \model{} and Kumo Tabular (L) both improve with more labeled examples at a 10,000-feature cap. At 100 training rows, \model{} maintains similar mean macro-F1 across feature caps ranging from 2,000 to all available features. Appendix~\ref{app:tabbench-bio-results} gives the fixed-target budget comparisons and modality-level results. Appendix~\ref{app:tabbench-bio-protocol} details the evaluation protocol.

\subsection{Multi-Output Prediction}
\label{sec:multi-eval}

\mt{} uses a single pretrained checkpoint to handle a range of multi-output prediction tasks. We evaluate its predictive performance against tuned conventional and multi-task learners, then compare the quality and cost of joint prediction with target-wise inference by representative tabular foundation models. A sweep over target group sizes shows how the same checkpoint can serve different operating budgets.

\paragraph{Evaluation protocol.}
We evaluate multi-output prediction on 25 multi-dimensional classification (MDC) datasets with multiple categorical targets and 18 multi-target regression (MTR) datasets with multiple continuous targets. Each dataset uses one fixed 80/20 train--test split shared by all methods. MDC uses Hamming score (mean target accuracy) and macro-F1 (class-macro F1 averaged over targets). MTR uses average relative RMSE (aRRMSE), which divides each target's RMSE by that of a predictor that always outputs the training mean. We weight all datasets equally within each suite.

All \mt{} configurations use the same frozen weights and eight ensemble members. We select preprocessing and augmentation settings for each target group size using training-side validation on ten development datasets. External TFMs use their registered defaults for the quality--cost comparison and predict one target at a time. Conventional and multi-task baselines use target-wise estimators or joint models according to their formulation, with dataset-specific training-side hyperparameter optimization (HPO) where indicated. Appendix~\ref{app:mt-protocol} details the splits, metrics, and inference settings.

\paragraph{Target group size.}
For a dataset with \(m\) targets, the target group size \(g\) caps the number of targets processed jointly in one group. Each ensemble member partitions all \(m\) targets into \(\lceil m/g\rceil\) disjoint groups for finite \(g\), with at most \(\min(g,m)\) targets per group. For example, \(m=10\) and \(g=4\) yield three groups, sized 4, 3, and 3 under the balanced partition used here. Seeded permutations let group membership and within-group order vary across members. Predictions return to the original target order before averaging. We compare \(g=2,4,8\) for joint prediction up to the specified cap and \(g=\mathrm{all}\) for one group per member. Every setting predicts all targets with the same model weights.

\subsubsection{Predictive Performance}
\label{sec:mt-common}

All four joint \mt{} configurations in Table~\ref{tab:mt-common} outperform the displayed tuned baselines on the three aggregate metrics. The training-selected \(g=2\) setting achieves 83.36\% Hamming score and an aRRMSE of 0.5004, compared with 82.53\% and 0.5248, respectively, for CatBoost~\citep{prokhorenkova2018catboost}. Joint groups of up to four targets achieve the highest macro-F1 in the table (65.94\%).

The aggregate gains also hold across individual datasets. With \(g=2\), \mt{} beats tuned XGBoost~\citep{chen2016xgboost} on 20 of 25 MDC datasets and 14 of 18 MTR datasets. It beats the joint MT-MLP and MMoE on 17 and 16 MTR datasets, respectively. The same checkpoint therefore handles both categorical and continuous target sets competitively across several joint prediction settings. Appendix~\ref{app:mt-results} reports the full comparison and paired counts.

\begin{table}[!htbp]
  \centering
    \caption{Predictive performance on 25 MDC and 18 MTR datasets. Scores are dataset means and bold marks the best value for each quality metric. Workflow times are geometric means over 24 MDC and 18 MTR datasets and include search for tuned baselines. CatBoost uses target-wise classification and joint MultiRMSE regression.}
  \footnotesize
  \setlength{\tabcolsep}{4pt}
  \begin{tabular}{@{}lrrrrr@{}}
    \toprule
    Method & Hamming (\%) $\uparrow$ & Macro-F1 (\%) $\uparrow$ & aRRMSE $\downarrow$ & MDC (s) & MTR (s) \\
    \midrule
    \multicolumn{6}{@{}l}{\textit{Conventional and multi-task methods}}\\
    Random Forest & 81.56 & 60.89 & 0.5372 & 453.48 & 288.08 \\
    CatBoost & 82.53 & 63.85 & 0.5248 & 2544.18 & 951.84 \\
    MT-MLP & 81.52 & 62.36 & 0.5881 & 12977.28 & 9169.10 \\
    MMoE & 81.43 & 61.76 & 0.5883 & 15024.75 & 11841.83 \\
    PLE & 81.74 & 62.02 & 0.6983 & 20919.89 & 13674.96 \\
    STEM & 81.16 & 62.73 & 0.5645 & 16761.56 & 14638.36 \\
    MultiTab & 75.72 & 51.45 & 0.7974 & 23192.13 & 14661.01 \\
    \addlinespace
    \multicolumn{6}{@{}l}{\textit{Lattice-MT (frozen checkpoint)}}\\
    \mt{} ($g=2$) & \textbf{83.36} & 65.87 & \textbf{0.5004} & 12.51 & 6.70 \\
    \mt{} ($g=4$) & 83.26 & \textbf{65.94} & 0.5026 & 8.95 & 4.69 \\
    \mt{} ($g=8$) & 83.12 & 65.38 & 0.5023 & 6.94 & 3.95 \\
    \mt{} ($g=\mathrm{all}$) & 82.89 & 65.03 & 0.5073 & 6.51 & 3.82 \\
    \bottomrule
  \end{tabular}
  \label{tab:mt-common}
\end{table}

\subsubsection{Predictive Quality and Computational Efficiency}
\label{sec:mt-frontier}

For each target \(j\), the single-output TFM protocol supplies the same input features with the context labels for target \(j\). It invokes the predictor independently for each target and assembles the outputs in dataset order. This workflow repeats feature and context processing across targets. \mt{} can amortize this work within a joint prediction group through shared row representations and shared cross-row attention, while keeping a predictive state for each target (Section~\ref{sec:multi-architecture}). Increasing \(g\) reduces the number of groups over which the shared computation must be repeated.

\begin{figure}[!htbp]
  \centering
  \includegraphics[width=\linewidth]{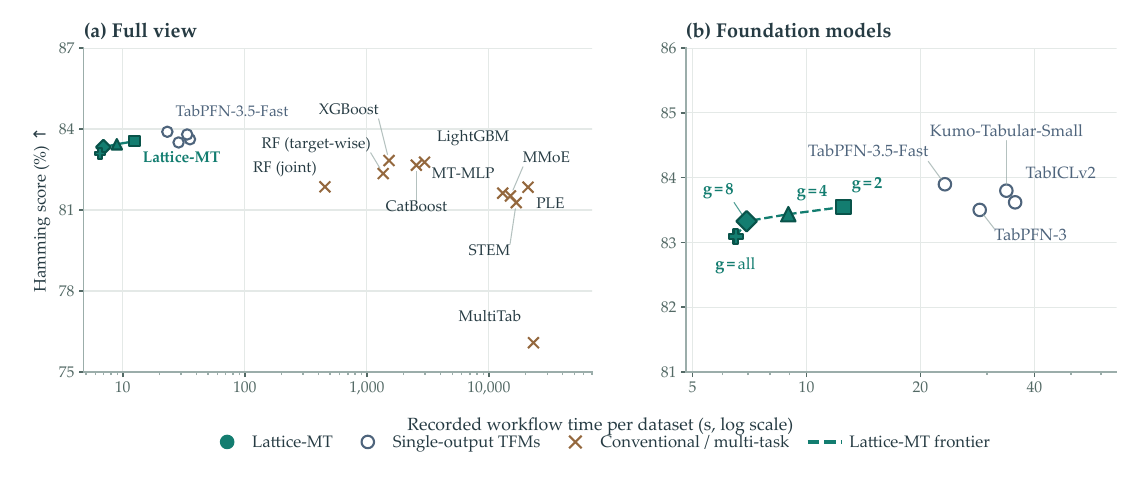}
  \caption{Recorded workflow time and Hamming score on the 24-dataset MDC timing subset. Panel (a) includes conventional and multi-task baselines with their hyperparameter search costs. Panel (b) shows only TFMs on a narrower workflow range. }
  \label{fig:mt-pareto}
\end{figure}

\begin{figure}[!htbp]
  \centering
\includegraphics[width=\linewidth]{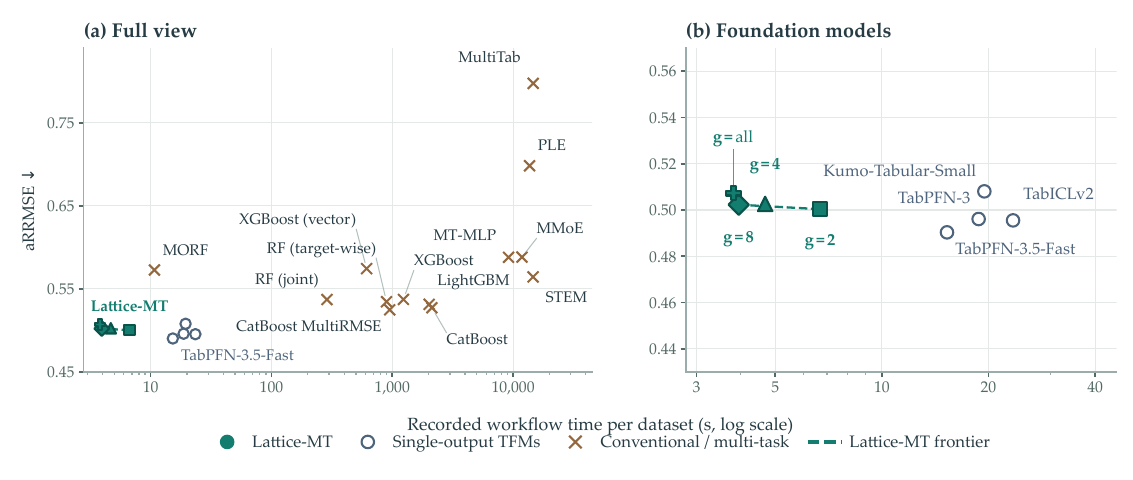}
  \caption{Recorded workflow time and aRRMSE on 18 common MTR datasets. Panel (a) includes conventional and multi-task baselines with search costs when tuned. MORF~\citep{kocev2007multiobjective} uses its fixed configuration. Panel (b) shows only TFMs. }
  \label{fig:mt-pareto-mtr}
\end{figure}

Figures~\ref{fig:mt-pareto} and~\ref{fig:mt-pareto-mtr} compare the four joint \mt{} configurations with the default target-wise runs of TabICLv2, TabPFN-3.5-Fast, TabPFN-3, and Kumo-Tabular-Small. In both figures, panel~(a) on the left includes the conventional and multi-task baselines, with search time included for tuned methods. Panel~(b) on the right compares only the TFMs. Quality and cost in these figures use the same 24 MDC and 18 MTR datasets.

On MDC, \mt{} with \(g=2\) achieves a Hamming score of 83.55\% in 12.51\,s. TabPFN-3.5-Fast scores 0.35 percentage points higher (83.90\%) in 23.21\,s.

On MTR, \mt{} with \(g=\mathrm{all}\) reaches 0.5073 aRRMSE in 3.82\,s, compared with Kumo-Tabular-Small at 0.5081 in 19.47\,s, a 5.10-fold difference. TabPFN-3.5-Fast attains the lowest regression error among the displayed models at higher recorded cost.

\FloatBarrier

\subsubsection{Effect of Target Group Size}
\label{sec:mt-groups}

Grouping all targets in one call gives the lowest recorded cost among the joint configurations. On the timing subset, relative to \(g=2\), it reduces geometric-mean workflow time from 12.51 to 6.51\,s on MDC and from 6.70 to 3.82\,s on MTR.

\begin{figure}[!htbp]
  \centering
  \includegraphics[width=\linewidth]{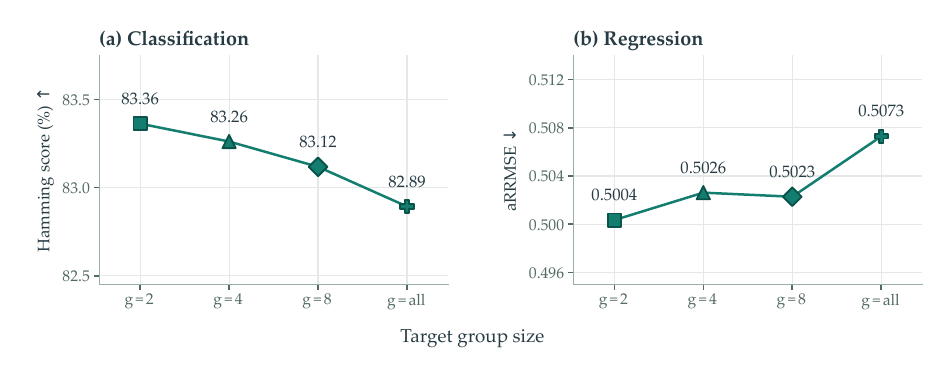}
  \caption{Predictive quality across joint target group sizes for \mt{}. Scores use the same 25 MDC and 18 MTR datasets as Table~\ref{tab:mt-common}. The configurations share model weights and eight ensemble members, with preprocessing selected separately for each group size.}
  \label{fig:mt-groups}
\end{figure}

Among the joint configurations, \(g=2\) gives the best Hamming score and aRRMSE, while \(g=4\) yields the best macro-F1. On MTR, \(g=8\) improves on \(g=4\) in both error and recorded cost. These observations describe complete inference configurations. The operating points let users choose a quality--cost balance with one checkpoint. Figure~\ref{fig:mt-groups} shows the quality trends on the same datasets as Table~\ref{tab:mt-common}.

\FloatBarrier

\subsection{Classification on Non-Tabular Embeddings}
\label{sec:embedding-eval}

We evaluate \model{} as a general-purpose predictor over frozen image and audio embeddings, focusing on how its performance changes as more labeled examples become available. The classifier is pretrained exclusively on synthetic tabular tasks and applied to these representations without modality-specific training. Its advantage over the comparison methods becomes more consistent at larger support-set sizes, suggesting that its learned in-context prediction mechanism can benefit from additional labeled context across modalities.

\paragraph{Evaluation Protocol.}
Given an input $u$ and a frozen representation encoder $\phi$, we extract a feature vector $\mathbf{x}=\phi(u)$ and treat the resulting embeddings as tabular features. Labeled support embeddings constitute the in-context training examples, while held-out embeddings serve as prediction queries. Both the representation encoder and \model{} remain frozen throughout evaluation. This formulation allows the same pretrained tabular predictor to operate on image and audio features without modality-specific training, fine-tuning, or changes to its prediction architecture.

We compare \model{} in this evaluation, against two widely used few-shot classification baselines, logistic-regression linear probing (LP) and nearest class means (NCM), and TabPFN 3.5~\citep{tabpfn35}, a tabular in-context classifier evaluated with eight ensemble members. Methods use matched support--query episodes and the same recorded encoder configuration within each dataset--encoder combination. LP fits a logistic regression classifier to each support set, using $C=1$ without per-dimension standardization, while NCM constructs class prototypes from the labeled examples. In contrast, \model{} performs in-context classification directly using its pretrained weights, with eight ensemble members and the Kumo preprocessing configuration. Neither the encoders nor the pretrained tabular models update their parameters using the evaluation embeddings.

We evaluate four support-set sizes, $s\in\{2,4,8,16\}$ labeled examples per class. For image classification, we construct ten-way episodes using fixed test splits, with 50 episodes per shot setting, yielding 200 episodes per dataset--encoder combination for each method. For audio classification, we consider up to ten classes and use 50 evaluation seeds per shot setting, with the prescribed data folds where applicable. We report mean classification accuracy with equal weight assigned to each dataset within an encoder panel. The four image encoder panels share the same ten datasets, while the two audio panels cover six datasets.

\begin{table}[!htbp]
\centering
\caption{
Few-shot classification accuracy (\%) on frozen image and audio embeddings.
Values are means over the datasets of each encoder panel.
Support--query episodes are matched across methods within a panel, and
\model{} is the synthetically pretrained classifier with fixed weights.
Bold marks the best of the four methods for a given panel and shot count.\looseness=-1
}
\label{tab:embedding-base}
\small
\begin{tabular}{llrrrr}
\toprule
Encoder (datasets) & Method & 2-shot & 4-shot & 8-shot & 16-shot \\
\midrule
\multicolumn{6}{l}{\emph{Image embeddings}} \\
DINOv3 ViT-L (10) & LP   & \textbf{90.7} & 93.7 & 95.4 & 96.2 \\
                  & NCM  & 90.1 & 93.1 & 94.7 & 95.4 \\
                  & TabPFN 3.5 & 89.5 & 93.3 & 95.4 & 96.5 \\
                  & \model{} & 90.6 & \textbf{94.1} & \textbf{95.9} & \textbf{96.9} \\
\addlinespace
SigLIP 2 Large (10) & LP   & 89.7 & 92.7 & 94.6 & 95.7 \\
                    & NCM  & 89.3 & 92.9 & 94.3 & 95.1 \\
                    & TabPFN 3.5 & 89.4 & 93.7 & 95.7 & 96.9 \\
                    & \model{} & \textbf{90.8} & \textbf{94.4} & \textbf{96.2} & \textbf{97.1} \\
\addlinespace
DINOv3 ViT-B (10) & LP   & \textbf{88.3} & 92.1 & 94.3 & 95.5 \\
                  & NCM  & 88.0 & 91.6 & 93.5 & 94.5 \\
                  & TabPFN 3.5 & 86.2 & 91.3 & 94.1 & 95.7 \\
                  & \model{} & 87.9 & \textbf{92.6} & \textbf{94.9} & \textbf{96.3} \\
\addlinespace
EmbeddingGemma 2 (10) & LP   & 90.7 & 93.6 & 95.1 & 95.9 \\
                      & NCM  & 90.6 & 93.7 & 95.0 & 95.7 \\
                      & TabPFN 3.5 & 89.1 & 93.3 & 95.4 & 96.6 \\
                      & \model{} & 90.7 & \textbf{94.2} & \textbf{95.8} & \textbf{96.9} \\
\midrule
\multicolumn{6}{l}{\emph{Audio embeddings}} \\
CLAP (6) & LP   & 52.9 & 57.0 & 61.0 & 65.4 \\
         & NCM  & 53.3 & 57.3 & 60.7 & 64.0 \\
         & TabPFN 3.5 & 52.6 & 57.7 & 62.8 & 67.2 \\
         & \model{} & \textbf{53.5} & \textbf{58.4} & \textbf{63.3} & \textbf{67.8} \\
\addlinespace
EmbeddingGemma 2 (6) & LP   & 49.0 & 51.6 & 53.9 & 56.3 \\
                     & NCM  & 50.4 & 53.7 & 55.7 & 56.7 \\
                     & TabPFN 3.5 & 50.4 & 55.0 & 59.7 & 64.0 \\
                     & \model{} & \textbf{51.4} & \textbf{56.1} & \textbf{60.9} & \textbf{65.9} \\
\bottomrule
\end{tabular}
\end{table}

\paragraph{Stronger performance with larger support sets.}
Table~\ref{tab:embedding-base} shows that \model{} becomes a more consistently effective prediction head as the support set grows. At 2 shots, its advantage depends on the encoder: LP performs better on DINOv3 ViT-L and ViT-B, while the two methods tie at the displayed precision on EmbeddingGemma 2 images. At 4, 8, and 16 shots, \model{} achieves the highest mean classification accuracy among all four methods in every image and audio encoder panel. Thus, the advantage of the general-purpose predictor is more consistent when more labeled context is available.

At 16 shots, \model{} exceeds LP by 0.7--1.4 percentage points across the four image panels, including an increase from 95.7\% to 97.1\% on SigLIP 2~\citep{siglip2} Large. The gains are larger on audio embeddings: accuracy increases from 65.4\% to 67.8\% with CLAP larger-general~\citep{clap,laion2023largerclap} and from 56.3\% to 65.9\% with EmbeddingGemma 2~\citep{embeddinggemma22026}. These results suggest that a predictor learned from synthetic tabular tasks can use additional labeled context effectively across modalities, with both the encoder and predictor remaining frozen.

\FloatBarrier

\FloatBarrier
\section{Extensions to Diverse Predictive Scenarios}
\label{sec:extensions}

A general-purpose predictive model becomes most useful when its predictions can be incorporated into problems that do not initially resemble tabular classification or regression. Controlling a robot, estimating a treatment effect, decoding an EEG recording, selecting a SAT solver, choosing a game action, and optimizing an expensive objective involve different observations and decisions, yet each can be expressed in terms of labeled experience, new queries, and predictions that inform a task-specific readout. We refer to this reusable formulation as the \emph{Predictive Harness}. It connects the context--query interface of Section~\ref{sec:notation} to a broad range of application-specific representations and decision rules.

Given an application state $\mathcal S$, a transformation $\Phi_{\mathcal P}$ constructs the labeled context $\ctx$, query features $\qry$, and target schema $\delta$. A compatible pretrained predictor $f_\theta$ estimates the requested targets, and a readout $\Psi_{\mathcal P}$ converts these predictions into the application's output. The harness provides a common conceptual interface rather than requiring identical software, weights, or inference configurations across applications. Feature construction and decision logic remain application-specific; the pretrained predictor can retain its parameters even when new outcomes are incorporated into subsequent contexts.

We study six applications spanning three complementary roles for prediction. EEG decoding emphasizes \emph{representation construction}, turning multichannel signals into predictive feature rows. SAT algorithm selection and causal effect estimation use predictions as \emph{intermediate quantities} for solver selection and statistical estimands. Embodied control, interactive games, and black-box optimization place prediction inside \emph{decision-making loops}, where actions yield new observations or feedback.\looseness=-1

\subsection{Embodied Control on LIBERO}
\label{sec:embodied}

Robot manipulation offers a demanding test of prediction as a decision-making primitive~\citep{shafiullah2022behavior,zhao2023act}: an agent must convert visual and proprioceptive observations into coordinated motor actions and repeatedly act on its own predictions~\citep{pari2022vinn,chi2023diffusion}. On LIBERO~\citep{liu2023libero}, we use \mt{} as an in-context action predictor. Expert demonstrations supply labeled state--action examples, and the current observation forms the query~\citep{xu2026tabact}. The resulting controller predicts short action blocks containing continuous controls and discrete gripper commands, \emph{without task-specific gradient updates to the predictor}.\looseness=-1

\paragraph{Representing states and demonstrations.}
The transformation $\Phi_{\mathcal P}$ encodes third-person and wrist-camera images using a frozen GR00T N1 visual encoder~\citep{nvidia2025groot}. Task-specific PCA projections fitted on the demonstrations reduce each image embedding to 64 dimensions. Together with eight proprioceptive coordinates, the two visual embeddings form a 136-dimensional state vector $\mathbf x_t$. Each demonstration state is paired with its following eight expert actions to create a labeled context row. At test time, the current visual and proprioceptive observations are transformed using the same feature extraction pipeline as the demonstrations. The task is specified by demonstrations rather than a natural-language instruction supplied to the predictor.

\begin{figure}[!htbp]
  \centering
  \includegraphics[width=\linewidth]{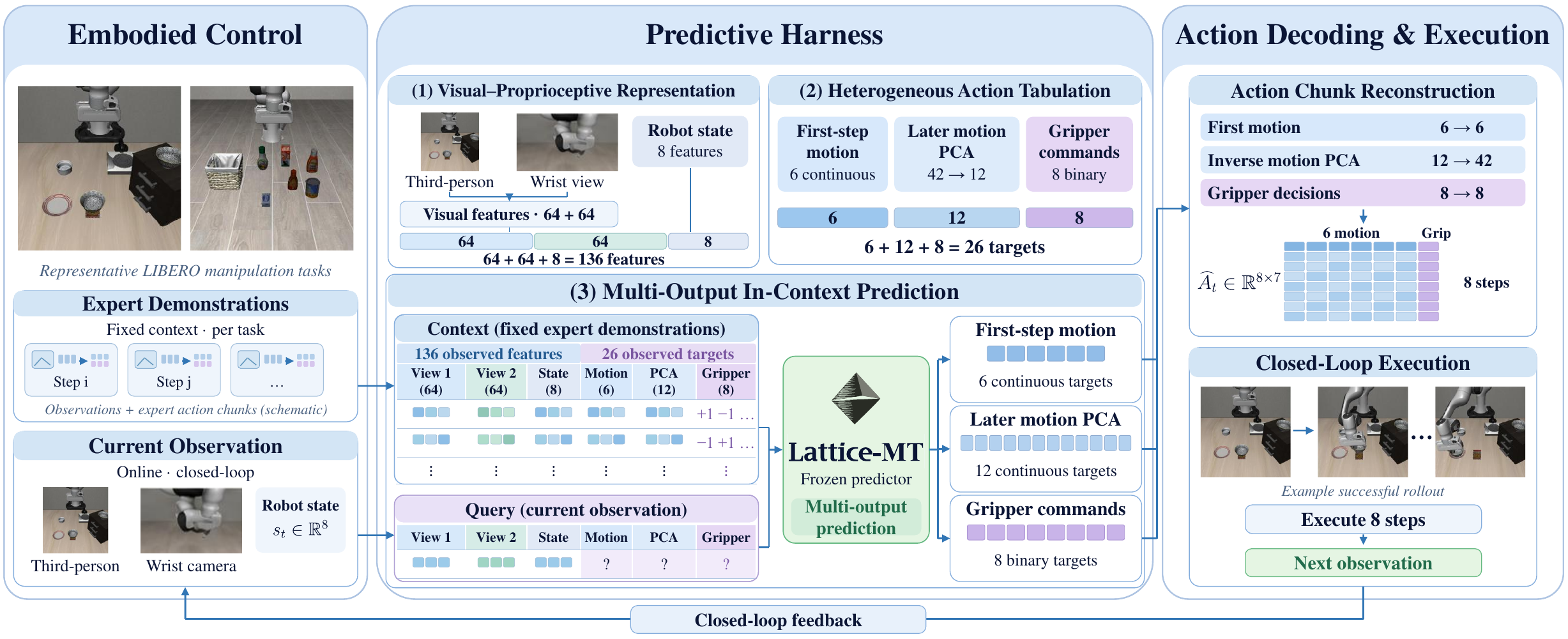}
  \caption{Predictive Harness for embodied control on LIBERO. Two camera embeddings and proprioception form the state features. Expert demonstrations supply the labeled context, and the current observation supplies the query. Frozen \mt{} predicts continuous motion and binary gripper targets, which are decoded into an eight-step action chunk. Execution yields the next observation.}
  \label{fig:libero-harness}
\end{figure}

\begin{figure}[!htbp]
  \centering
  {\small\textbf{(a) LIBERO-Object.} Place the ketchup bottle in the basket.\par}\smallskip
  \includegraphics[width=\linewidth]{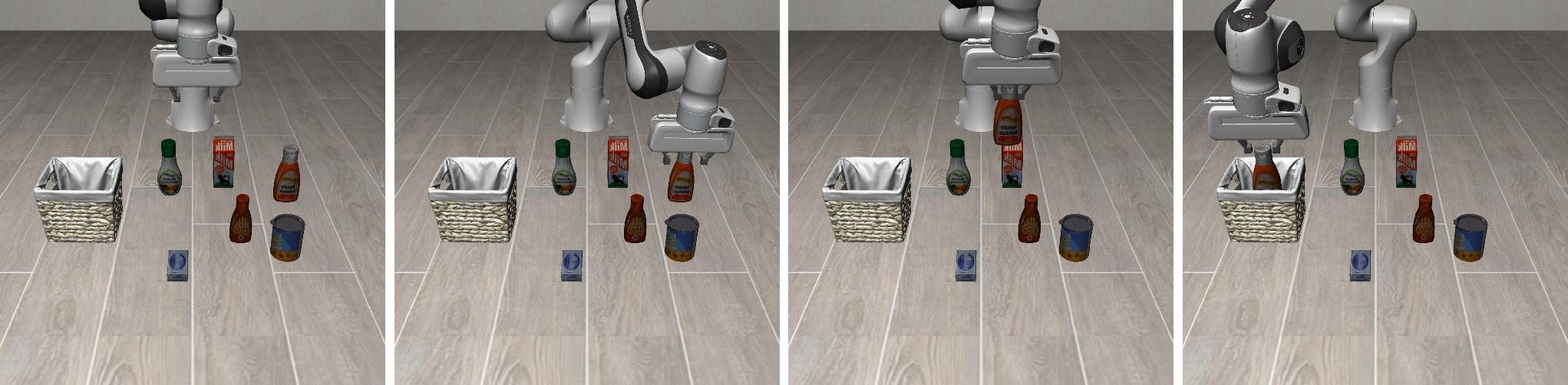}\par\medskip
  {\small\textbf{(b) LIBERO-Long.} Turn on the stove and place the moka pot on it.\par}\smallskip
  \includegraphics[width=\linewidth]{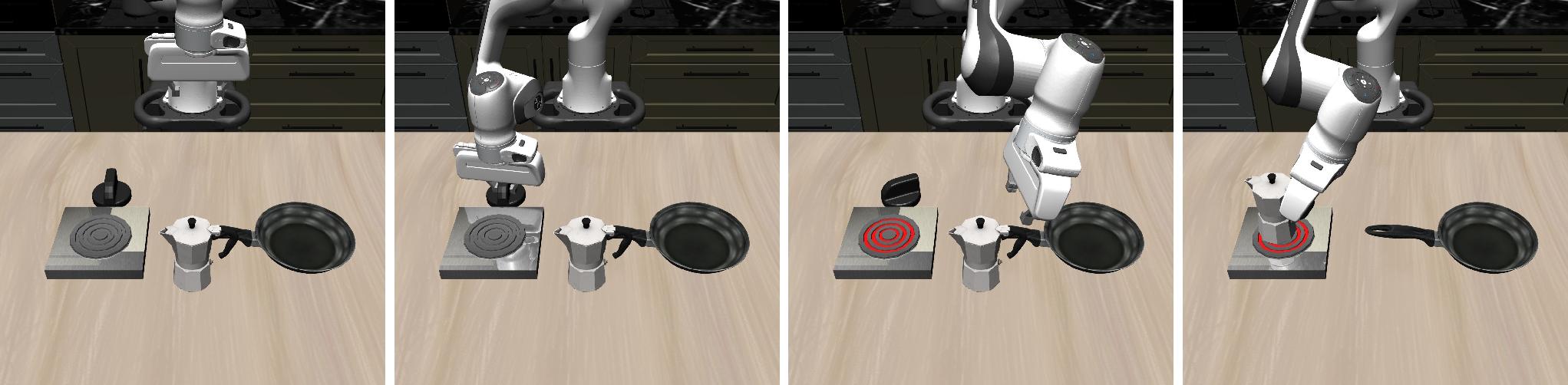}
  \caption{\textbf{Successful closed-loop rollouts on LIBERO.} Each row shows a separate episode controlled by \mt{}. From left to right, frames show the start, one-third, two-thirds, and end of the episode. Appendix~\ref{app:embodied} shows the remaining rollout examples.}
  \label{fig:libero-scenes}
\end{figure}

\paragraph{Predicting heterogeneous action blocks.}
Each eight-step block is represented by 26 targets. Six continuous values encode the first motion command. The following seven motion commands contribute 42 continuous values, compressed into 12 action-PCA coefficients; eight binary targets encode the gripper state at each step. \mt{} predicts these heterogeneous outputs through shared row representations and target-specific interactions. Targets are partitioned into groups to regulate joint inference cost, with randomized groupings across ensemble rounds introducing varied interactions. The readout $\Psi_{\mathcal P}$ reconstructs the continuous controls and combines them with predicted gripper decisions:
\[
  \Psi_{\mathcal P}(\preds;\mathcal S_t)
    =(\widehat{\mathbf a}_{t},\ldots,\widehat{\mathbf a}_{t+7}).
\]
The predicted block is executed in the simulator, and a new observation starts the next prediction step. The demonstrations remain the labeled context throughout each task. Figure~\ref{fig:libero-harness} shows the closed-loop controller, and Figure~\ref{fig:libero-scenes} shows two successful rollouts.

\paragraph{High-success closed-loop control.}
The 18.0M-parameter \mt{} controller achieves 97.4\% mean success across 40 LIBERO tasks, including 94.2\% on the Long suite, evaluated from 50 official initial states per task (Table~\ref{tab:libero-tiny}). This result demonstrates that a compact multi-output predictive model, supplied with frozen visual features and task demonstrations, can support effective closed-loop manipulation without updating its pretrained parameters.

Within the shared state-and-action representation comparison, \mt{} surpasses VINN~\citep{pari2022vinn}, which obtains 93.2\% overall success, by 4.2 percentage points. The improvement on the Long suite reaches 11.0 percentage points. Separate robot-policy references provide a broader system-level perspective: Table~\ref{tab:libero-tiny} records 96.5\% overall for Diffusion Policy~\citep{chi2023diffusion} and 98.2\% overall and 96.0\% on Long for $\pi_{0.5}$~\citep{physicalintelligence2025pi05}. These cross-system outcomes are not controlled comparisons of identical inputs or training budgets.

The main results use the study's width-8, four-round grouping configuration. Exploratory variations in group width and ensemble rounds, including a maximum observed success rate of 97.9\%, are reported in Appendix~\ref{app:embodied}. Task success measures the outcome of executing predicted actions in the environment.

\begin{table}[!htbp]
\centering
\small
\caption{Closed-loop LIBERO success (\%) in the \mt{} study. Each suite has ten tasks and 50 evaluation initial states. \mt{} and conventional learners use the same state and action representation. The robot policies are system-level references.}
\label{tab:libero-tiny}
\begin{tabular}{@{}lrrrrr@{}}
\toprule
Method & Spatial & Object & Goal & Long & Overall \\
\midrule
\mt{} & \textbf{98.0} & \textbf{99.4} & \textbf{98.0} & \textbf{94.2} & \textbf{97.4} \\
VINN & 95.0 & 98.4 & 96.4 & 83.2 & 93.2 \\
kNN & 94.4 & 98.2 & 94.6 & 81.6 & 92.2 \\
CatBoost & 97.8 & 98.0 & 95.6 & 76.6 & 92.0 \\
DARP & 92.0 & 91.6 & 83.6 & 79.8 & 86.8 \\
Linear probing & 94.4 & 96.6 & 87.4 & 41.6 & 80.0 \\
\midrule
$\pi_{0.5}$ & 98.2 & 99.8 & 98.8 & 96.0 & 98.2 \\
Diffusion Policy & 97.4 & 98.6 & 97.2 & 92.8 & 96.5 \\
\bottomrule
\end{tabular}
\end{table}

\subsection{Game-Related Prediction}
\label{sec:games}

Interactive games offer another setting in which a predictive model can guide sequential decisions without training a task-specific value network~\citep{pritzel2017nec}. We convert completed episodes into labeled examples of future return and apply a frozen Lattice regressor to score candidate actions. As new trajectories are collected, the experience context changes while the predictor's weights stay fixed. This turns reward maximization into repeated in-context regression over state--action features.

For observation $s$ and candidate action $a$, the transformation $\Phi_{\mathcal P}$ constructs $\phi(s,a)$ using a frozen DINOv3~\citep{dinov3} ViT-S/16 image representation, an action indicator, and available state information such as the remaining decision budget or short driving-action history. Once an episode finishes, each executed state--action pair receives its discounted Monte Carlo return $G_i$, computed with discount factor $0.99$. Only actually executed actions receive observed-return labels; untried alternatives are queried rather than assigned counterfactual outcomes.

The resulting labeled pairs $(\phi(s_i,a_i),G_i)$ form $\ctx$. At decision time $t$, a query row is generated for every available action, and the readout selects the highest predicted return:
\[
  \qry=\{\phi(s_t,a):a\in\mathcal A_t\},
  \qquad
  \Psi_{\mathcal P}(\preds;\mathcal S_t)
    =\arg\max_{a\in\mathcal A_t}\widehat G_t(a).
\]
Exploration gathers completed trajectories for a first-in, first-out experience buffer, while evaluation uses greedy action selection with a fixed context. A separate Minecraft demonstration formulates prediction over a restricted action set as classification rather than return regression.

\begin{figure}[!htbp]
  \centering
  \includegraphics[width=\linewidth]{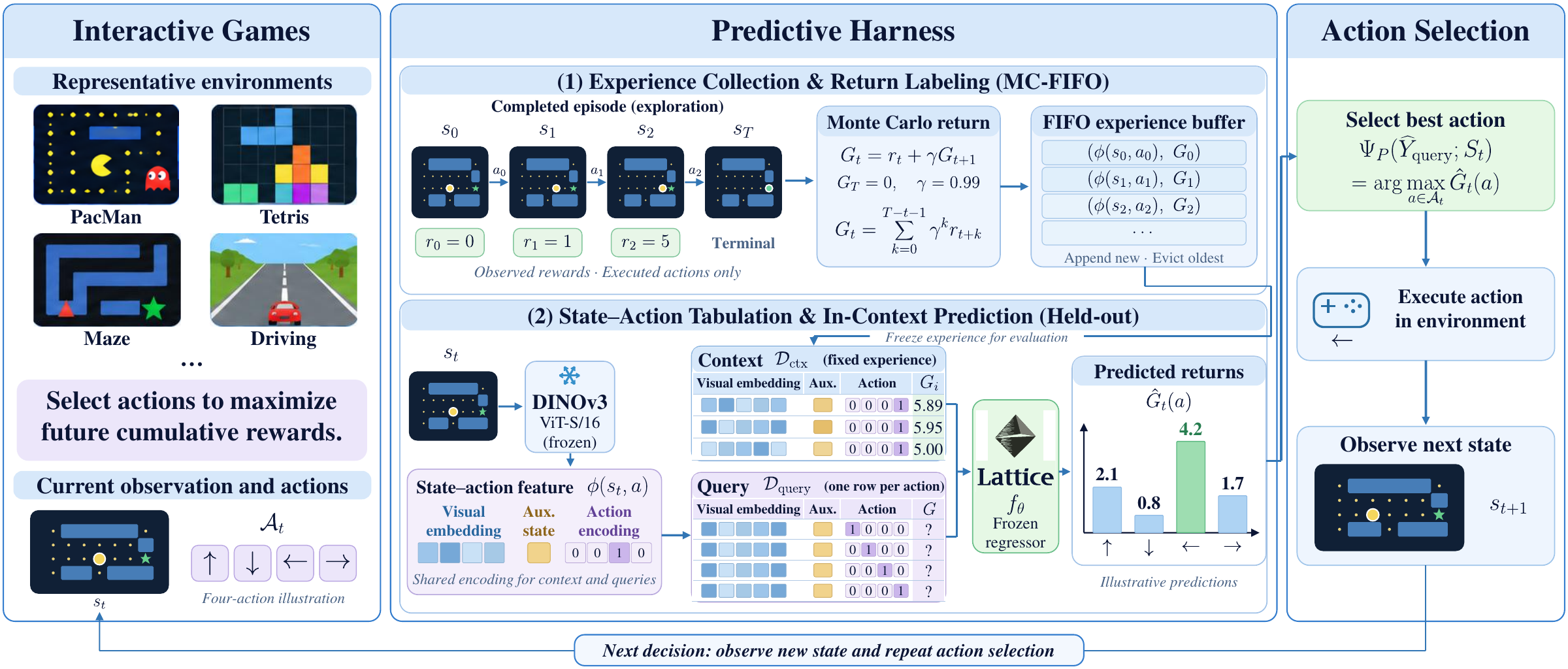}
  \caption{Predictive Harness for game decisions. Completed trajectories supply discounted Monte Carlo returns for executed actions. During evaluation, frozen Lattice uses this fixed context to score a query for each available action. The action with the highest predicted return is executed. The reward trace and scores are schematic.}
  \label{fig:game-harness}
\end{figure}

Figure~\ref{fig:game-harness} shows the construction of labeled experience and its use in held-out decisions.

\paragraph{Performance across game environments.}
We evaluate eight Jumanji~\citep{bonnet2024jumanji} games, MiniGrid~\citep{chevalier2023minigrid} FourRooms, and the Donkey Warren driving circuit using eight training seeds and 32 held-out instances per game. Within each environment, methods follow the specified episode allocations and decision caps, although their data-collection and policy-update mechanisms differ. Tables~\ref{tab:game-rewards} reports absolute held-out rewards and variability, with detailed task budgets and metrics in Appendix~\ref{app:games}.

\begin{table}[!ht]
\centering
\small
\setlength{\tabcolsep}{2.4pt}
\renewcommand{\arraystretch}{1.13}
\caption{Held-out cumulative reward across ten game environments. Game rows report the mean and sample standard deviation across eight seed averages, with 32 held-out instances per seed. Within each game, we min--max scale the eight method means to 0--100 and rank them from highest to lowest, assigning tied methods the mean of their occupied ranks. The final two rows average these quantities with equal weight per game. Columns are ordered by mean normalized score. Random denotes uniform random actions.}
\begin{tabular*}{\linewidth}{@{\extracolsep{\fill}}lrrrrrrrr@{}}
\toprule
Game & \model{} & DQN & ExtraTrees & Rainbow & TRPO & Random & PPO & KNN-TD \\
\midrule
2048 & \raisebox{-.5\height}{\shortstack[r]{$374.50$\\{\scriptsize$\pm\,128.96$}}} & \raisebox{-.5\height}{\shortstack[r]{$925.08$\\{\scriptsize$\pm\,355.41$}}} & \raisebox{-.5\height}{\shortstack[r]{$282.97$\\{\scriptsize$\pm\,119.66$}}} & \raisebox{-.5\height}{\shortstack[r]{$49.89$\\{\scriptsize$\pm\,37.17$}}} & \raisebox{-.5\height}{\shortstack[r]{$42.19$\\{\scriptsize$\pm\,36.45$}}} & \raisebox{-.5\height}{\shortstack[r]{$\mathbf{1032.33}$\\{\scriptsize$\pm\,88.20$}}} & \raisebox{-.5\height}{\shortstack[r]{$8.42$\\{\scriptsize$\pm\,6.68$}}} & \raisebox{-.5\height}{\shortstack[r]{$15.31$\\{\scriptsize$\pm\,4.72$}}} \\
Minesweeper & \raisebox{-.5\height}{\shortstack[r]{$4.03$\\{\scriptsize$\pm\,0.49$}}} & \raisebox{-.5\height}{\shortstack[r]{$2.20$\\{\scriptsize$\pm\,0.93$}}} & \raisebox{-.5\height}{\shortstack[r]{$\mathbf{4.77}$\\{\scriptsize$\pm\,0.54$}}} & \raisebox{-.5\height}{\shortstack[r]{$2.06$\\{\scriptsize$\pm\,0.26$}}} & \raisebox{-.5\height}{\shortstack[r]{$2.31$\\{\scriptsize$\pm\,0.52$}}} & \raisebox{-.5\height}{\shortstack[r]{$4.25$\\{\scriptsize$\pm\,0.61$}}} & \raisebox{-.5\height}{\shortstack[r]{$0.98$\\{\scriptsize$\pm\,0.29$}}} & \raisebox{-.5\height}{\shortstack[r]{$2.95$\\{\scriptsize$\pm\,0.24$}}} \\
Sliding Tile & \raisebox{-.5\height}{\shortstack[r]{$3.45$\\{\scriptsize$\pm\,1.19$}}} & \raisebox{-.5\height}{\shortstack[r]{$3.01$\\{\scriptsize$\pm\,1.00$}}} & \raisebox{-.5\height}{\shortstack[r]{$\mathbf{3.73}$\\{\scriptsize$\pm\,0.62$}}} & \raisebox{-.5\height}{\shortstack[r]{$1.13$\\{\scriptsize$\pm\,0.16$}}} & \raisebox{-.5\height}{\shortstack[r]{$1.76$\\{\scriptsize$\pm\,1.06$}}} & \raisebox{-.5\height}{\shortstack[r]{$-0.56$\\{\scriptsize$\pm\,0.23$}}} & \raisebox{-.5\height}{\shortstack[r]{$0.27$\\{\scriptsize$\pm\,0.09$}}} & \raisebox{-.5\height}{\shortstack[r]{$1.32$\\{\scriptsize$\pm\,0.12$}}} \\
Cleaner & \raisebox{-.5\height}{\shortstack[r]{$\mathbf{2.65}$\\{\scriptsize$\pm\,0.24$}}} & \raisebox{-.5\height}{\shortstack[r]{$1.85$\\{\scriptsize$\pm\,1.12$}}} & \raisebox{-.5\height}{\shortstack[r]{$2.11$\\{\scriptsize$\pm\,0.20$}}} & \raisebox{-.5\height}{\shortstack[r]{$1.30$\\{\scriptsize$\pm\,0.23$}}} & \raisebox{-.5\height}{\shortstack[r]{$0.80$\\{\scriptsize$\pm\,0.72$}}} & \raisebox{-.5\height}{\shortstack[r]{$-0.38$\\{\scriptsize$\pm\,0.06$}}} & \raisebox{-.5\height}{\shortstack[r]{$0.93$\\{\scriptsize$\pm\,0.45$}}} & \raisebox{-.5\height}{\shortstack[r]{$0.70$\\{\scriptsize$\pm\,1.76$}}} \\
Maze & \raisebox{-.5\height}{\shortstack[r]{$0.23$\\{\scriptsize$\pm\,0.05$}}} & \raisebox{-.5\height}{\shortstack[r]{$0.25$\\{\scriptsize$\pm\,0.09$}}} & \raisebox{-.5\height}{\shortstack[r]{$0.18$\\{\scriptsize$\pm\,0.04$}}} & \raisebox{-.5\height}{\shortstack[r]{$0.27$\\{\scriptsize$\pm\,0.03$}}} & \raisebox{-.5\height}{\shortstack[r]{$0.21$\\{\scriptsize$\pm\,0.06$}}} & \raisebox{-.5\height}{\shortstack[r]{$\mathbf{0.39}$\\{\scriptsize$\pm\,0.06$}}} & \raisebox{-.5\height}{\shortstack[r]{$0.16$\\{\scriptsize$\pm\,0.04$}}} & \raisebox{-.5\height}{\shortstack[r]{$0.12$\\{\scriptsize$\pm\,0.06$}}} \\
Tetris & \raisebox{-.5\height}{\shortstack[r]{$\mathbf{36.02}$\\{\scriptsize$\pm\,13.48$}}} & \raisebox{-.5\height}{\shortstack[r]{$26.33$\\{\scriptsize$\pm\,5.41$}}} & \raisebox{-.5\height}{\shortstack[r]{$29.14$\\{\scriptsize$\pm\,9.95$}}} & \raisebox{-.5\height}{\shortstack[r]{$11.88$\\{\scriptsize$\pm\,7.73$}}} & \raisebox{-.5\height}{\shortstack[r]{$10.70$\\{\scriptsize$\pm\,6.22$}}} & \raisebox{-.5\height}{\shortstack[r]{$2.03$\\{\scriptsize$\pm\,1.48$}}} & \raisebox{-.5\height}{\shortstack[r]{$1.72$\\{\scriptsize$\pm\,3.47$}}} & \raisebox{-.5\height}{\shortstack[r]{$4.77$\\{\scriptsize$\pm\,5.49$}}} \\
Snake & \raisebox{-.5\height}{\shortstack[r]{$1.93$\\{\scriptsize$\pm\,0.80$}}} & \raisebox{-.5\height}{\shortstack[r]{$\mathbf{3.67}$\\{\scriptsize$\pm\,1.64$}}} & \raisebox{-.5\height}{\shortstack[r]{$1.20$\\{\scriptsize$\pm\,0.18$}}} & \raisebox{-.5\height}{\shortstack[r]{$3.11$\\{\scriptsize$\pm\,0.66$}}} & \raisebox{-.5\height}{\shortstack[r]{$2.54$\\{\scriptsize$\pm\,0.43$}}} & \raisebox{-.5\height}{\shortstack[r]{$0.13$\\{\scriptsize$\pm\,0.07$}}} & \raisebox{-.5\height}{\shortstack[r]{$3.29$\\{\scriptsize$\pm\,0.22$}}} & \raisebox{-.5\height}{\shortstack[r]{$0.32$\\{\scriptsize$\pm\,0.15$}}} \\
PacMan & \raisebox{-.5\height}{\shortstack[r]{$\mathbf{1005.12}$\\{\scriptsize$\pm\,319.60$}}} & \raisebox{-.5\height}{\shortstack[r]{$173.67$\\{\scriptsize$\pm\,12.65$}}} & \raisebox{-.5\height}{\shortstack[r]{$684.02$\\{\scriptsize$\pm\,231.58$}}} & \raisebox{-.5\height}{\shortstack[r]{$322.11$\\{\scriptsize$\pm\,165.70$}}} & \raisebox{-.5\height}{\shortstack[r]{$140.20$\\{\scriptsize$\pm\,63.88$}}} & \raisebox{-.5\height}{\shortstack[r]{$62.54$\\{\scriptsize$\pm\,3.19$}}} & \raisebox{-.5\height}{\shortstack[r]{$73.75$\\{\scriptsize$\pm\,5.18$}}} & \raisebox{-.5\height}{\shortstack[r]{$214.18$\\{\scriptsize$\pm\,155.72$}}} \\
MiniGrid & \raisebox{-.5\height}{\shortstack[r]{$0.25$\\{\scriptsize$\pm\,0.12$}}} & \raisebox{-.5\height}{\shortstack[r]{$0.38$\\{\scriptsize$\pm\,0.12$}}} & \raisebox{-.5\height}{\shortstack[r]{$0.23$\\{\scriptsize$\pm\,0.11$}}} & \raisebox{-.5\height}{\shortstack[r]{$0.13$\\{\scriptsize$\pm\,0.15$}}} & \raisebox{-.5\height}{\shortstack[r]{$0.21$\\{\scriptsize$\pm\,0.16$}}} & \raisebox{-.5\height}{\shortstack[r]{$0.12$\\{\scriptsize$\pm\,0.03$}}} & \raisebox{-.5\height}{\shortstack[r]{$\mathbf{0.58}$\\{\scriptsize$\pm\,0.14$}}} & \raisebox{-.5\height}{\shortstack[r]{$0.07$\\{\scriptsize$\pm\,0.04$}}} \\
Donkey & \raisebox{-.5\height}{\shortstack[r]{$2016.35$\\{\scriptsize$\pm\,493.63$}}} & \raisebox{-.5\height}{\shortstack[r]{$241.82$\\{\scriptsize$\pm\,99.92$}}} & \raisebox{-.5\height}{\shortstack[r]{$657.29$\\{\scriptsize$\pm\,168.78$}}} & \raisebox{-.5\height}{\shortstack[r]{$2983.41$\\{\scriptsize$\pm\,399.18$}}} & \raisebox{-.5\height}{\shortstack[r]{$\mathbf{3114.29}$\\{\scriptsize$\pm\,248.74$}}} & \raisebox{-.5\height}{\shortstack[r]{$-9.34$\\{\scriptsize$\pm\,1.74$}}} & \raisebox{-.5\height}{\shortstack[r]{$217.57$\\{\scriptsize$\pm\,175.65$}}} & \raisebox{-.5\height}{\shortstack[r]{$330.07$\\{\scriptsize$\pm\,0.10$}}} \\
\midrule
Mean normalized score $\uparrow$ & $\mathbf{70.14}$ & $57.90$ & $56.00$ & $43.19$ & $39.47$ & $29.70$ & $27.51$ & $17.33$ \\
Average rank $\downarrow$ & $\mathbf{2.60}$ & $3.40$ & $3.20$ & $4.20$ & $4.70$ & $5.80$ & $6.00$ & $6.10$ \\
\bottomrule
\end{tabular*}
\label{tab:game-rewards}
\end{table}

Lattice achieves the highest reported mean reward on Tetris, PacMan, and Cleaner and outperforms ExtraTrees on eight of ten games. These results demonstrate that a frozen in-context regressor can support useful action selection across varied interactive environments. The leading methods differ across tasks: TRPO~\citep{schulman2015trpo} leads on Donkey, DQN~\citep{mnih2013dqn} on Snake, and PPO~\citep{schulman2017ppo} on MiniGrid; random actions have the highest reported means on 2048 and Maze, while ExtraTrees leads on Minesweeper and Sliding Tile. 

\FloatBarrier

\subsection{EEG Decoding}
\label{sec:bci}

EEG decoding assigns task-specific labels to multichannel recordings, such as motor-imagery classes, emotional states, sleep stages, or seizure indicators~\citep{barachant2012riemannian,lawhern2018eegnet}. Building on EEG context construction for frozen in-context predictors~\citep{cai2026eegcontext}, we test whether a frozen Lattice classifier can perform this decoding from numerical signal representations, without updating its pretrained parameters.

\paragraph{Constructing the predictive request.}
For a preprocessed trial $e_i\in\mathbb R^{C\times T}$ with label $y_i\in\{1,\ldots,K\}$, a tabulation $\tau$ produces feature rows $\tau(e_i)=(x_{iv})_{v=1}^{V_i}$, where $x_{iv}\in\mathbb R^d$. The Predictive Harness $\Phi_{\mathcal P}$ forms labeled context and query rows for a trial $e_\star$ to be decoded:
\[
  \ctx=\{(x_{iv},y_i):i\in\mathcal I_{\rm ctx},\ 1\leq v\leq V_i\},
  \qquad
  \qry=\{x_{\star v}\}_{v=1}^{V_\star}.
\]
Here $\delta$ specifies one categorical target ($m=1$) with $K$ classes, following Section~\ref{sec:notation}. Context trials come from the training split; query labels are unavailable to the predictor. Both sets use the same feature construction. Any shared state, such as a PCA projection or Riemannian reference, is fitted only on training-side data and held fixed for queries.

\begin{figure}[!htbp]
  \centering
  \includegraphics[width=\linewidth]{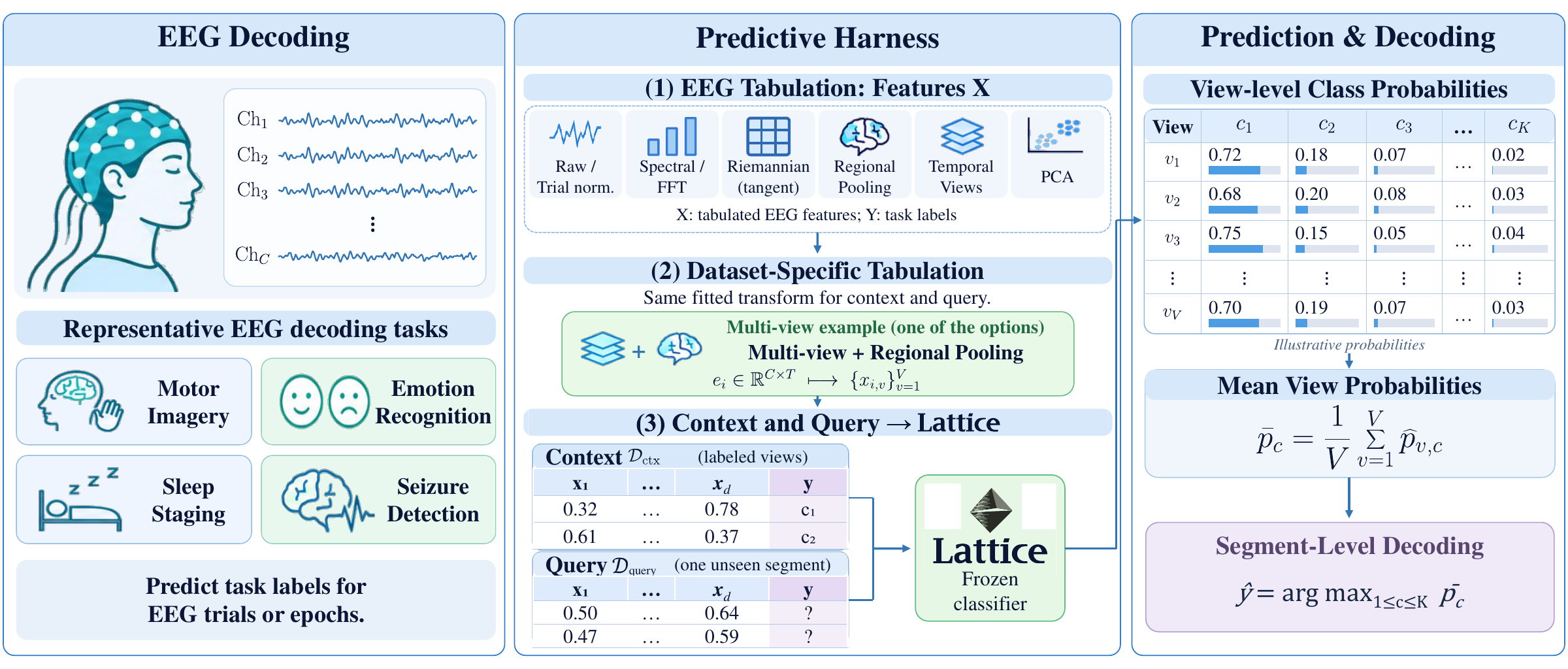}
  \caption{Predictive Harness for EEG decoding. The same tabulation maps labeled context and unlabeled query trials to feature rows. Frozen Lattice predicts class probabilities, which the readout aggregates into one label per original trial. The multi-view regional representation is one option; single-row representations use the same interface. Signals and probabilities are schematic.}
  \label{fig:eeg-decoding-workflow}
\end{figure}

\paragraph{Prediction and task output.}
Lattice returns a class-probability vector $\widehat p_v$ per query row. The readout $\Psi_{\mathcal P}$ averages these vectors and returns one label per original trial:
\[
  \overline p_c=\frac{1}{V_\star}\sum_{v=1}^{V_\star}\widehat p_{vc},
  \qquad
  \widehat y_\star=\arg\max_{c\in\{1,\ldots,K\}}\overline p_c.
\]
For a single-row representation, $V_\star=1$. Extra views provide evidence for the same label, rather than additional evaluation samples. Figure~\ref{fig:eeg-decoding-workflow} illustrates the process.

\paragraph{Evaluation.}
We evaluate complete test splits with bounded, class-balanced training contexts, eight ensemble members, and at most 1,000 features per member. The ten configurations fixed before this \model{} evaluation achieve a mean balanced accuracy of 69.99\%; balanced accuracy is the mean recall across classes. An additional study of 25 tabulations on six datasets examines representation sensitivity. Tabulations are selected through metric- and protocol-based routing, and the routed results are reported alongside the fixed configurations in Appendix~\ref{app:bci}. That appendix gives context sizes and further protocol details. Tables~\ref{tab:eeg-domain} and~\ref{tab:eeg-domain-pretrained} compare Lattice with specialized supervised EEG decoders and pretrained EEG models with downstream fine-tuning.

\begin{table}[ht]
\centering
\small
\setlength{\tabcolsep}{3pt}
\caption{Trial-level balanced accuracy (\%, higher is better) of Lattice and specialized supervised EEG decoders on ten EEG datasets. Reference scores are from archived reruns with task-specific training.}
\label{tab:eeg-domain}
\begin{tabular*}{\linewidth}{@{\extracolsep{\fill}}l*{8}{r}@{}}
\toprule
Dataset & Lattice & EEGNet & ST-Tr. & ContraWR & CNN-Tr. & FFCL & SPaRCNet & EEGConformer \\
\midrule
BCIC-IV-2a       & 43.92 & 28.82 & 44.18 & 25.00 & 32.20 & 50.52 & 48.70 & 39.50 \\
PhysioNet-MI     & 56.80 & 59.95 & 54.91 & 39.49 & 26.51 & 43.69 & 59.07 & 56.96 \\
BCIC2020-3       & 68.53 & 24.40 & 26.93 & 20.93 & 20.93 & 19.87 & 39.33 & 28.93 \\
FACED            & 43.67 & 27.55 & 14.77 & 11.11 & 11.11 & 19.82 & 33.11 & 48.81 \\
MentalArithmetic & 85.76 & 50.00 & 50.00 & 64.93 & 66.67 & 64.58 & 51.74 & 53.82 \\
CHB-MIT          & 84.77 & 52.12 & 71.31 & 65.22 & 60.19 & 68.81 & 55.70 & 54.02 \\
Siena            & 87.32 & 70.90 & 62.72 & 71.75 & 73.18 & 60.07 & 59.55 & 79.52 \\
ISRUC            & 70.19 & 69.51 & 75.80 & 77.33 & 37.30 & 73.49 & 71.33 & 71.99 \\
HMC              & 65.98 & 66.75 & 39.58 & 74.03 & 72.76 & 72.62 & 74.34 & 70.18 \\
Mumtaz2016       & 92.96 & 87.01 & 80.02 & 85.54 & 90.64 & 88.21 & 83.16 & 86.80 \\
\midrule
\textbf{Mean} & \textbf{69.99} & 53.70 & 52.02 & 53.53 & 49.15 & 56.17 & 57.60 & 59.05 \\
\bottomrule
\end{tabular*}
\end{table}

\begin{table}[ht]
\centering
\small
\setlength{\tabcolsep}{3pt}
\caption{Trial-level balanced accuracy (\%, higher is better) of Lattice and pretrained EEG decoders on ten EEG datasets. Reference scores are from archived reruns with task-specific fine-tuning.}
\label{tab:eeg-domain-pretrained}
\begin{tabular*}{\linewidth}{@{\extracolsep{\fill}}l*{5}{r}@{}}
\toprule
Dataset & Lattice & BIOT & LaBraM & CBraMod & CSBrain \\
\midrule
BCIC-IV-2a       & 43.92 & 25.35 & 29.69 & 47.48 & 50.17 \\
PhysioNet-MI     & 56.80 & 34.33 & 57.91 & 60.31 & 62.62 \\
BCIC2020-3       & 68.53 & 22.27 & 20.00 & 30.67 & 60.13 \\
FACED            & 43.67 & 21.74 & 30.07 & 41.08 & 55.39 \\
MentalArithmetic & 85.76 & 81.94 & 60.76 & 63.54 & 64.24 \\
CHB-MIT          & 84.77 & 69.66 &   --- & 73.16 & 74.01 \\
Siena            & 87.32 & 75.17 & 78.93 & 64.25 & 63.74 \\
ISRUC            & 70.19 & 77.76 & 76.33 & 77.84 & 78.50 \\
HMC              & 65.98 & 73.03 & 70.72 & 71.13 & 72.14 \\
Mumtaz2016       & 92.96 & 89.64 & 88.47 & 89.64 & 89.72 \\
\midrule
\textbf{Mean} & \textbf{69.99} & 57.09 & --- & 61.91 & 67.07 \\
\bottomrule
\end{tabular*}
\end{table}

\FloatBarrier

\subsection{Algorithm Selection for SAT Solvers}
\label{sec:sat-selection}

Algorithm selection chooses an algorithm for each problem instance~\citep{rice1976selection}. Selecting a satisfiability (SAT) solver is a prediction problem: different solvers can require vastly different runtimes on the same Boolean formula~\citep{xu2008satzilla,hutter2014runtime}. Given a solver portfolio and deadline $B$, the objective is to choose a solver that finishes within the budget. We formulate this as a set of binary prediction tasks, one for each candidate solver, rather than forcing each formula into a single mutually exclusive solver class. Multiple solvers can succeed on the same instance, and the deadline-success label remains observable even when a run is censored before its eventual completion.

\begin{figure}[!htb]
  \centering
  \includegraphics[width=\linewidth]{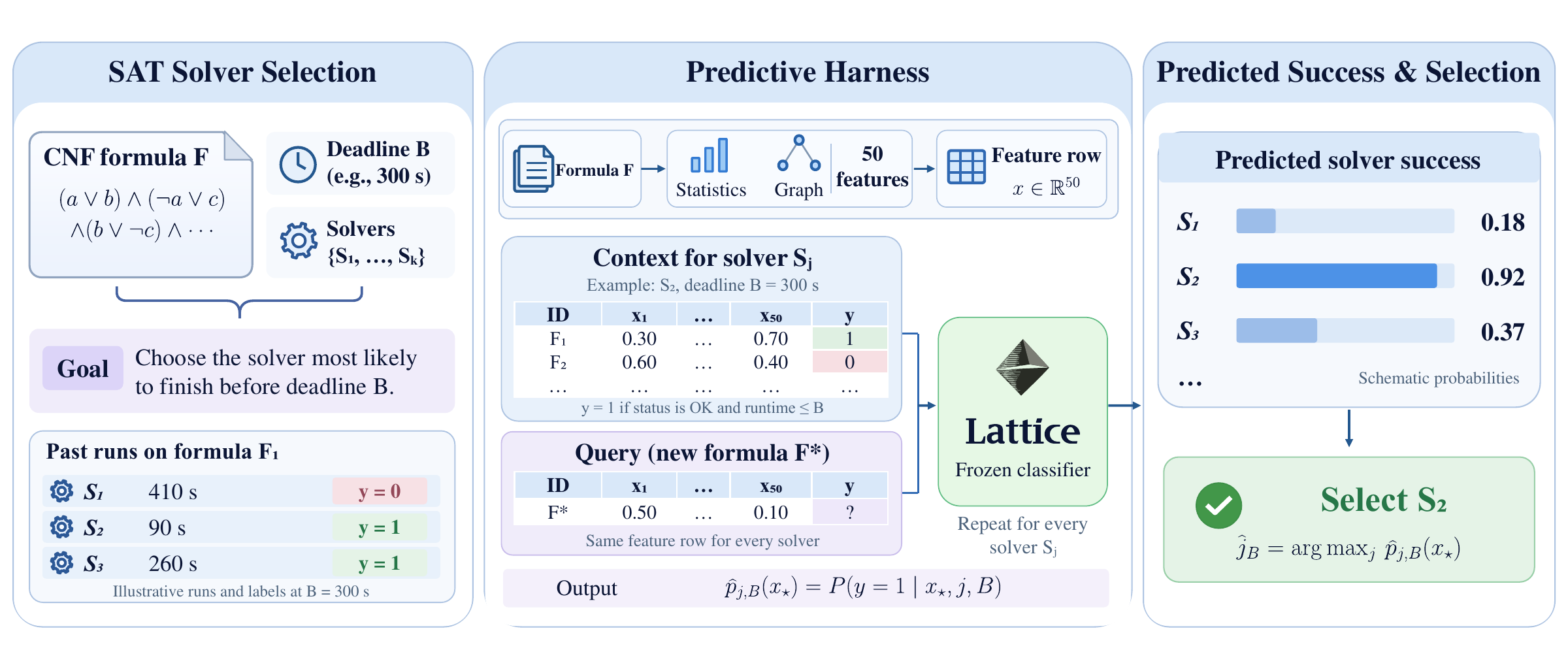}
  \caption{SAT solver selection and its Predictive Harness. Past formulas supply 50-feature context rows. The solver and deadline $B$ determine the binary success labels. Lattice predicts success for each solver using the same query feature row, and the selector runs the solver with the highest predicted probability. The formula, solver IDs, and scores are schematic.}
  \label{fig:sat-task-harness}
\end{figure}

\paragraph{Prediction under a deadline.}
The transformation $\Phi_{\mathcal P}$ represents each formula using 50 numerical features derived from its variables, clauses, and variable--clause graph. For formula $i$ and solver $j$, a recorded run supplies the label $y_{ij}^{(B)}$, which equals one when the solver finishes within deadline $B$ and zero otherwise. Each solver defines a binary classification task over the same formula features:
\[
  \ctx^{(j,B)}=\{(\mathbf x_i,y_{ij}^{(B)})\}_{i=1}^{K},
  \qquad \qry=\{\mathbf x_\star\}.
\]
The frozen Lattice classifier estimates the success probability $\widehat p_{j,B}(\mathbf x_\star)$ for every solver. The readout chooses
$\widehat j_B=\arg\max_j\widehat p_{j,B}(\mathbf x_\star)$.
Figure~\ref{fig:sat-task-harness} illustrates how the solver-selection task becomes a set of binary predictions.
Changing the deadline changes the labels and potentially the selected solver, without changing the formula representation or predictor parameters. For example, with 64 labeled formulas in SAT11-HAND, the model estimates success probabilities for 15 candidate solvers per test formula.

We evaluate solver choices by replaying recorded ASlib runs on SAT11-HAND (296 instances, 15 solvers) and SAT11-INDU~\citep{bischl2016aslib}. For INDU, the evaluated subset has 290 instances and 18 solvers after excluding ten instances solved during feature computation from the 300-instance scenario. The deadline applies to recorded \emph{solver execution time}, excluding feature extraction and predictor inference. A post-hoc oracle indicates the maximum attainable success coverage of the solver portfolio, rather than a deployable selection method.

\paragraph{Effective selection with limited labeled context.}
Table~\ref{tab:sat-context-sweep} measures selector success at a fixed 5,000-second solver deadline as the labeled context grows from one to 64 formulas. Each context size uses three draws and the same held-out formulas, with smaller contexts nested within larger ones. Lattice uses its frozen binary classifier. Comparators include nearest-neighbor prediction~\citep{stone1977nonparametric} and ridge regression~\citep{hoerl1970ridge}. These results compare the complete resulting selection procedures.

\begin{table}[!htbp]
\centering
\small
\setlength{\tabcolsep}{4pt}
\caption{SAT solver-selection success rate (\%) at a fixed 5{,}000-second solver deadline. Each cell averages three context draws on the same test set (68 HAND and 58 INDU formulas). Sizes are nested within each draw. Bold marks best values at each context size within a scenario, except when all methods tie. The post-hoc oracle reaches 79.41\% on HAND and 82.76\% on INDU.}
\label{tab:sat-context-sweep}
\begin{tabular}{@{}rrrrrrr@{}}
\toprule
$K$ & \textbf{Lattice} & ContextMean & 1-NN & 5-NN & Ridge & ExtraTrees \\
\midrule
\multicolumn{7}{@{}l}{\textbf{(a) SAT11-HAND} \hfill Success rate (\%, $\uparrow$)} \\
\addlinespace[2pt]
1 & 41.67 & 41.67 & 41.67 & 41.67 & 41.67 & 41.67 \\
4 & \textbf{50.49} & 45.59 & 46.57 & 45.59 & 40.69 & 46.57 \\
8 & \textbf{55.88} & 49.02 & 47.55 & 50.00 & 40.69 & 54.90 \\
16 & \textbf{58.82} & 39.22 & 44.12 & 49.02 & 50.49 & 49.02 \\
32 & \textbf{59.31} & 45.10 & 55.39 & 50.98 & 54.41 & 57.35 \\
64 & \textbf{69.12} & 54.41 & 59.31 & 61.76 & 60.29 & 66.18 \\
\midrule
\multicolumn{7}{@{}l}{\textbf{(b) SAT11-INDU} \hfill Success rate (\%, $\uparrow$)} \\
\addlinespace[2pt]
1 & 58.62 & 58.62 & 58.62 & 58.62 & 58.62 & 58.62 \\
4 & 58.62 & 58.62 & 58.62 & 58.62 & 58.62 & 58.62 \\
8 & \textbf{67.24} & 58.05 & 58.05 & 57.47 & 59.20 & 58.05 \\
16 & 62.07 & \textbf{66.09} & 57.47 & 58.62 & 60.34 & 63.79 \\
32 & \textbf{68.97} & 65.52 & 59.77 & 68.39 & 63.79 & 63.22 \\
64 & \textbf{68.97} & 64.94 & 60.34 & 65.52 & 64.37 & 62.64 \\
\bottomrule
\end{tabular}
\end{table}

On SAT11-HAND, Lattice leads the displayed methods at each context size from $K=4$ to $64$. With 64 labeled formulas, it achieves a success rate of 69.12\%, compared with 66.18\% for ExtraTrees~\citep{geurts2006extratrees}. At $K=32$, Lattice reaches 59.31\%, followed by ExtraTrees at 57.35\%.

On SAT11-INDU, Lattice leads at $K=8$ with 67.24\% and reaches the highest displayed success rate, 68.97\%, at both $K=32$ and $64$. At $K=16$, ContextMean attains 66.09\%, compared with 62.07\% for Lattice. All methods tie at $K=1$ on both datasets under the constant-label rule, and the INDU methods also tie at $K=4$. The results demonstrate that pretrained prediction can support effective solver selection with only a small labeled history. They also show that selection accuracy need not increase monotonically with context size, because additional observations can change which solver receives the highest predicted probability. Appendix~\ref{app:sat-selection} contains the separate deadline sweep and the paired analysis on resplit test sets.

\subsection{Causal Effect Estimation}
\label{sec:causal-effects}

Causal effect estimation seeks to quantify the effects of interventions by comparing potential outcomes under different treatment assignments~\citep{kunzel2019metalearners}. Although only factual outcomes are observed, conditional outcome prediction provides a natural way to estimate treatment effects under standard causal identification assumptions. This prediction-based approach was also explored in CausalPFN~\citep{balazadeh2025causalpfn}, which evaluates TabPFN v2 as a general-purpose regression baseline by using its predictions to approximate conditional expected potential outcomes (CEPOs). Following this formulation, we investigate whether \model{} can support causal effect estimation using its general-purpose predictive capabilities, without causal-specific pretraining or downstream parameter updates.

\begin{figure}[!htbp]
  \centering
  \includegraphics[width=\linewidth]{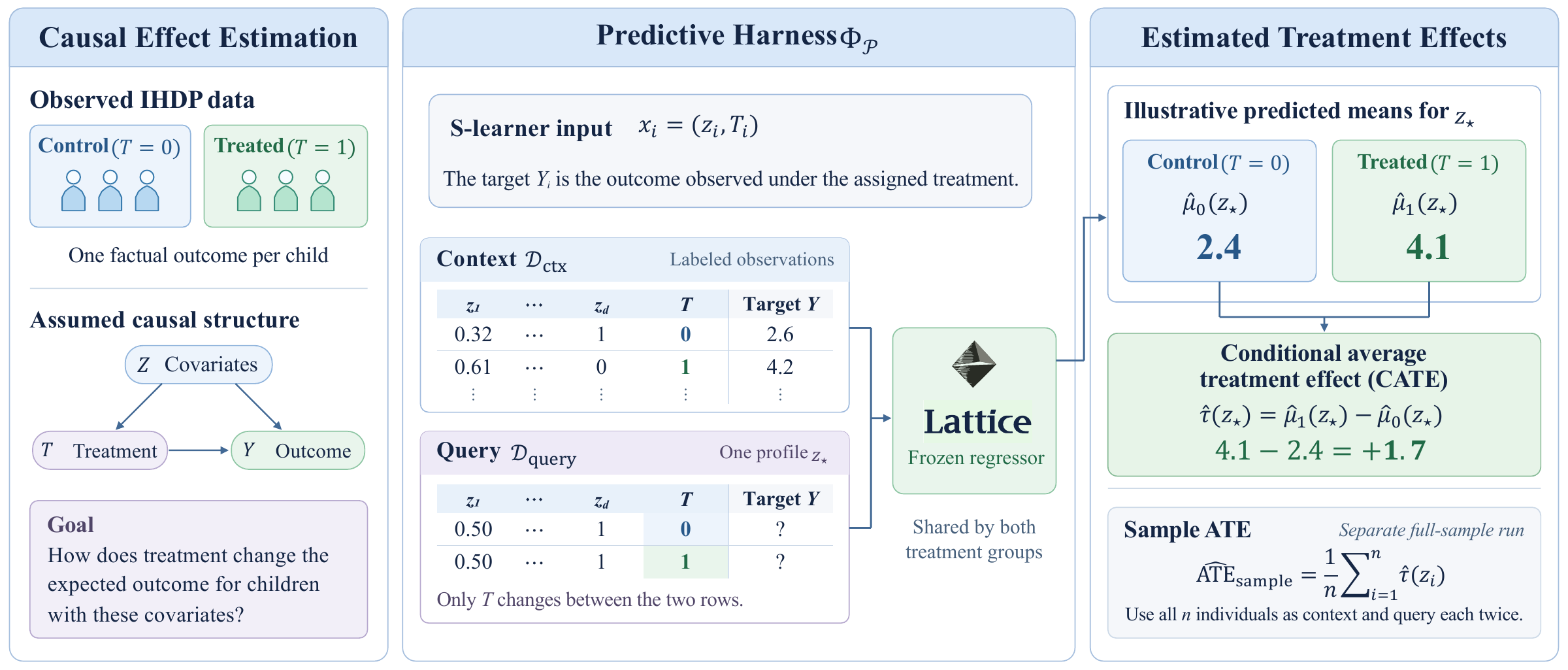}
  \caption{S-learner Predictive Harness. Observed covariates, treatment assignments, and factual outcomes form the labeled context. Two queries duplicate the individual's pretreatment covariates and set $T=0$ and $T=1$. The estimated conditional average treatment effect is the predicted treatment outcome minus the predicted control outcome.}
  \label{fig:causal-harness}
\end{figure}

\paragraph{Treatment-conditioned prediction.}
We adopt the standard S-learner formulation~\citep{kunzel2019metalearners}, which incorporates treatment assignment as an additional input feature and estimates potential outcomes using a shared regression model.

On IHDP~\citep{hill2011ihdp,shalit2017tarnet}, let $z_i$ denote the
25 pretreatment covariates and $T_i \in \{0,1\}$ the assigned treatment.
In the notation of Section~2.1, the input is $x_i = (z_i, T_i)$ and
the regression target $y_i = Y_i$ is the outcome observed under that
assignment. For a query profile $z_\star$, the Predictive Harness holds
the covariates fixed and varies only the treatment indicator, giving
\[
  \ctx = \{(x_i, y_i)\}_{i=1}^{n},
  \qquad
  \qry = \{(z_\star, 0), (z_\star, 1)\}.
\]
The same frozen \model{} regressor estimates the mean outcome for this
profile under control, $\widehat{\mu}_0(z_\star)$, and under treatment,
$\widehat{\mu}_1(z_\star)$. Under consistency, conditional exchangeability
given the covariates, and overlap, the conditional average treatment effect
(CATE) for this profile is estimated by
\[
  \widehat{\tau}(z_\star)
  = \widehat{\mu}_1(z_\star) - \widehat{\mu}_0(z_\star).
\]

This transformation allows causal effect estimation to be performed through ordinary tabular regression, with the observational data supplying task-specific information through in-context learning. Unlike CausalPFN, which is explicitly pretrained for causal estimation, \model{} directly reuses its standard regression checkpoint.

Figure~\ref{fig:causal-harness} illustrates the two queries and the resulting outcome contrast.

\paragraph{Results on IHDP.}
We evaluate \model{} on 100 semi-synthetic IHDP realizations, each comprising 672 labeled context individuals and 75 held-out query individuals. As shown in Table~\ref{tab:causal-effects}, \model{} achieves a mean precision in estimation of heterogeneous effects (PEHE) of $0.4597\pm0.0813$, outperforming the locally re-evaluated CausalPFN's $0.5795\pm0.0702$ on the same realizations.

Across the 100 IHDP realizations, the mean paired reduction in PEHE
for \model{} relative to CausalPFN is $0.1198$, with a 95\% bootstrap
confidence interval of $[0.0655, 0.1703]$.

We estimate the sample average treatment effect (ATE) in a separate
full-sample evaluation. All 747 individuals and their observed outcomes
form the labeled context. For each of these individuals, we query
\model{} under both $T=0$ and $T=1$. We subtract the predicted control
outcome from the predicted treatment outcome for each individual and
average these differences to estimate the sample ATE. Across the 100
realizations, the mean absolute error of this estimate is
$0.0875 \pm 0.0064$.

\begin{table}[!htbp]
\centering
\small
\setlength{\tabcolsep}{5pt}
\caption{IHDP PEHE over 100 realizations, mean $\pm$ standard error (lower is better). Lattice and the locally re-evaluated CausalPFN use the same realizations; Lattice uses an S-learner, while CausalPFN uses its native estimator. }
\label{tab:causal-effects}
\begin{tabular}{@{}lc@{\hspace{20pt}}lc@{}}
\toprule
Method & PEHE $\downarrow$ & Method & PEHE $\downarrow$ \\
\midrule
\textbf{Lattice} & $0.4597\pm0.0813$ & CausalPFN & $0.5795\pm0.0702$ \\
T-Learner & $1.73\pm0.30$ & TarNet & $1.82\pm0.14$ \\
DA-Learner & $2.07\pm0.36$ & DragonNet & $2.16\pm0.25$ \\
RA-Net & $2.35\pm0.19$ & BART & $2.50\pm0.39$ \\
S-Learner & $2.57\pm0.41$ & X-Learner & $3.31\pm0.51$ \\
GRF & $3.67\pm0.61$ & Forest DR Learner & $4.02\pm0.67$ \\
Forest DML & $4.53\pm0.73$ & & \\
\bottomrule
\end{tabular}
\end{table}

\FloatBarrier

\subsection{Black-Box Optimization}
\label{sec:bbo}

Black-box optimization illustrates how frozen predictive distributions can guide the allocation of an expensive evaluation budget~\citep{jones1998ego}. Each trial supplies a new labeled example, letting Lattice act as a surrogate model without fitting parameters to the objective. Candidate predictions drive an acquisition rule that selects the next evaluation and feeds its measured outcome back into context. We follow the surrogate-based approach of \citet{muller2023pfns4bo}.

\begin{figure}[!htbp]
  \centering
  \includegraphics[width=\linewidth]{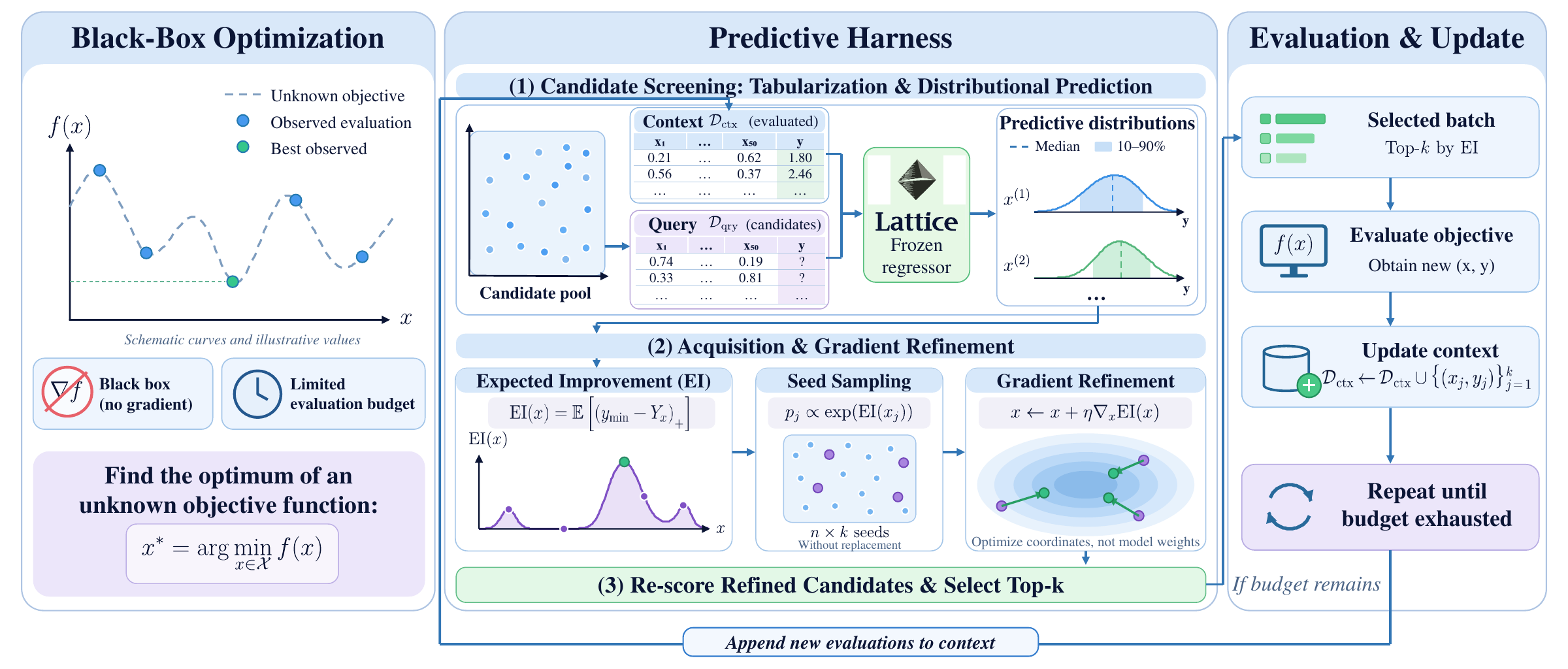}
  \caption{Predictive Harness for black-box optimization. Frozen Lattice predicts objective quantiles for unevaluated candidates given the observed context. Expected improvement ranks candidates for evaluation. The resulting observations expand the context for the next iteration. The curves depict a schematic minimization example.}
  \label{fig:bbo-harness}
\end{figure}

\paragraph{Prediction and acquisition.}
The transformation $\Phi_{\mathcal P}$ encodes candidate coordinates as numerical features. Observed evaluations $(\mathbf x_i,y_i)$ form $\ctx$, and unevaluated candidates form $\qry$. Lattice returns a predictive distribution $Y_{\mathbf x}$ for each candidate, which is used to compute expected improvement (EI)~\citep{jones1998ego} relative to the best observed objective:
\[
  \mathrm{EI}(\mathbf x)=
  \begin{cases}
    \mathbb E[(y_{\min}-Y_{\mathbf x})_{+}], & \text{minimization},\\
    \mathbb E[(Y_{\mathbf x}-y_{\max})_{+}], & \text{maximization},
  \end{cases}
\]
where $y_{\min}$ and $y_{\max}$ denote the best observed values on the surrogate's objective scale and $(z)_{+}=\max(z,0)$. The acquisition routine evaluates and refines candidate coordinates before selecting a batch. It optimizes the proposed search coordinates, not Lattice's pretrained parameters. Completed evaluations supply new context labels for subsequent rounds.
Figure~\ref{fig:bbo-harness} shows the resulting optimization loop for minimization.

\paragraph{Evaluation settings.}
We assess continuous minimization on COCO/BBOB~\citep{hansen2021} and hyperparameter optimization on HPO-B~\citep{arango2021}. Our COCO/BBOB evaluation uses its 24 functions at dimensions $d\in\{3,5,10\}$, instance 1, and $100d$ function evaluations per task, for 72 tasks in total. It spans separable, ill-conditioned, and multimodal landscapes. The evaluated Lattice procedure uses rank-transformed objective values and an EI acquisition variant.

Our HPO-B evaluation covers 86 search-space--dataset pairs in each of two modes. The continuous mode uses an XGBoost~\citep{chen2016xgboost} response surface fitted to recorded trials; the discrete mode evaluates catalogued configurations. Both allocate 100 objective evaluations per task, and the surrogate predicts normalized validation accuracy. Five classical derivative-free optimizers provide references under matching objective-evaluation budgets.

\paragraph{Strong optimization performance under limited evaluations.}
On COCO/BBOB, Lattice reaches a 1\% relative objective gap on 32 of 72 tasks, compared with 29 for CMA-ES~\citep{hansen2001cmaes}, while using a lower mean capped fraction of the evaluation budget (67.36\% versus 70.73\%). Its pooled trimmed terminal gap is 0.0565, compared with 0.0683 for CMA-ES, a 17.2\% reduction (Table~\ref{tab:bbo}). The advantage is especially pronounced on several challenging function families: Lattice records a gap of 0.5666 versus 4.5199 on highly conditioned unimodal functions $f_{10}$--$f_{14}$, and 0.0435 versus 0.1244 on $f_{15}$--$f_{19}$. CMA-ES obtains a smaller gap on $f_{20}$--$f_{24}$.

The HPO-B results also show substantial improvements. Lattice achieves mean normalized regret of 0.0314 in continuous search and 0.0414 in discrete search, corresponding to reductions of 41.9\% relative to PSO~\citep{kennedy1995pso} and 19.3\% relative to TwoPointsDE, the strongest classical references in the respective modes. At the 0.95 normalized-accuracy threshold, Lattice succeeds on 72 of 86 continuous tasks and 63 of 86 discrete tasks, compared with the strongest classical counts of 65 and 58. Its mean capped evaluation counts are 28.93 and 37.98, respectively.

At the stricter 0.99 target in discrete search, TwoPointsDE succeeds on 36 tasks and Lattice on 33, illustrating the variation across attainment thresholds. 
Appendix Figure~\ref{fig:bbo-endpoint-quality} provides terminal-error comparisons across function families and search modes. Together, these results show that Lattice can serve as an effective frozen surrogate in sequential optimization, combining strong endpoint quality with efficient use of objective evaluations.

\begin{table}[!htbp]
\centering
\small
\caption{Final optimization quality at the evaluation budget. BBOB reports the trimmed relative gap for each function group and the pooled 72 tasks. HPO-B reports mean normalized regret over 86 tasks per mode. Each column compares Lattice with five classical optimizers. Lower is better. Bold values mark the column minima.}
\label{tab:bbo}
\setlength{\tabcolsep}{3.4pt}
\begin{tabular}{@{}lrrrrrrrr@{}}
\toprule
 & \multicolumn{6}{c}{COCO/BBOB} & \multicolumn{2}{c}{HPO-B} \\
\cmidrule(lr){2-7}\cmidrule(l){8-9}
Method & \(f_{1:5}\) & \(f_{6:9}\) & \(f_{10:14}\) & \(f_{15:19}\) & \(f_{20:24}\) & Pooled & Cont. & Disc. \\
\midrule
\textbf{Lattice} & \textbf{0.0125} & \textbf{0.0130} & \textbf{0.5666} & \textbf{0.0435} & 0.1222 & \textbf{0.0565} & \textbf{0.0314} & \textbf{0.0414} \\
\addlinespace[3pt]
CMA-ES & 0.0488 & 0.0132 & 4.5199 & 0.1244 & \textbf{0.1152} & 0.0683 & 0.0654 & 0.0760 \\
(1+1)-ES & 3.8587 & 0.0242 & 11.50 & 0.1867 & 0.1202 & 0.1511 & 0.0548 & 0.0624 \\
TwoPointsDE & 0.2373 & 0.2477 & 53.07 & 0.1298 & 0.1358 & 0.2820 & 0.0576 & 0.0513 \\
Random search & 5.5070 & 4.6267 & 580.91 & 0.1836 & 0.3376 & 3.6692 & 0.0735 & 0.0799 \\
PSO & 36.57 & 35.74 & 977.08 & 0.2549 & 0.3281 & 8.7933 & 0.0540 & 0.0711 \\
\bottomrule
\end{tabular}
\end{table}

\FloatBarrier

\section{Conclusion}
\label{sec:conclusion}

We presented \model{}, a family of predictive foundation models that learns reusable predictive capabilities through large-scale synthetic pretraining and in-context learning. Across TabArena, TALENT, BeyondArena, and TabBench-Bio, \model{} demonstrates strong performance on heterogeneous classification and regression tasks, with particularly substantial improvements in regression. The two model scales, \model{} and \mini{}, achieve competitive or superior predictive performance compared with tabular foundation models of comparable or larger size, offering favorable trade-offs between predictive accuracy and computational efficiency. These results demonstrate the effectiveness of large-scale pretraining in acquiring reusable predictive capabilities that adapt to new tasks through labeled context without fine-tuning.

Building on this predictive foundation, we extended the model family along two complementary dimensions. First, \mt{} enables native multi-output prediction through shared representations and target-specific interactions, supporting heterogeneous prediction objectives and flexible quality--cost trade-offs. Second, the tabular-pretrained \model{} classifier transfers directly to frozen embeddings from other modalities, outperforming linear probing, nearest class means, and TabPFN-3.5 across all six evaluated encoders at 4, 8, and 16 shots. Together, these results demonstrate that pretrained predictive capabilities can generalize beyond conventional single-output tabular learning, spanning different target structures and input representations.

Finally, we introduced the Predictive Harness to extend pretrained predictive capabilities to broader application domains. Through tabularization and task-specific readout, the framework connects diverse application problems to a unified context--query prediction interface and converts predictions into domain-specific outputs or decisions. Across robotic manipulation, causal effect estimation, EEG decoding, SAT solver selection, game-based decision making, and black-box optimization, we demonstrated how reusable predictive models can support diverse prediction and decision-making workflows. Collectively, our findings establish \model{} as a foundation for general-purpose predictive systems, where pretrained predictive capabilities can be flexibly combined with different representations, task formulations, and decision procedures to address a broad range of real-world problems, paving the way toward general-purpose predictive intelligence.

\FloatBarrier
\phantomsection
\addcontentsline{toc}{section}{References}
\bibliographystyle{unsrtnat}
\bibliography{references}

\appendix
\section{Benchmark and Evaluation Protocols}
\label{app:protocols}

\subsection{Single-Output Benchmarks}

\paragraph{TabArena.}
The official snapshot is the public Space revision \texttt{87bdf9f8} of 20 November 2026: 51 datasets and 816 splits (594 classification and 222 regression). The published model pool contains 112 entries overall, 110 classification entries, and 107 regression entries. We downloaded the 62 per-split artifacts listed by the official repository, verified each file against its published MD5, and consolidated 89,154 per-split rows, of which 726 use the board's imputation setting. The maximum-likelihood Bradley--Terry~\citep{hunter2004bradleyterry} Elo anchors default RandomForest~\citep{breiman2001randomforests} at 1,000, and our fit reproduces every published rating exactly at the displayed precision for all three pools. Paired summaries match on dataset and fold, average benchmark errors over the matched splits for each method within each dataset, and count wins across datasets. 

\paragraph{TabArena inference times.}
We use the recorded prediction times from the same maintainer run for both sizes. For each split, we divide its prediction time by the dataset's mean test-fold size and rescale to 1,000 rows. We average the normalized times over splits within each dataset and take the median across datasets within each task pool. 

\paragraph{TALENT.}
Each size completes 4,500 runs across 300 datasets with eight inference members. We exclude 26 development datasets reconstructed by matching TALENT dataset names to the TabPFNv2 supplementary material referenced by TabICL v2, and 12 additional classification datasets with more than ten classes. The retained set comprises 113 binary classification, 60 multiclass classification, and 89 regression datasets. Each dataset contributes the mean accuracy or RMSE over seeds 0--14. 

The classification, regression, and combined Elo pools contain 48, 50, and 41 entries, respectively. The archived sequential Elo~\citep{elo1978rating} uses an initial rating of 1,500, \(K=32\), and 30 shuffled dataset orders with seed 42. Method columns retain their archived order. For each dataset, the implementation updates each pair in both ordered directions. The appendix Bradley--Terry sensitivity fit uses the same task-specific score matrix, with RandomForest anchored at 1,000. Baselines retain their archived tuning and ensemble budgets. The \href{https://huggingface.co/spaces/LAMDA-Tabular/TALENT-leaderboard}{public TALENT-300 leaderboard} uses the full 300-dataset set and also reports an Elo based on regularized Bradley--Terry with equal dataset weight and missing pairwise comparisons skipped.

\paragraph{BeyondArena.}
The core2k grid has 2,000 splits over 142 datasets. Both sizes lack the single split for Home Credit Default Stability, and \mini{} also lacks the single Maps Router ETA split. Matching by dataset and fold, with checks on metric and problem type, gives 1,445 classification splits over 97 datasets and 553 regression splits over 43 datasets for the joint fit. The formal pool includes both sizes and 43 reference entries. Missing reference scores are filled with the default RandomForest score on the same dataset and split; the two Lattice entries are fully measured. TabFM, LimiX-2-1016 and EXAONE-Tabular each have 36 filled splits. Dataset-level paired comparisons exclude filled scores. The separate \model{} sensitivity analysis starts with 36 entries on its 1,999 measured splits and refits on 1,962 splits with first the same 36 entries and then all 44. Bradley--Terry assigns equal total weight to each dataset, divided evenly across its matched splits, and anchors default XGBoost at 1,000. Temporal and grouped strata follow the run metadata's time and group keys.

\paragraph{TabBench-Bio.}
\label{app:tabbench-bio-protocol}
The supplied reports contain separate evaluations of \model{} and \mini{} against the TabBench-Bio v1.4.0 reference release (20 November 2026). We report their reference-cell exports and use the combined report to summarize coverage and matched target scores. 

The protocol~\citep{kreuer_tabbench_bio_2026} crosses feature caps of 2,000, 10,000, 25,000, and all available features with training-sample caps of 20, 50, 100, 200, 500, 1,000, and the full training split. Every cell uses the same five held-out folds for a given target. The benchmark uses group-aware splits where group identifiers are available and stratifies classification where applicable. Feature eligibility is fitted on the budgeted training fold by filtering columns with excessive missingness. A seeded ordering defines nested feature caps within that fold and sample budget. Training rows are subsampled within classes for classification and at random for regression. Target eligibility and the features retained after filtering can vary with the sample budget. At the 10,000-feature, 100-row reference cell, the snapshot covers \BioTargets{} prediction targets.

The reference pool includes standard linear, tree, neural, and pretrained tabular baselines, selected tuned variants, and an AutoGluon~\citep{erickson2020autogluon} reference. The benchmark uses a one-hour fitting budget. Tuned entries select from a predefined grid on a training-only holdout and refit the chosen configuration on the outer training fold. Under strict scoring, attempted failures use the constant-predictor score at the same cell, and design skips remain outside the comparison for that model.

The benchmark fits Bradley--Terry Elo to within-fold model comparisons using macro-F1 for classification and RMSE for regression. Wins, ties, and losses contribute 1, 0.5, and 0, and each target receives equal total weight across its folds. Each of 2,000 target-bootstrap~\citep{efron1979bootstrap} draws anchors Random Forest at 1,000. The reported point estimates are rounded bootstrap medians and the intervals are the 2.5th and 97.5th percentiles. The two source fits use a common set of reference configurations, with one Lattice size added to each fit. The displayed Elo intervals are relative to the Random Forest anchor. The combined export recomputes descriptive normalized scores and average ranks on the merged score table and preserves the Elo and intervals from the source fits. The benchmark website is \url{https://tabbench-bio.eu/}.

\subsection{Multi-Output Benchmarks}
\label{app:mt-protocol}

\paragraph{Fixed splits and dataset inventory.}
For each MDC and MTR dataset, we use one fixed 80/20 train--test split. Each method receives the same training rows and predicts the same held-out rows in source order. The benchmark manifest binds each dataset identifier to its split file and checksum. Validation, recipe selection, and refitting use only training-side data.

The 25 MDC datasets are Adult,
BeLaE,
CoIL2000,
DeepFashion,
Default,
Disfa,
Edm,
Enb,
Fera,
Flare1,
Flickr,
Jura,
Oes10,
Oes97,
Pain,
Rf1,
Scm1d,
Scm20d,
Song,
TIC2000,
Thyroid,
Voice,
WQanimals,
WQplants,
and WaterQuality.
The 18 MTR datasets are andro,
atp1d,
atp7d,
edm,
enb,
jura,
oes10,
oes97,
osales,
rf1,
rf2,
scm1d,
scm20d,
scpf,
sf1,
sf2,
slump,
and wq. Predictive aggregates require all 25 MDC or 18 MTR datasets.

\paragraph{Metrics.}
Hamming score averages the fraction of correct predictions for each target across all targets. For macro-F1, we compute macro-F1 over the registered class domain for each target, with undefined class F1 set to zero, and average across targets. For regression target \(j\), we compute
\[
  \mathrm{RRMSE}_j =
    \sqrt{\frac{\sum_{r=1}^q(\hat y_{n+r}^{(j)}-y_{n+r}^{(j)})^2}
                {\sum_{r=1}^q(\bar y_{\mathrm{ctx}}^{(j)}-y_{n+r}^{(j)})^2}},
\]
where \(\bar y_{\mathrm{ctx}}^{(j)}\) is the mean of target \(j\) over the complete outer training set. aRRMSE averages the target ratios for each dataset. The reported comparisons use complete, finite dataset-level scores and weight each dataset equally. The paired analyses use the same dataset and split for both methods.

\paragraph{\mt{} grouping and ensemble.}
The four joint settings use the same pretrained checkpoint, with eight ensemble members per dataset. Fitting provides the labeled context and preprocessing statistics with frozen model parameters. Each member uses a seeded random permutation of target indices, splits it into \(\lceil m/g\rceil\) nearly equal groups for finite \(g\), and uses a seeded permutation of the order within each group. With \(g=\mathrm{all}\), the target order can vary within one group. Group outputs are indexed by the original target identifiers. The wrapper aligns any permuted class labels, averages the eight probabilities for each class, and selects the most probable class. For continuous targets, it inverts target transforms before averaging and uses the training value for constant training targets.

\paragraph{External TFMs and fitted baselines.}
For single-output TFMs, the benchmark provides the same features to each target's prediction task with its own context labels, then combines predictions in target order. The main figures use the registered defaults, including the Fast preset for TabPFN-3.5-Fast and the Small checkpoint with eight ensemble members for Kumo-Tabular-Small. TabPFN-3.5-Fast uses its registered automatic ensemble configuration. The fitted baselines use separate per-target learners or a joint model. For each baseline with HPO, the benchmark evaluates 16 registered configurations with five folds within the training set, selects by the training-side validation scores, and refits on the full outer training set before predicting held-out rows once.

\paragraph{Recorded workflow time.}
\label{app:mt-timing}
The workflow time is fit or context preparation plus the first prediction across the full target set, including the entire configured ensemble. We compute a geometric mean of per-dataset totals. TFM points use fixed inference configurations. For tuned baselines, the workflow cost includes the 80 training-fold fits and validation predictions, followed by the final refit and first test prediction. Queueing, retries, scoring, and writing outputs are outside the recorded workflow. The dedicated TFM timing protocol excludes model construction and weight initialization. The combined archive uses the available fit boundaries and has no common cold-start measurement.

The \mt{} curves use complete, directly measured runs on A100 PCIe 40\,GB GPUs, with a dedicated GPU, eight physical CPU cores and two compute threads per job. The pinned inference environment was verified on Linux with Python 3.12.3, PyTorch 2.9.1 and CUDA 12.6. For some non-TFM methods, separate jobs ran concurrently on different GPUs on the same host. Competition for shared CPU resources may have biased these timing measurements.

\subsection{Frozen Embedding Benchmarks}

The image suite comprises ten datasets---Caltech-101, DTD, EuroSAT, FGVC-Aircraft,
Food-101, Oxford Flowers, Oxford-IIIT Pets, Stanford Cars, SUN397, and UCF101---and the
audio suite comprises six---CREMA-D, RAVDESS, Speech Commands, ESC-50, UrbanSound8K, and
GTZAN. All four image encoder panels are evaluated on the same ten datasets, and both
audio panels on the same six.

The image suite uses ten-way episodes with a fixed test split. Encoders are DINOv3 ViT-L/16 (1,024 dimensions), DINOv3 ViT-B/16 (768), SigLIP 2 Large/16-256 (1,024), and EmbeddingGemma 2~\citep{embeddinggemma22026} (768). All four image aggregates use the same ten datasets.

The audio suite contains six datasets. The recorded protocol specifies 50 seeds, up to ten classes, and the prescribed folds where applicable. CLAP larger-general~\citep{laion2023largerclap} produces 512-dimensional embeddings, and EmbeddingGemma 2 audio produces 768-dimensional embeddings. Episode support and query identities are shared across predictors for a given dataset, way, shot, and seed. The encoders are frozen, and their recorded configurations match across methods.

LP fits logistic regression with $C=1$ on frozen representations without per-dimension standardization. NCM predicts using class means estimated from the labeled support. Accuracy is averaged over datasets. The reported panels use 2, 4, 8, and 16 support examples per class.

\section{Additional Experimental Results}
\label{app:results}

\subsection{TALENT Rating Sensitivity}
The rank comparison uses the same task pools as the archived main-text ratings. The separate 52-method sensitivity fit includes partial-coverage methods and uses a RandomForest fallback for missing scores.
\begin{table}[H]
\centering
\small
\caption{TALENT ranks for selected methods under sequential Elo and Bradley--Terry. The two fits within each task use the same dataset-level scores and 48-entry classification or 50-entry regression pool. In the regression Bradley--Terry fit, LimiX-2 and the default TabPFN-3.5 configuration tie for fifth.}
\label{tab:talent-rating-sensitivity}
\begin{tabular}{@{}lcccc@{}}
\toprule
Method & \shortstack{Classification\\Archive Elo} & \shortstack{Classification\\Bradley--Terry} & \shortstack{Regression\\Archive Elo} & \shortstack{Regression\\Bradley--Terry} \\
\midrule
Kumo Large & 1 & 1 & 1 & 1 \\
Kumo Medium & 2 & 3 & 2 & 2 \\
LimiX-2 & 3 & 2 & 3 & 5 \\
\model{} & 4 & 7 & 4 & 4 \\
TabFM & 5 & 4 & 12 & 10 \\
TabPFN-3.5 & 7 & 6 & 7 & 5 \\
\mini{} & 10 & 10 & 8 & 9 \\
\bottomrule
\end{tabular}
\end{table}

\FloatBarrier
\subsection{Paired Results and Coverage}
\label{app:full-leaderboards}

The TabArena paired panel shows the breadth of the comparisons; the TALENT paired-gain distribution appears in Section~\ref{sec:talent-results}. Table~\ref{tab:beyond-coverage} traces the effect of changing the evaluation grid first and then expanding the comparison pool on that fixed grid.

\begin{table}[H]
\centering
\small
\caption{Historical TabArena paired results on the official 20 November 2026 pool; both Lattice sizes use eight members. Cells give \model{} wins/ties/losses and its median paired gain. Positive gains favor \model{}. Binary gains are AUC percentage points (pp). Multiclass and regression gains are relative reductions in log loss and RMSE. CatBoost is tuned and ensembled. Both external foundation models use default configurations.}
\label{tab:tabarena-task-pairs}
\begin{tabular}{@{}lrcccc@{}}
\toprule
Task type & \(n\) & \shortstack{CatBoost\\(tuned ensemble)} & TabPFN-3.5 & Kumo-Tabular & \mini{} \\
\midrule
Binary & 30 & \shortstack{27/0/3\\\(+0.58\,\mathrm{pp}\)} & \shortstack{5/0/25\\\(-0.11\,\mathrm{pp}\)} & \shortstack{3/0/27\\\(-0.25\,\mathrm{pp}\)} & \shortstack{26/0/4\\\(+0.08\,\mathrm{pp}\)} \\
\addlinespace[3pt]
Multiclass & 8 & \shortstack{8/0/0\\\(+11.61\%\)} & \shortstack{4/0/4\\\(-0.20\%\)} & \shortstack{2/0/6\\\(-1.76\%\)} & \shortstack{7/0/1\\\(+1.64\%\)} \\
\addlinespace[3pt]
Regression & 13 & \shortstack{13/0/0\\\(+5.72\%\)} & \shortstack{7/0/6\\\(+0.17\%\)} & \shortstack{0/0/13\\\(-1.27\%\)} & \shortstack{13/0/0\\\(+1.26\%\)} \\
\bottomrule
\end{tabular}
\end{table}

\begin{figure}[!htbp]
  \centering
  \includegraphics[width=\linewidth]{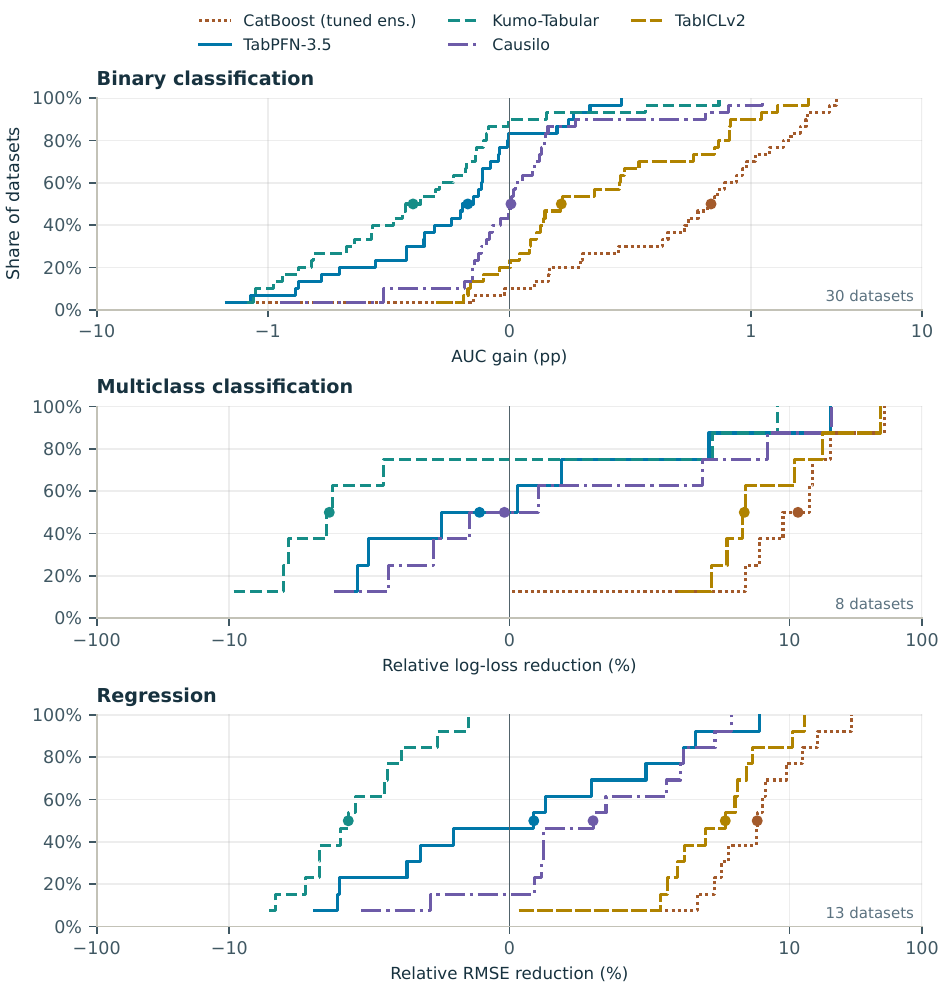}
  \caption{Dataset-level paired performance gains of \model{} against five reference methods on TabArena. Each curve shows the empirical distribution of paired gains after averaging evaluation splits within each dataset, with a marker indicating the median. Binary classification uses ROC AUC differences in percentage points, while multiclass classification and regression use relative reductions in log loss and RMSE, respectively. Positive values favor \model{}. CatBoost is a tuned ensemble, while the pretrained references use their default configurations. The Lattice result shown is from the earlier eight-member evaluation.}
  \label{fig:tabarena-paired-gains}
\end{figure}

\begin{table}[!htbp]
\centering
\small
\caption{BeyondArena coverage sensitivity on observed split scores. The middle row within each task keeps the full-coverage entries on the shared grid to separate the two changes. Cells in the last column show Elo (rank/pool size) with default XGBoost at 1,000.}
\label{tab:beyond-coverage}
\begin{tabular}{@{}llrrc@{}}
\toprule
Task & Pool & Datasets & Splits & \model{} \\
\midrule
Classification & Full-coverage entries, measured grid & 97 & 1,445 & 1,259.9 (9/36) \\
Classification & Same entries, shared grid & 85 & 1,423 & 1,344.8 (9/36) \\
Classification & All entries, shared grid & 85 & 1,423 & 1,339.5 (12/44) \\
Regression & Full-coverage entries, measured grid & 44 & 554 & 1,325.5 (8/36) \\
Regression & Same entries, shared grid & 35 & 539 & 1,471.1 (3/36) \\
Regression & All entries, shared grid & 35 & 539 & 1,470.1 (4/44) \\
Overall & Full-coverage entries, measured grid & 141 & 1,999 & 1,277.9 (9/36) \\
Overall & Same entries, shared grid & 120 & 1,962 & 1,377.2 (9/36) \\
Overall & All entries, shared grid & 120 & 1,962 & 1,373.1 (11/44) \\
\bottomrule
\end{tabular}
\end{table}

\FloatBarrier

\subsubsection{Pairwise Dataset Win Rates}

\begin{figure}[!htbp]
  \centering
  \includegraphics[
    width=\linewidth,
    height=.5\textheight,
    keepaspectratio
  ]{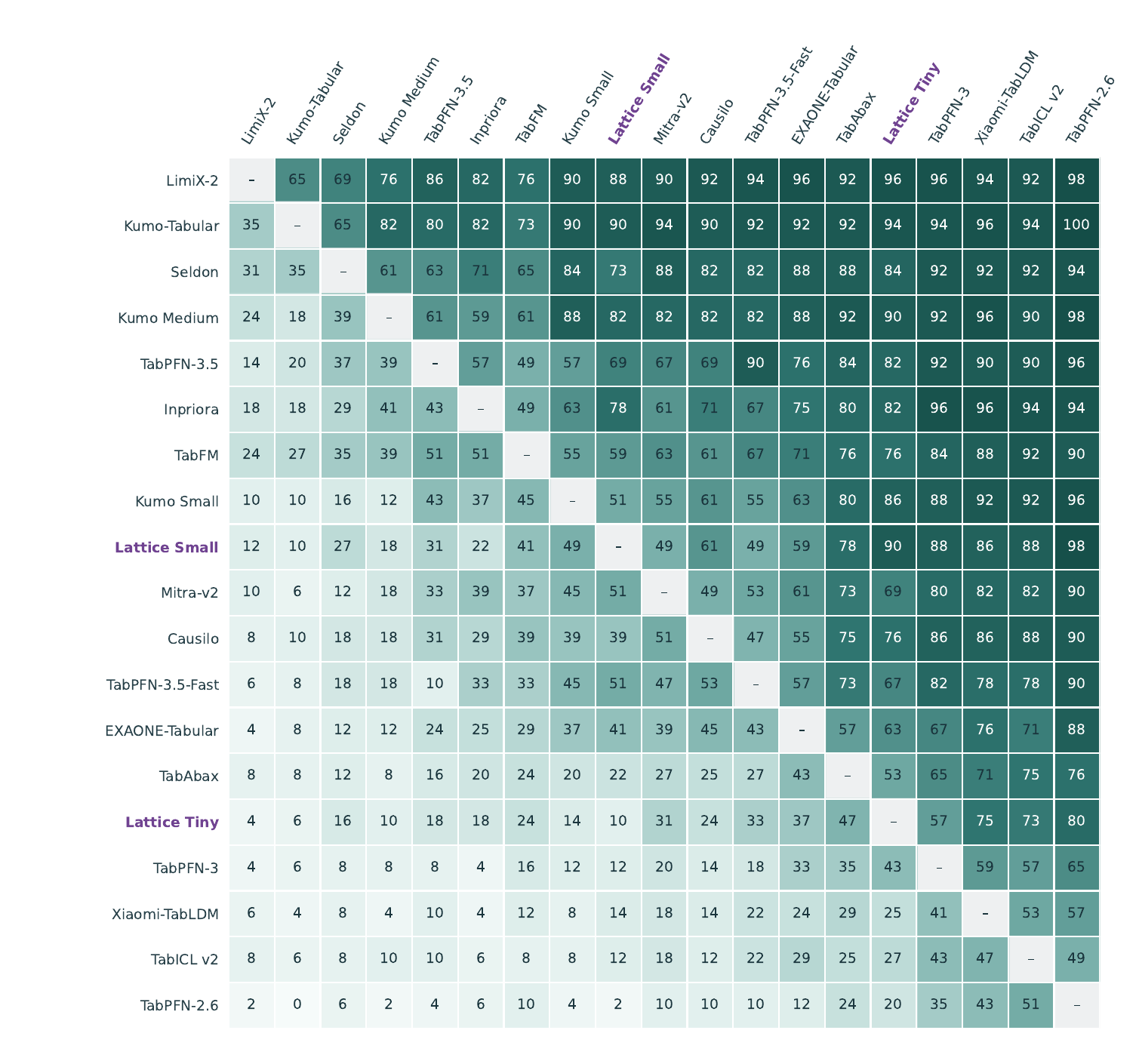}
  \caption{TabArena pairwise dataset win rates. Each cell reports the percentage of shared datasets on which the row method outperforms the column method, with ties retained in the denominator. Dataset-level comparisons aggregate the available matched evaluation splits. This archived figure uses the previous eight-member Lattice and Lattice-tiny results and the archived reference pool.}
  \label{fig:tabarena-pairwise-winrate}
\end{figure}

\begin{figure}[!htbp]
  \centering
  \includegraphics[width=\linewidth,height=.76\textheight,keepaspectratio]{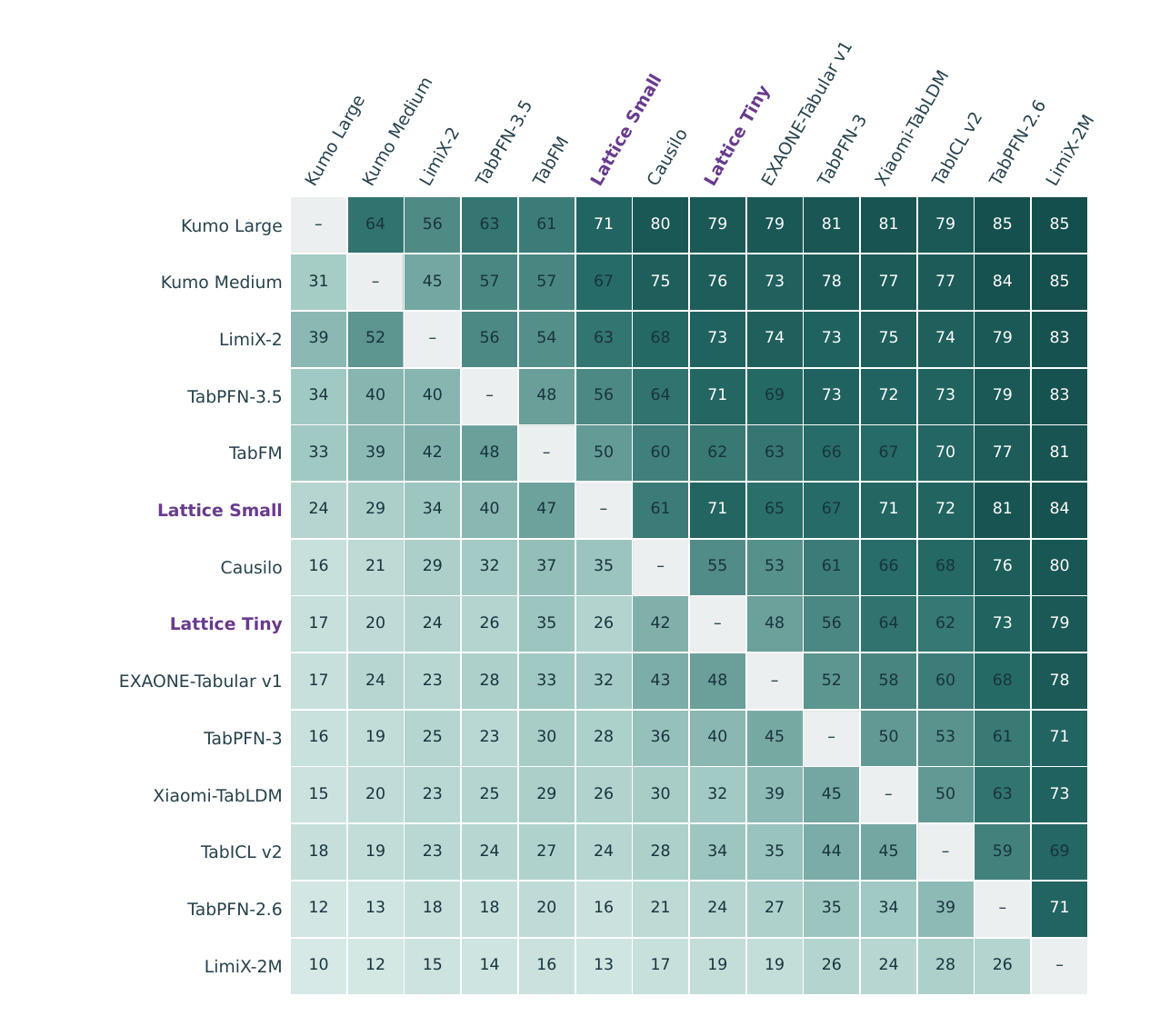}
  \caption{TALENT pairwise dataset win rates. Each cell gives the percentage of shared datasets on which the row method outperforms the column method; ties remain in the denominator. Scores are aggregated at the dataset level across seeds. The displayed comparison uses the archived filtered dataset pool.}
  \label{fig:talent-pairwise-winrate}
\end{figure}

\begin{figure}[!htbp]
  \centering
  \includegraphics[width=\linewidth,height=.76\textheight,keepaspectratio]{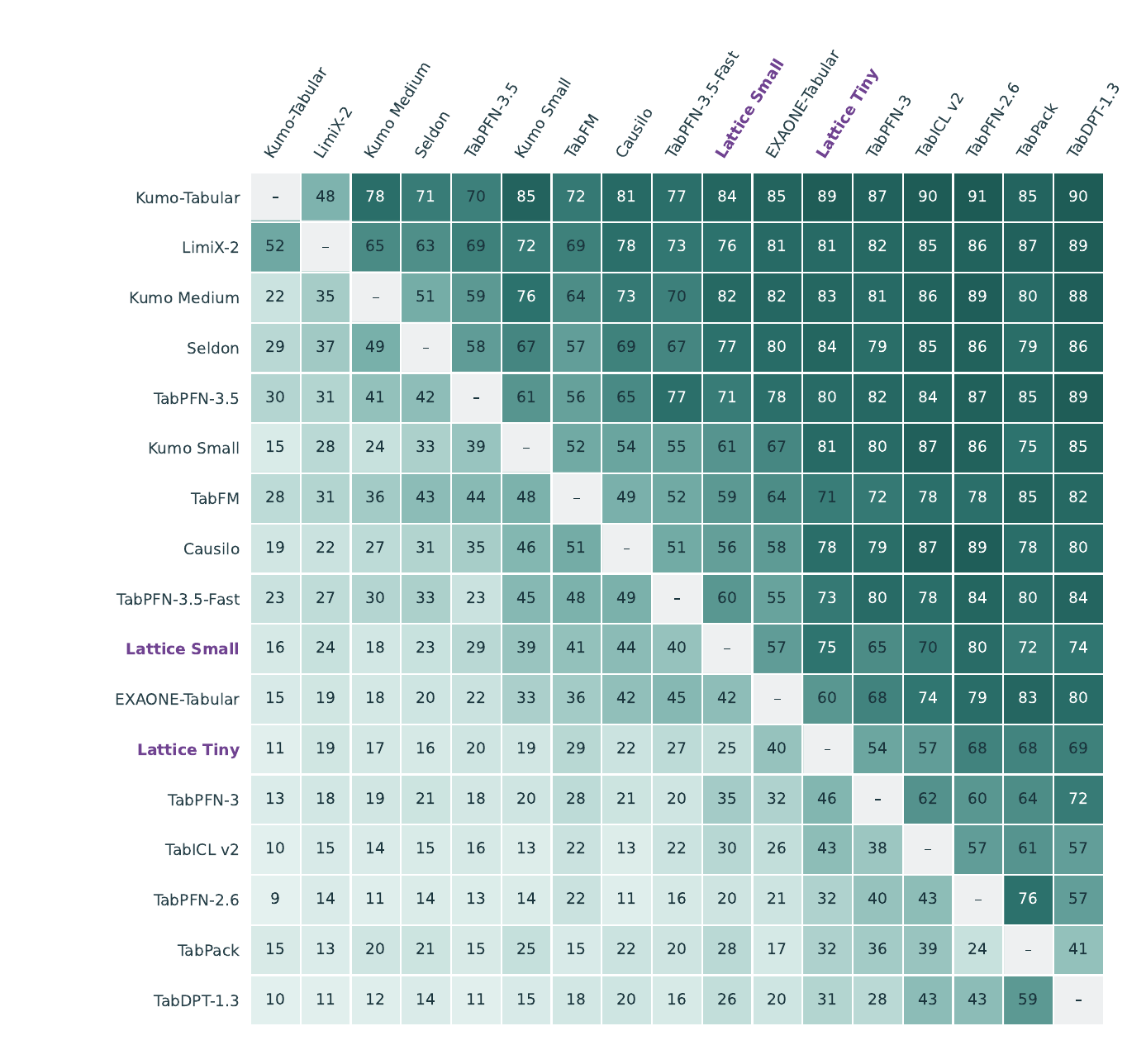}
  \caption{BeyondArena pairwise dataset win rates. Each cell gives the percentage of shared datasets on which the row method outperforms the column method; ties remain in the denominator. Comparisons use measured common splits and give each dataset equal weight; the figure preserves the archived measured-split comparison and excludes reference imputation.}
  \label{fig:beyondarena-pairwise-winrate}
\end{figure}

Figures~\ref{fig:tabarena-pairwise-winrate},~\ref{fig:talent-pairwise-winrate}, and~\ref{fig:beyondarena-pairwise-winrate} show dataset-level pairwise comparisons for TabArena, TALENT, and BeyondArena, respectively. The figures use the archived comparison pools described in their captions.

\FloatBarrier

\subsection{TabBench-Bio Results}
\label{app:tabbench-bio-results}

\newcommand{\BioModalityRows}{%
Gene expression & Macro-F1 & 10 & 1,356 [1,251, 1,482] & 1,369 [1,240, 1,517] \\
DNA methylation & Macro-F1 + RMSE & 4 & 1,168 [1,083, 1,337] & 1,128 [1,048, 1,253] \\
Metagenomics & Macro-F1 & 10 & 1,191 [1,130, 1,268] & 1,218 [1,144, 1,320] \\
Molecular properties & Macro-F1 + RMSE & 11 & 1,188 [1,054, 1,319] & 1,136 [993, 1,292] \\
Genomic prediction & RMSE & 4 & 1,088 [966, 1,316] & 1,080 [878, 1,313] \\
Sequence embeddings & Macro-F1 + RMSE & 4 & 1,484 [1,349, 1,753] & 1,358 [1,264, 1,663] \\
Other & Macro-F1 & 1 & 1,632 [1,632, 1,632] & 1,545 [1,545, 1,545] \\
}

\newcommand{\BioPairRows}{%
Kumo Tabular (L) & 13--3--16 & $-0.0021$ & 4--0--8 \\
Kumo Tabular (M) & 14--2--16 & $-0.0050$ & 8--0--4 \\
TabPFN-3.5 & 21--1--10 & $+0.0156$ & 8--0--4 \\
Lattice-tiny & 17--2--13 & $-0.0010$ & 9--0--3 \\
}

\newcommand{\BioLeaderboardRows}{%
Kumo Tabular (L) & Lattice & 1,241 & [1,183, 1,302] & 0.9088 & 7.8 & 44 & 220 & 0 & 0 \\
Lattice & Lattice & 1,231 & [1,177, 1,288] & 0.9184 & 7.6 & 44 & 220 & 0 & 0 \\
Kumo Tabular (M) & Lattice & 1,225 & [1,159, 1,288] & 0.9108 & 8.2 & 44 & 220 & 0 & 0 \\
Lattice-tiny & Tiny & 1,217 & [1,156, 1,279] & 0.9036 & 9.3 & 44 & 220 & 0 & 0 \\
Seldon & Lattice & 1,212 & [1,149, 1,278] & 0.8981 & 9.0 & 44 & 215 & 5 & 0 \\
FTFM-1 & Lattice & 1,210 & [1,154, 1,268] & 0.9096 & 9.2 & 32 & 159 & 1 & 60 \\
Seldon-Mini & Lattice & 1,199 & [1,138, 1,266] & 0.8882 & 9.9 & 44 & 215 & 5 & 0 \\
TabPFN-3.5 & Lattice & 1,192 & [1,151, 1,236] & 0.8732 & 10.4 & 44 & 220 & 0 & 0 \\
TabOmics (8e) & Lattice & 1,162 & [1,081, 1,244] & 0.8204 & 12.8 & 31 & 155 & 0 & 65 \\
RealTabPFN 2.5 & Lattice & 1,159 & [1,109, 1,207] & 0.8504 & 13.0 & 44 & 215 & 5 & 0 \\
TabOmics & Lattice & 1,152 & [1,073, 1,226] & 0.8107 & 13.7 & 31 & 155 & 0 & 65 \\
LimiX-2 & Lattice & 1,114 & [1,036, 1,187] & 0.7818 & 14.6 & 44 & 210 & 10 & 0 \\
LightPFN 1.5.1 & Lattice & 1,106 & [1,050, 1,163] & 0.7955 & 16.0 & 43 & 215 & 0 & 5 \\
TabPFN-3 & Lattice & 1,073 & [1,026, 1,119] & 0.7646 & 18.0 & 44 & 215 & 5 & 0 \\
Logistic Regression & Lattice & 1,064 & [1,002, 1,124] & 0.7550 & 17.6 & 44 & 220 & 0 & 0 \\
GeneICL & Lattice & 1,059 & [1,000, 1,120] & 0.7873 & 18.2 & 43 & 215 & 0 & 5 \\
Logistic Regression (tuned) & Lattice & 1,058 & [1,005, 1,116] & 0.7459 & 19.9 & 44 & 213 & 7 & 0 \\
Causilo & Lattice & 1,053 & [978, 1,122] & 0.7255 & 19.5 & 44 & 220 & 0 & 0 \\
RealTabPFN v2 & Lattice & 1,047 & [995, 1,098] & 0.7441 & 19.8 & 44 & 215 & 5 & 0 \\
TabDPT & Lattice & 1,044 & [993, 1,094] & 0.7599 & 20.0 & 44 & 220 & 0 & 0 \\
MLP (tuned) & Lattice & 1,042 & [991, 1,096] & 0.7314 & 20.9 & 44 & 213 & 7 & 0 \\
AutoGluon & Lattice & 1,041 & [992, 1,089] & 0.7835 & 20.2 & 44 & 220 & 0 & 0 \\
MLP & Lattice & 1,041 & [987, 1,095] & 0.7504 & 20.1 & 44 & 220 & 0 & 0 \\
TabPFN-Wide (3e) & Lattice & 1,037 & [962, 1,105] & 0.6978 & 22.2 & 32 & 155 & 5 & 60 \\
TabPFN-Wide (8k) & Lattice & 1,029 & [949, 1,101] & 0.6825 & 21.7 & 32 & 155 & 5 & 60 \\
TabFM & Lattice & 1,020 & [958, 1,086] & 0.7189 & 20.9 & 44 & 215 & 5 & 0 \\
Extra Trees (tuned) & Lattice & 1,015 & [974, 1,053] & 0.7041 & 23.0 & 44 & 213 & 7 & 0 \\
RealMLP & Lattice & 1,012 & [944, 1,075] & 0.6748 & 23.5 & 44 & 220 & 0 & 0 \\
TabM & Lattice & 1,012 & [970, 1,063] & 0.7296 & 24.1 & 44 & 220 & 0 & 0 \\
Random Forest & Lattice & 1,000 & [1,000, 1,000] & 0.7173 & 23.2 & 44 & 220 & 0 & 0 \\
Random Forest (tuned) & Lattice & 992 & [962, 1,023] & 0.6952 & 23.9 & 44 & 213 & 7 & 0 \\
CatBoost & Lattice & 982 & [948, 1,019] & 0.6717 & 24.9 & 44 & 213 & 7 & 0 \\
Extra Trees & Lattice & 976 & [952, 998] & 0.6830 & 23.5 & 44 & 220 & 0 & 0 \\
MITRA & Lattice & 968 & [919, 1,017] & 0.6688 & 26.1 & 44 & 215 & 5 & 0 \\
LightGBM & Lattice & 918 & [863, 969] & 0.6224 & 28.7 & 44 & 220 & 0 & 0 \\
XGBoost (tuned) & Lattice & 912 & [866, 957] & 0.6110 & 28.3 & 44 & 213 & 7 & 0 \\
XGBoost & Lattice & 883 & [835, 930] & 0.5912 & 29.8 & 44 & 220 & 0 & 0 \\
KNN & Lattice & 879 & [827, 930] & 0.5675 & 29.8 & 44 & 220 & 0 & 0 \\
TabICL v2 & Lattice & 790 & [690, 878] & 0.2774 & 31.0 & 44 & 65 & 155 & 0 \\
Constant & Lattice & 562 & [492, 621] & 0.0723 & 36.7 & 44 & 220 & 0 & 0 \\
}

Table~\ref{tab:tabbench-bio-modalities} breaks down the reported ratings by modality. Both sizes show strong results in gene expression and on sequence embeddings. The estimates for sequence embeddings carry wider intervals on a small target pool. Table~\ref{tab:tabbench-bio-pairs} compares measured target-level scores directly. The two Lattice sizes have similar mean macro-F1, while \model{} records lower RMSE on most paired regression targets.

\begin{table}[!htbp]
\centering
\small
\caption{TabBench-Bio modality results at the reference setting. Elo and 95\% target-bootstrap intervals are reported separately for each modality and source fit. The combined metric denotes a joint rating from within-target comparisons using the classification or regression metric for that target.}
\label{tab:tabbench-bio-modalities}
\begin{tabular}{@{}llrcc@{}}
\toprule
Modality & Metric & Targets & \model{} & \mini{} \\
\midrule
\BioModalityRows
\bottomrule
\end{tabular}
\end{table}

\begin{table}[!htbp]
\centering
\small
\caption{Measured target-level comparisons for \model{} at the TabBench-Bio reference setting, using the \BioClsTargets{} classification and \BioRegTargets{} regression targets for each displayed pair. Wins, ties, and losses compare scores averaged across the five folds. Mean classification gain is the Lattice macro-F1 minus the comparator's macro-F1. Regression is summarized by target-level wins, ties, and losses.}
\label{tab:tabbench-bio-pairs}
\begin{tabular}{@{}lccc@{}}
\toprule
& \multicolumn{2}{c}{Classification} & Regression \\
\cmidrule(lr){2-3}\cmidrule(l){4-4}
Comparator & W--T--L & Mean gain & W--T--L \\
\midrule
\BioPairRows
\bottomrule
\end{tabular}
\end{table}

\begin{figure}[!htbp]
  \centering
  \includegraphics[width=\linewidth]{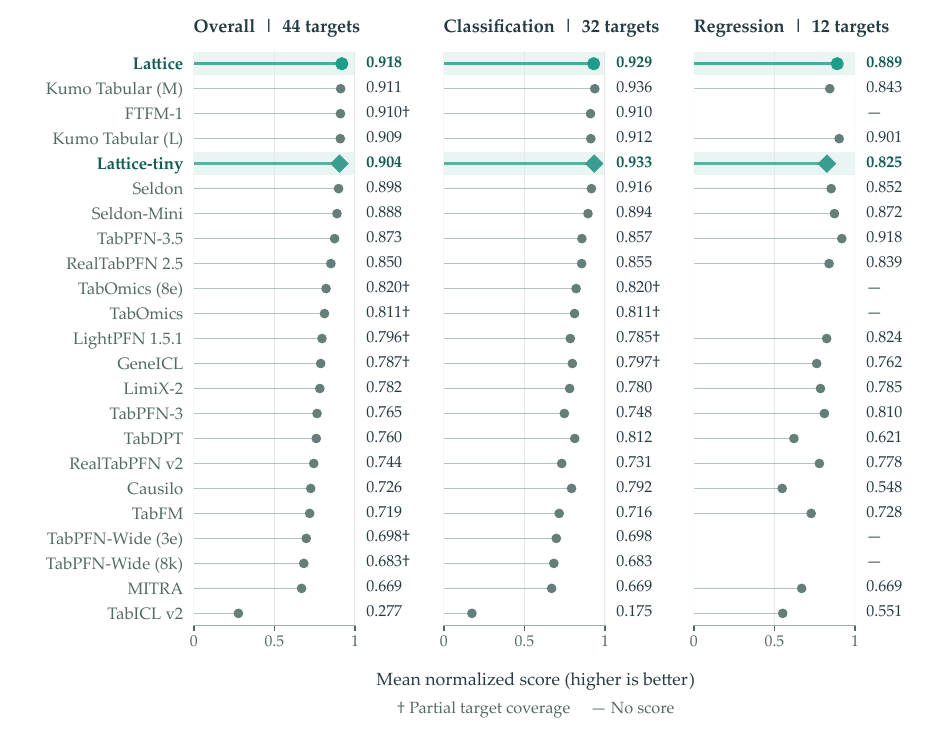}
  \caption{TabBench-Bio normalized scores at the reference setting of up to 10,000 features and 100 training samples per fold. Within each target, the best and worst available scores map to 1 and 0 using macro-F1 for classification and RMSE for regression. Each panel averages the normalized scores over the targets available for each model. Models are ordered by overall score across the \BioClsTargets{} classification and \BioRegTargets{} regression targets. A dagger indicates partial target coverage, and a dash indicates no score.}
  \label{fig:tabbench-bio-normalized-score}
\end{figure}

\subsection{Multi-Output Results}
\label{app:mt-results}

Tables~\ref{tab:mt-external} and~\ref{tab:mt-groups} report results for external TFMs and joint \mt{} configurations, respectively.

\begin{table}[!htbp]
  \caption{External TFM results. Scores average 25 MDC or 18 MTR datasets. }

  \centering
  \footnotesize
  \setlength{\tabcolsep}{4pt}
  \begin{tabular*}{\linewidth}{@{\extracolsep{\fill}}lrrrrr@{}}
    \toprule
    Method & Hamming (\%) $\uparrow$ & Macro-F1 (\%) $\uparrow$ & aRRMSE $\downarrow$ & MDC (s) & MTR (s) \\
    \midrule
    TabICLv2 (default) & 83.42 & 66.24 & 0.4955 & 35.58 & 23.46 \\
    TabPFN-3.5-Fast (default) & 83.74 & 66.53 & 0.4903 & 23.21 & 15.27 \\
    TabPFN-3 (default) & 83.31 & 65.57 & 0.4961 & 28.69 & 18.76 \\
    Kumo-Tabular-Small (default) & 83.66 & 66.55 & 0.5081 & 33.74 & 19.47 \\
    TabPFN-3.5 (default) & 83.77 & 66.77 & 0.4878 & 41.63 & 22.71 \\
    Kumo-Tabular-Large (default) & 83.89 & 67.33 & 0.4919 & 77.16 & 41.39 \\
    TabFM (default) & 83.85 & 67.17 & 0.4924 & 594.90 & 336.28 \\
    \bottomrule
  \end{tabular*}
  \label{tab:mt-external}
\end{table}

\begin{table}[!htbp]
  \caption{Joint \mt{} configurations with eight members at each target group size. Scores use 25 MDC and 18 MTR datasets. Fit-and-first-prediction times use 24 MDC and 18 MTR datasets.}
  \centering
  \footnotesize
  \setlength{\tabcolsep}{4pt}
  \begin{tabular*}{\linewidth}{@{\extracolsep{\fill}}lrrrrr@{}}
    \toprule
    Method & Hamming (\%) $\uparrow$ & Macro-F1 (\%) $\uparrow$ & aRRMSE $\downarrow$ & MDC (s) & MTR (s) \\
    \midrule
    \mt{} ($g=2$) & 83.36 & 65.87 & 0.5004 & 12.51 & 6.70 \\
    \mt{} ($g=4$) & 83.26 & 65.94 & 0.5026 & 8.95 & 4.69 \\
    \mt{} ($g=8$) & 83.12 & 65.38 & 0.5023 & 6.94 & 3.95 \\
    \mt{} ($g=\mathrm{all}$) & 82.89 & 65.03 & 0.5073 & 6.51 & 3.82 \\
    \bottomrule
  \end{tabular*}
  \label{tab:mt-groups}
\end{table}

\FloatBarrier

\paragraph{Paired comparisons.}
\label{app:mt-paired}

\begin{figure}[H]
  \begin{minipage}[t]{.485\linewidth}
  \centering
  \includegraphics[width=\linewidth]{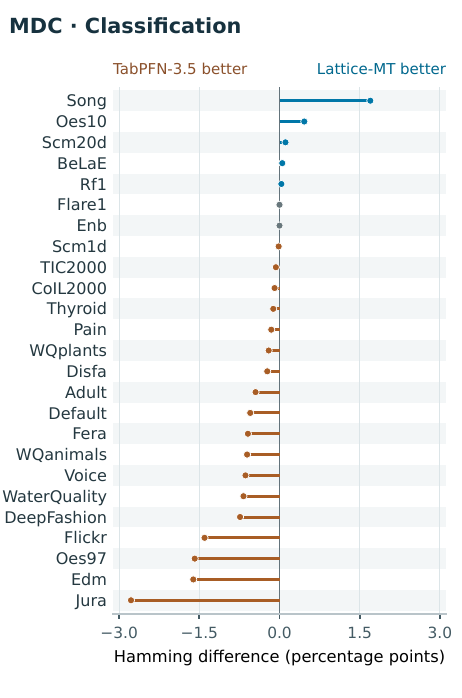}
  \caption{Paired Hamming score differences on 25 MDC tables, \mt{} ($g=2$) minus TabPFN-3.5, in percentage points. Positive values favor \mt{}. The configuration was selected using training-side validation.}
  \label{fig:mt-paired-mdc}
  \end{minipage}\hfill
  \begin{minipage}[t]{.485\linewidth}
  \centering
  \includegraphics[width=\linewidth]{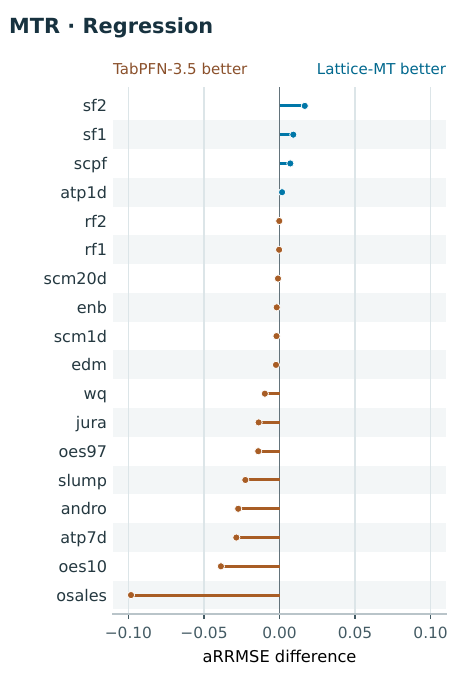}
  \caption{Paired aRRMSE differences on 18 common MTR tables, TabPFN-3.5 minus \mt{} ($g=2$). Positive values favor \mt{}. The configuration was selected using training-side validation.}
  \label{fig:mt-paired-mtr}
  \end{minipage}
\end{figure}

Table~\ref{tab:mt-headtohead} compares the training-selected \mt{} setting (\(g=2\)) with tuned learners and selected external TFMs. Figures~\ref{fig:mt-paired-mdc} and~\ref{fig:mt-paired-mtr} show the per-dataset differences against default TabPFN-3.5 on the same fixed splits.

\begin{table}[!htbp]
  \caption{Dataset-level comparisons of \mt{} ($g=2$) with selected methods. Wins favor \mt{} on Hamming score for MDC and aRRMSE for MTR. The paired suites contain 25 MDC and 18 MTR datasets.}
  \centering
  \footnotesize
  \setlength{\tabcolsep}{4pt}
  \begin{tabular*}{\linewidth}{@{\extracolsep{\fill}}llrrr@{}}
    \toprule
    Suite & Comparator & Wins & Ties & Losses \\
    \midrule
    MDC & XGBoost (HPO) & 20 & 0 & 5 \\
     & LightGBM (HPO) & 19 & 1 & 5 \\
     & CatBoost (target-wise) (HPO) & 18 & 0 & 7 \\
     & MT-MLP (HPO) & 22 & 1 & 2 \\
     & MMoE (HPO) & 22 & 1 & 2 \\
     & TabICLv2 & 13 & 1 & 11 \\
    \midrule
    MTR & XGBoost (HPO) & 14 & 0 & 4 \\
     & LightGBM (HPO) & 15 & 0 & 3 \\
     & CatBoost (MultiRMSE) (HPO) & 14 & 0 & 4 \\
     & MT-MLP (HPO) & 17 & 0 & 1 \\
     & MMoE (HPO) & 16 & 0 & 2 \\
    \bottomrule
  \end{tabular*}
  \label{tab:mt-headtohead}
\end{table}

\FloatBarrier

\FloatBarrier
\section{Application Details}
\label{app:applications}

\subsection{Embodied Control on LIBERO}
\label{app:embodied}

The experiment draws on 1,693 trajectories from \texttt{lerobot/libero}~\citep{lerobotliberodata}. Each method uses the demonstrations of the corresponding task for policy training or context construction. The shared feature pipeline uses the frozen GR00T~N1 visual encoder \citep{nvidia2025groot}. It pools the external and wrist camera features on separate \(4\times4\) grids and applies task-specific PCA fitted on demonstrations to obtain 64 dimensions per camera. Concatenating the eight proprioceptive coordinates gives a 136-dimensional state row. The action representation uses PCA for future continuous commands, which the readout reconstructs before execution. The encoder and \mt{} predictor are frozen during task adaptation and rollout.

The $\pi_{0.5}$~\citep{physicalintelligence2025pi05} and per-task Diffusion Policy~\citep{chi2023diffusion} systems use their own observation and action representations. The DARP baseline is based on difference-aware retrieval policies~\citep{pfeifer2026darp}. Conventional learners use the shared features and action representation.

LeRobot Eval~\citep{cadene2024lerobot} runs the simulator with MuJoCo~3.3.2~\citep{todorov2012mujoco,mujoco332}, robosuite~1.4.0~\citep{zhu2020robosuite,robosuite140}, and \(256\times256\) rendering for each camera. Each task uses one episode per official initial state across 50 states. After a hard reset, each episode waits ten steps before policy control. The step caps for Spatial, Object, Goal, and Long are 280, 280, 300, and 520, respectively. Episode \(e\) uses seed \(1000+e\). The environment determines success. Each suite averages its ten tasks equally, and the overall score averages all 40 tasks equally.

In the \mt{} closed-loop study (Table~\ref{tab:libero-tiny}), a task-specific table contains 526--1,592 demonstration rows, sampled every eight frames from a random starting offset in each trajectory. Each camera image is center-cropped to 95\%, resized to $224\times224$, and encoded by the frozen GR00T N1 visual tower. Its $16\times16$ tokens are pooled on a $4\times4$ grid; separate task-specific PCA transforms reduce the two camera representations to 64 dimensions each. Eight proprioceptive values complete the 136 input columns.

The 26 targets consist of six continuous controls for the first step, 12 PCA coefficients for the following seven steps' 42 continuous controls, and eight categorical gripper commands. Short demonstration tails are padded with the final action. The query's outputs are decoded to an eight-step action block, clipped to $[-1,1]$, and executed before the next observation. Neither visual encoder nor predictor is updated by gradients. The timing measurement uses the largest context, a single query row, an RTX 4090, and the median of 20 warmed-up calls; the reported block time adds 21 ms for visual encoding and excludes simulation.

For the grouping study, the 26 targets are randomly divided into groups up to the specified width in each estimator, and predictions are averaged across four or eight estimators. All configurations are evaluated on the same official initial states, and paired bootstrap confidence intervals are computed for differences in mean success across the 40 tasks. All eight timings are measured in one session under the same workload. Under this measurement protocol, the default configuration requires 256 ms per action block, including visual encoding.

\paragraph{Grouping and ensemble ablation.}
An important design choice is how many targets to predict jointly. Table~\ref{tab:libero-group-ablation} compares eight configurations varying maximum group width and ensemble estimators. With four estimators, widths 2, 4, and 8 yield similar overall success (97.3\%, 97.9\%, and 97.4\%); paired bootstrap intervals for widths 2 and 4 relative to width 8 include zero. Width 8 requires 256 ms per block, compared with 399 and 357 ms at widths 2 and 4. Increasing the width to 13 reduces the time per action block to 93 ms, but overall success falls to 94.3\%, with a more pronounced decline to 87.6\% on Long. Thus, grouping provides a practical accuracy--latency control, while the long-horizon tasks expose failures that the overall average can obscure.

\begin{table}[!htbp]
\centering
\small
\caption{Target-group width and ensemble estimators for \mt{} on LIBERO. Success is averaged over 40 tasks. Differences from the four-estimator, width-8 default are paired on initial states; brackets give 95\% bootstrap intervals in percentage points. Block time includes visual encoding and excludes simulation, measured in one timing session on an RTX 4090 with a single query.}
\label{tab:libero-group-ablation}
\setlength{\tabcolsep}{4pt}
\begin{tabular}{@{}rrrrrr@{}}
\toprule
Estimators & Max width & Overall (\%) & Long (\%) & Difference [95\% CI] & Block (ms) \\
\midrule
4 & 2 & 97.3 & 94.4 & $-0.1\;[-0.8,0.6]$ & 399 \\
4 & 4 & 97.9 & 94.8 & $+0.5\;[-0.2,1.2]$ & 357 \\
4 & 8 & 97.4 & 94.2 & Reference & 256 \\
4 & 13 & 94.3 & 87.6 & $-3.1\;[-5.3,-1.2]$ & 93 \\
8 & 2 & 97.2 & 93.8 & $-0.3\;[-0.9,0.3]$ & 1064 \\
8 & 4 & 97.8 & 95.0 & $+0.4\;[-0.4,1.0]$ & 701 \\
8 & 8 & 97.1 & 94.8 & $-0.4\;[-1.1,0.3]$ & 481 \\
8 & 13 & 94.0 & 86.2 & $-3.4\;[-5.7,-1.5]$ & 178 \\
\bottomrule
\end{tabular}
\end{table}

\begin{figure}
  \centering
  {\footnotesize\textbf{(a)} Place the alphabet soup can in the basket.\par}\smallskip
  \includegraphics[width=\linewidth]{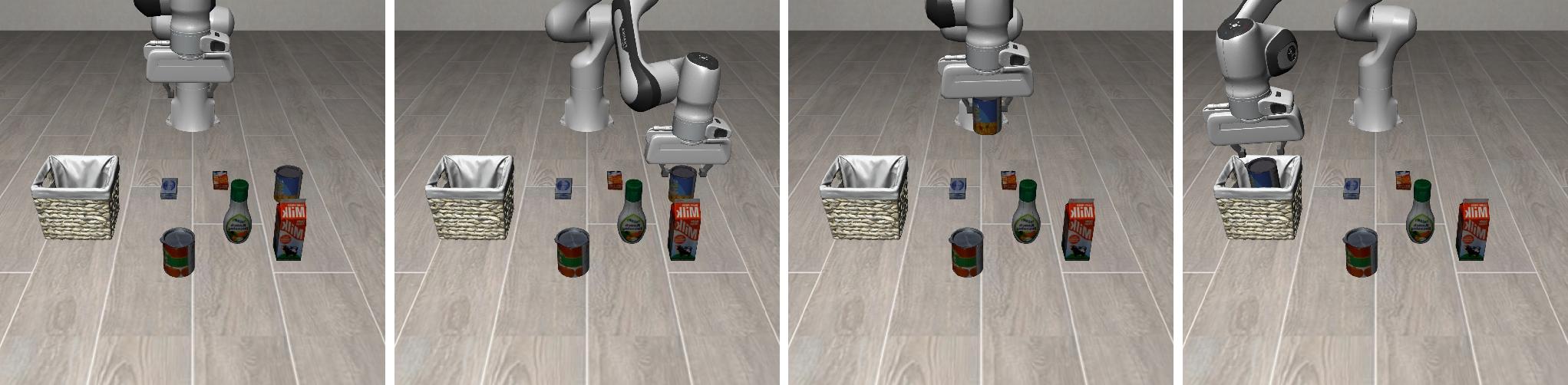}\par\medskip
  {\footnotesize\textbf{(b)} Place the milk carton in the basket.\par}\smallskip
  \includegraphics[width=\linewidth]{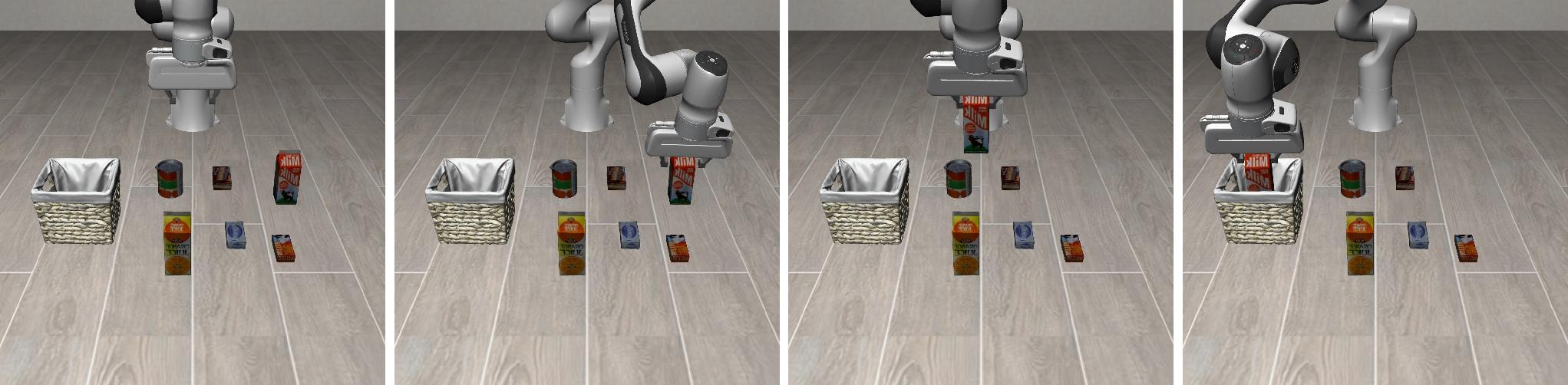}\par\medskip
  {\footnotesize\textbf{(c)} Place the chocolate pudding in the basket.\par}\smallskip
  \includegraphics[width=\linewidth]{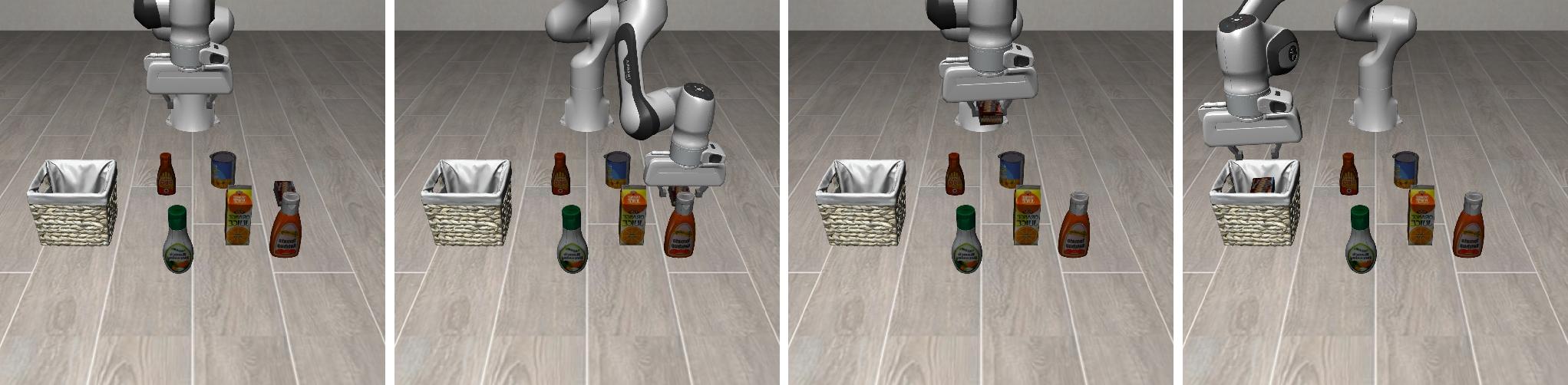}
  \caption{Additional successful closed-loop rollouts on LIBERO-Object.}
  \label{fig:libero-rollouts-object}
\end{figure}

\begin{figure}[p]
  \centering
  {\footnotesize\textbf{(a)} Move the black bowl from the cookie box to the plate.\par}\smallskip
  \includegraphics[width=\linewidth]{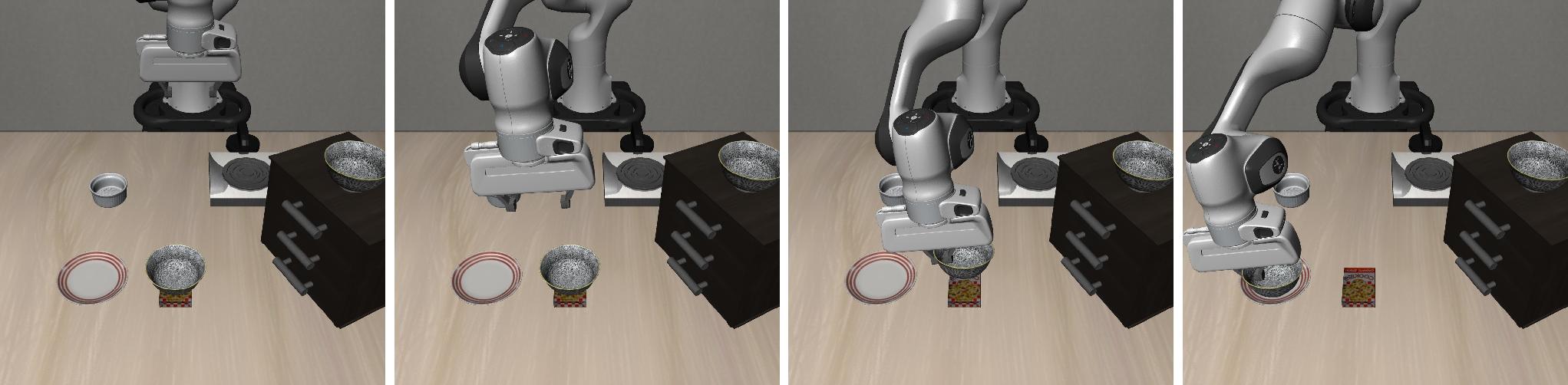}\par\medskip
  {\footnotesize\textbf{(b)} Move the black bowl from the top drawer to the plate.\par}\smallskip
  \includegraphics[width=\linewidth]{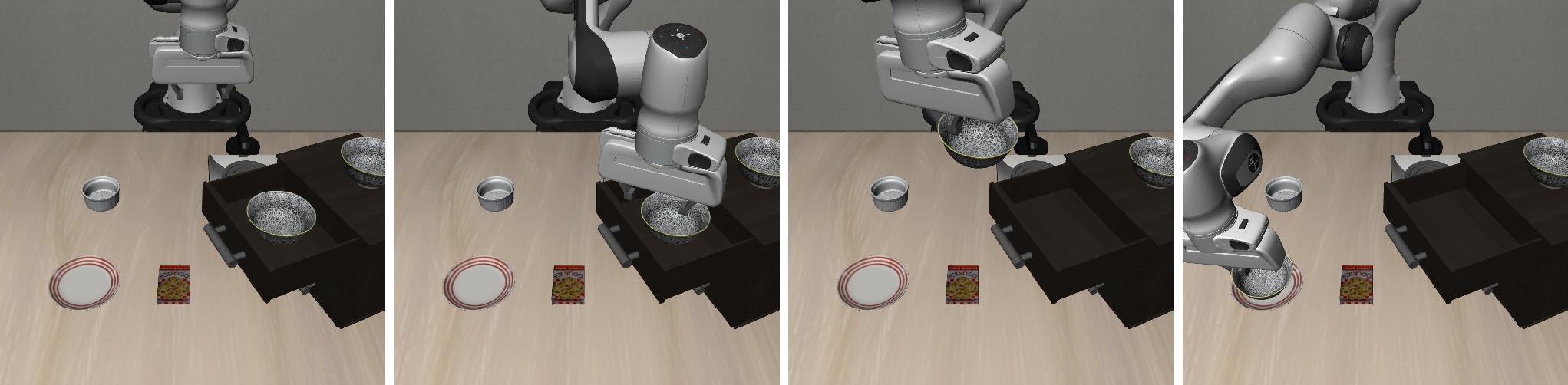}\par\medskip
  {\footnotesize\textbf{(c)} Move the black bowl from the stove to the plate.\par}\smallskip
  \includegraphics[width=\linewidth]{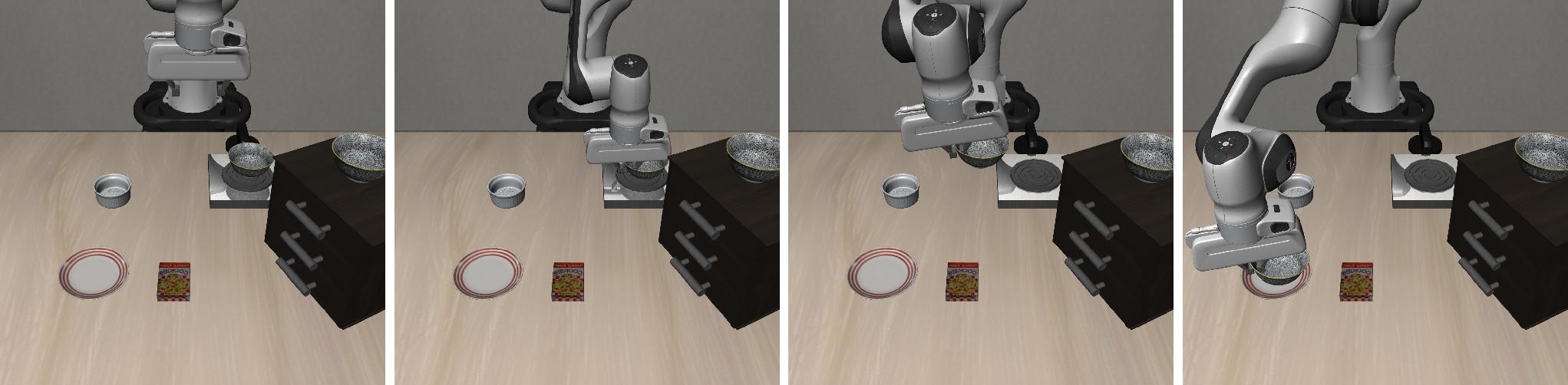}\par\medskip
  {\footnotesize\textbf{(d)} Move the black bowl from the top of the cabinet to the plate.\par}\smallskip
  \includegraphics[width=\linewidth]{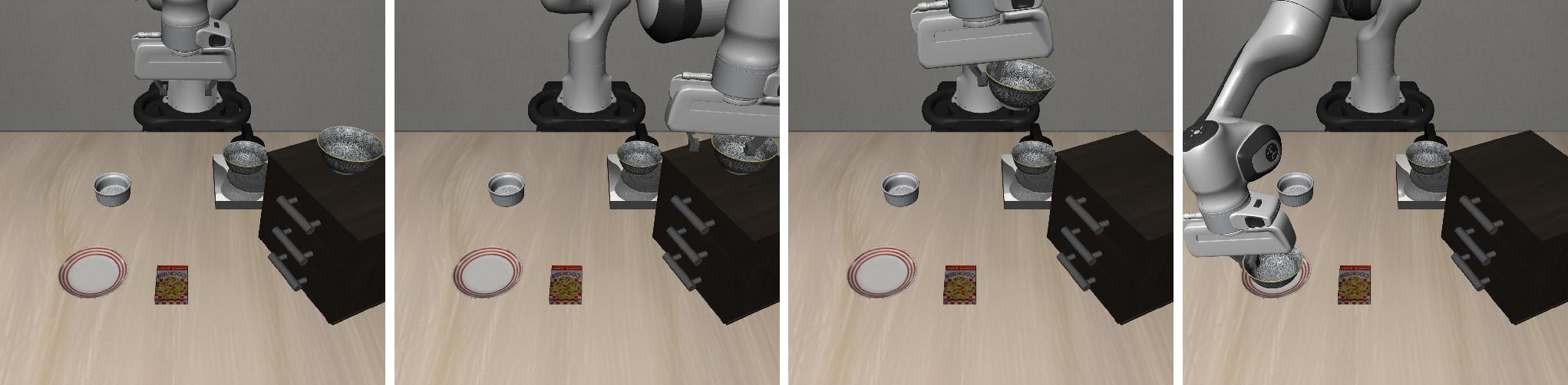}
  \caption{Successful closed-loop rollouts on LIBERO-Spatial.}
  \label{fig:libero-rollouts-spatial}
\end{figure}

\begin{figure}[p]
  \centering
  {\footnotesize\textbf{(a)} Open the middle drawer of the cabinet.\par}\smallskip
  \includegraphics[width=\linewidth]{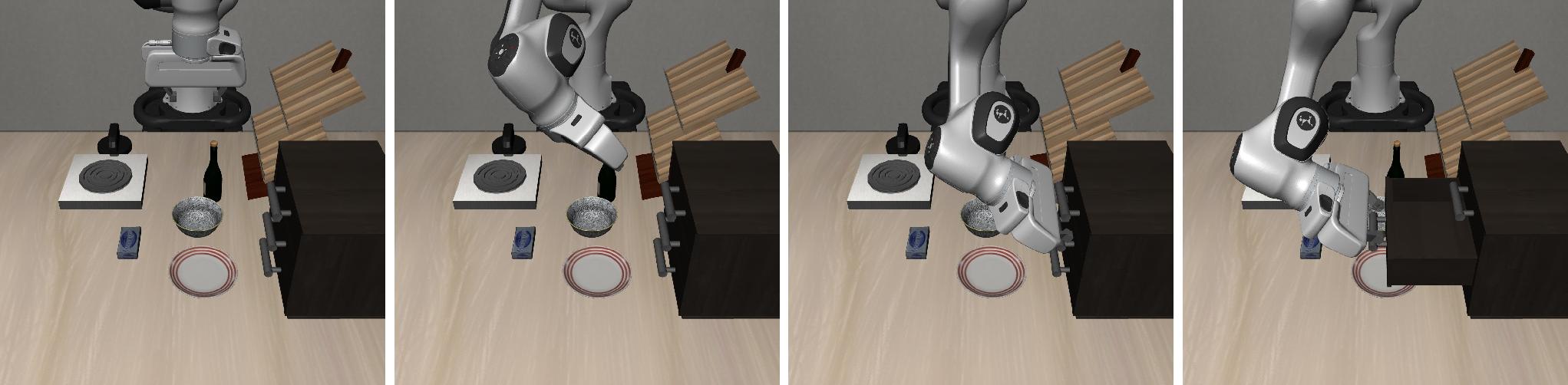}\par\medskip
  {\footnotesize\textbf{(b)} Open the top drawer and put the bowl inside.\par}\smallskip
  \includegraphics[width=\linewidth]{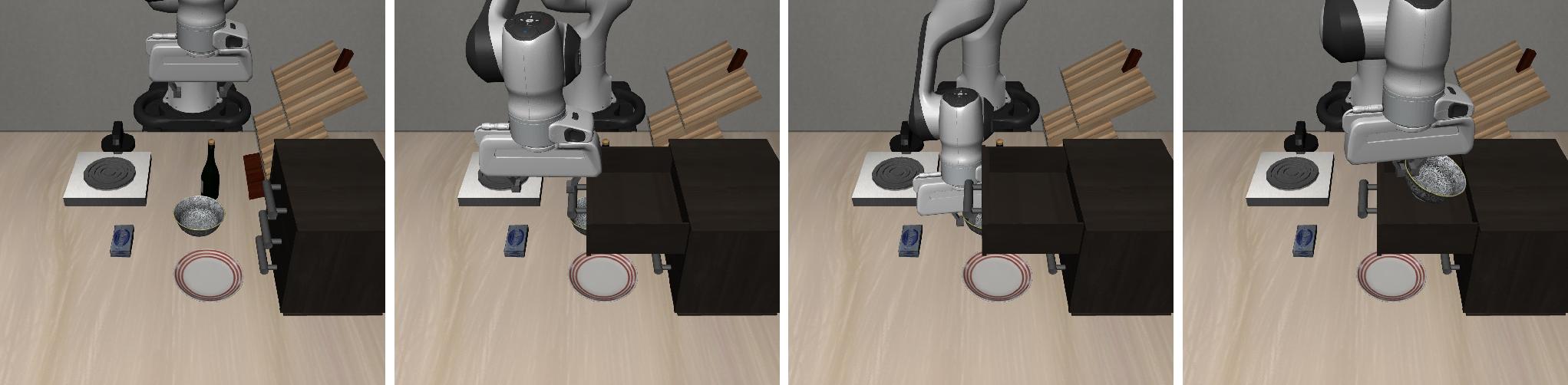}\par\medskip
  {\footnotesize\textbf{(c)} Turn on the stove.\par}\smallskip
  \includegraphics[width=\linewidth]{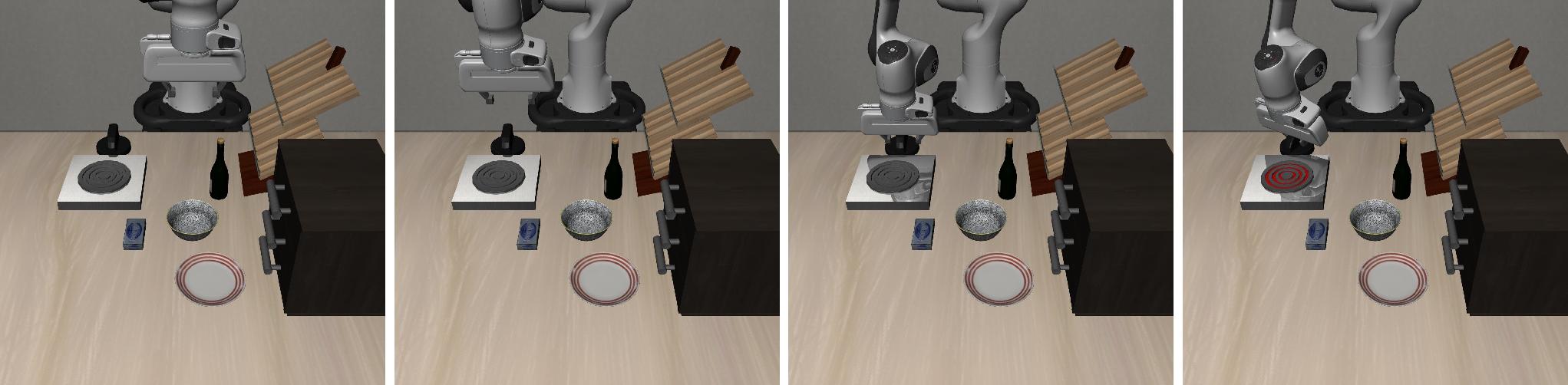}\par\medskip
  {\footnotesize\textbf{(d)} Place the wine bottle on the rack.\par}\smallskip
  \includegraphics[width=\linewidth]{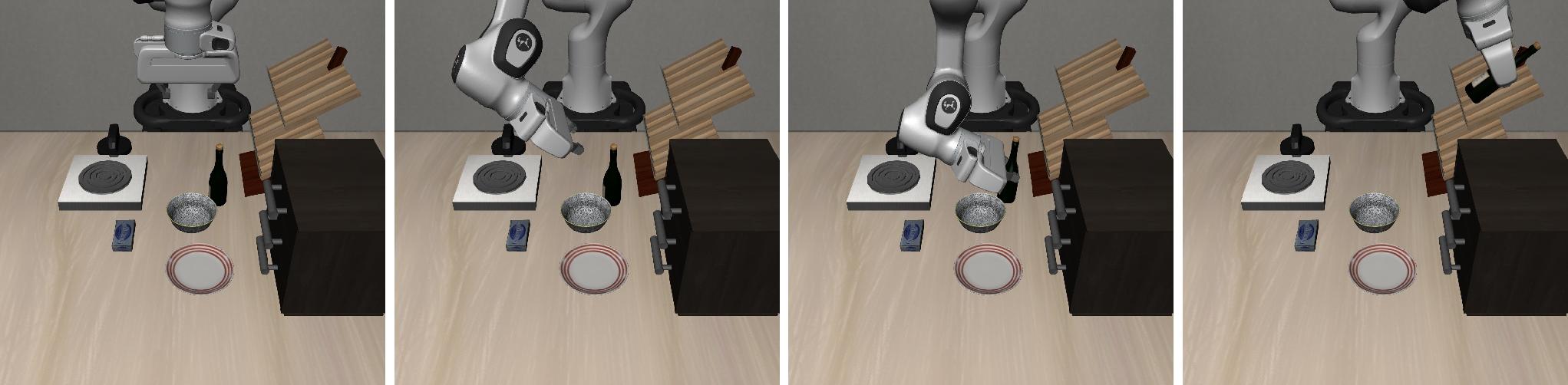}
  \caption{Successful closed-loop rollouts on LIBERO-Goal.}
  \label{fig:libero-rollouts-goal}
\end{figure}

\begin{figure}[p]
  \centering
  {\footnotesize\textbf{(a)} Place the black bowl in the bottom drawer and close it.\par}\smallskip
  \includegraphics[width=\linewidth]{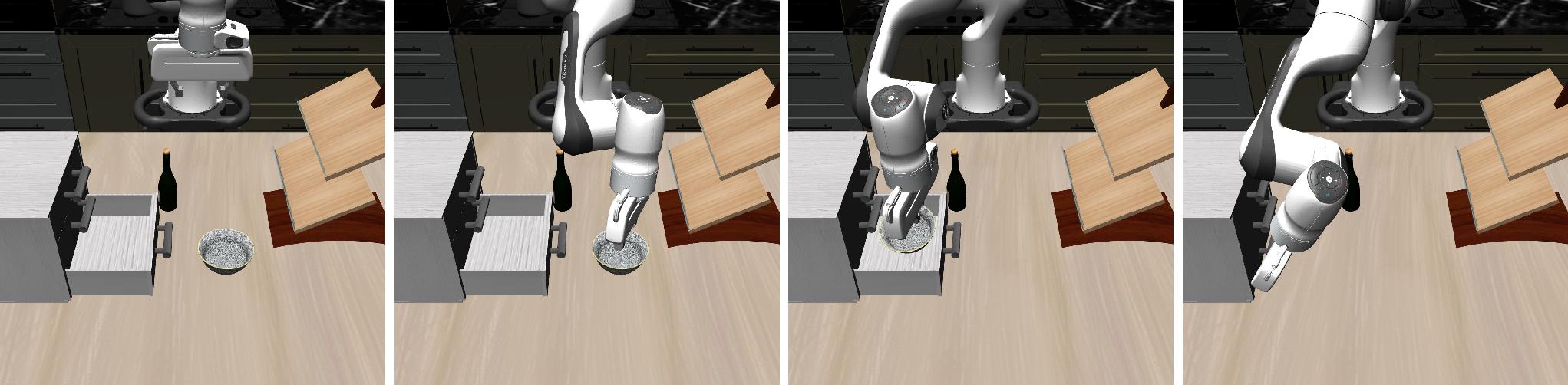}\par\medskip
  {\footnotesize\textbf{(b)} Place both moka pots on the stove.\par}\smallskip
  \includegraphics[width=\linewidth]{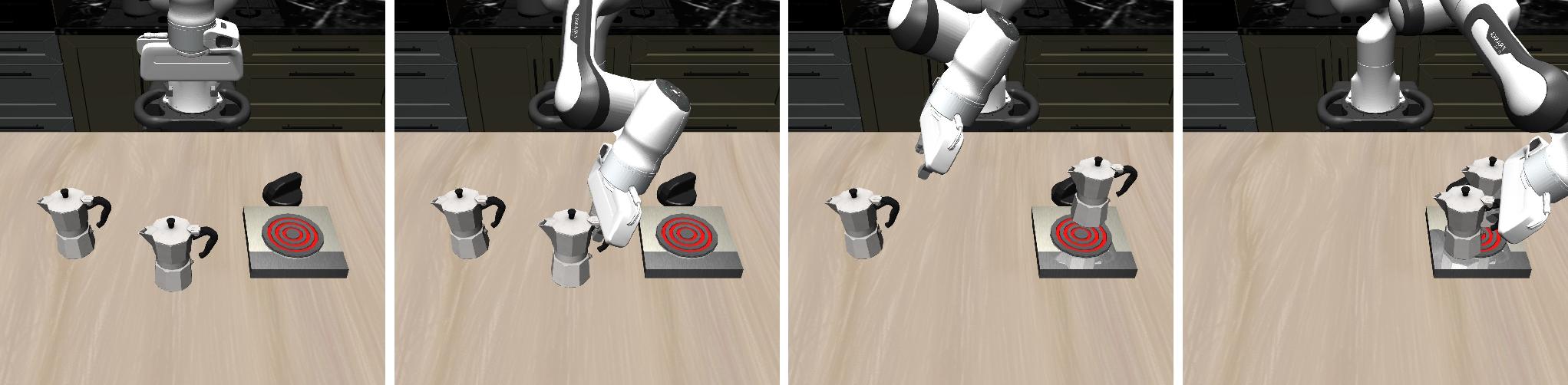}\par\medskip
  {\footnotesize\textbf{(c)} Place the yellow-and-white mug in the microwave and close it.\par}\smallskip
  \includegraphics[width=\linewidth]{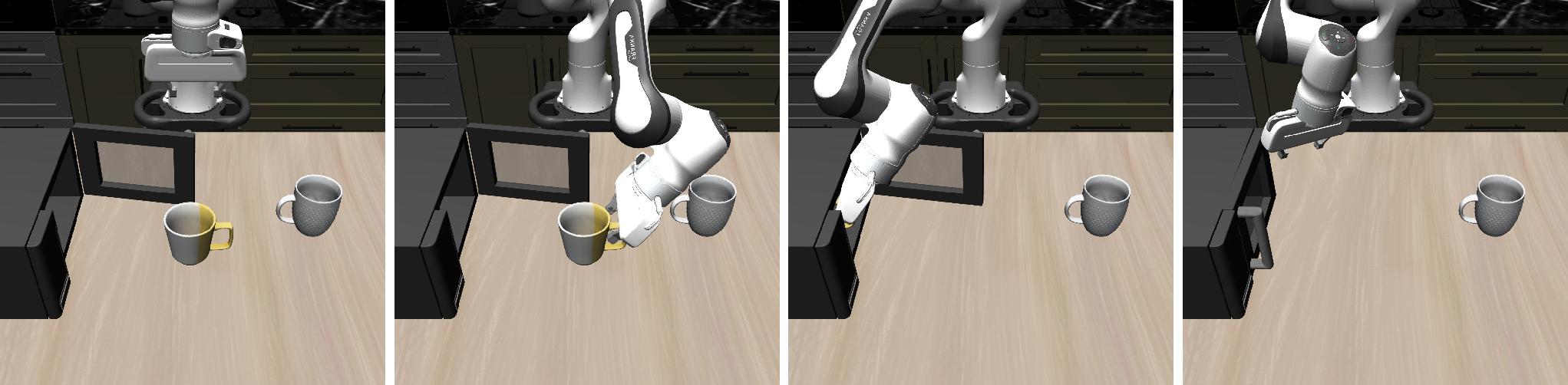}
  \caption{Additional successful closed-loop rollouts on LIBERO-Long.}
  \label{fig:libero-rollouts-long}
\end{figure}

\paragraph{Additional rollout examples.}
Figure~\ref{fig:libero-scenes} and Figures~\ref{fig:libero-rollouts-object}--\ref{fig:libero-rollouts-long} show 16 successful rollouts, four per LIBERO suite. For each illustrated task, the example was selected as the median-length successful episode among the first ten recorded episodes. For visualization, we rerun the controller from the same official initial state and record the same camera view at a higher resolution.

\subsection{Game-Related Prediction}
\label{app:games}

The experiment notes identify eight Jumanji~\citep{bonnet2024jumanji} games at revision \texttt{be60de60}. They also identify \texttt{MiniGrid-FourRooms-v0} from MiniGrid~2.3.1~\citep{chevalier2023minigrid}, and the Warren white-line circuit in the project's v3 Donkey simulator build. Table~\ref{tab:game-environments} lists the action sets, episode caps, and input widths. Each decision is one game call with one chosen action, and a game that ends early contributes fewer decisions than the cap.

\begin{table}[t]
\centering
\caption{Action sets, episode caps, online training episodes, and input width per environment for one method and one training seed. Caps are upper bounds, so games that end early contribute fewer decisions.}
\small
\setlength{\tabcolsep}{5pt}
\begin{tabular}{@{}lcccc@{}}
\toprule
Environment & Actions & Max decisions & Training episodes & Input columns \\
\midrule
2048 & 4 & 256 & 1{,}000 & 389 \\
Minesweeper & 36 & 32 & 1{,}000 & 421 \\
Sliding Tile Puzzle & 4 & 50 & 1{,}000 & 389 \\
Cleaner & 4 & 72 & 1{,}000 & 389 \\
Maze & 4 & 50 & 1{,}000 & 389 \\
Tetris & 24 & 128 & 2{,}000 & 409 \\
Snake & 4 & 128 & 2{,}000 & 389 \\
PacMan & 5 & 256 & 2{,}000 & 390 \\
MiniGrid FourRooms & 7 & 50 & 1{,}000 & 392 \\
Donkey Warren & 9 & 1{,}000 & 1{,}000 & 867 \\
\bottomrule
\end{tabular}
\label{tab:game-environments}
\end{table}

Every method receives the current RGB frame through the same frozen DINOv3 ViT-S/16 encoder \citep{dinov3}. Frames are resized to \(224\times224\), divided by 255, and normalized with the ImageNet channel statistics. In the nine non-driving games, the state is the 384-dimensional CLS summary plus \(\max(0,1-t/H)\), where \(t\) decisions have been taken and \(H\) is the episode cap. Appending a one-hot candidate action gives rows of width \(385+|A|\), from 389 for four actions to 421 for the 36 Minesweeper cells. On Donkey the state adds the mean of the 196 patch vectors to the CLS summary, the last ten executed actions as nine one-hot entries each (zero-padded on the left), and the nine switches of the proposed control, for 867 columns. Game-engine state such as mine locations and car coordinates stays inside the simulator.

A completed episode supplies one label per executed decision. With \(G_T=0\) at either a natural ending or the decision limit, the return is \(G_t=r_t+0.99\,G_{t+1}\) computed backward, so every played action becomes one row in arrival order, including exploratory moves. The table holds the newest 8{,}192 rows in the nine games and is refitted on the whole table after each episode. Donkey uses 32{,}768 places: 980 expert decisions from five demonstration drives occupy the front, and the remaining 31{,}788 turn over in first-in, first-out order, with one refit per round of four episodes. The predictor takes no gradient steps; fitting prepares and caches the labelled rows, and a table with a single label value returns that constant. The first episode in each game and seed is uniform random. Exploration then follows \(\epsilon=\max(0.10,0.70\times0.99^{e-1})\) on the nine games and \(\epsilon=\max(0.01,0.70\times(0.01/0.70)^{e/600})\) on the online Donkey episodes, which reaches 0.01 at episode 600; evaluation is greedy.

The Lattice regressor uses eight ensemble members, native preprocessing, and KV caching. ExtraTrees refits 128 trees on the entire table after each episode; KNN-TD averages five neighbours~\citep{stone1977nonparametric} with weights \(1/(1+d)\) in online-scaled coordinates and applies a one-step temporal-difference update~\citep{sutton1988td} with rate 0.1 after every decision; DQN~\citep{mnih2013dqn}, PPO~\citep{schulman2017ppo}, and TRPO~\citep{schulman2015trpo} are reported to use Stable-Baselines3 and sb3-contrib 2.6.0, while Rainbow~\citep{hessel2018rainbow} is reported as a separate baseline whose implementation has not been independently verified. The experiment notes report two 64-unit layers for DQN, PPO, and TRPO in the nine games and 256- or 512-unit layers on Donkey; they describe 512-unit noisy heads for Rainbow.

Each game has 64 fixed training instances and 32 held-out instances, split by unique initial layout for Minesweeper, Sliding Tile, Cleaner, and Maze, and by random stream for 2048, Tetris, Snake, and PacMan; MiniGrid uses its own level split. Eight seeds (0--7) control independent repeats of each method and game. After the prescribed budget the policy is frozen, each seed plays all 64 training and all 32 test instances once, and evaluation never updates the table or the weights. The reward and metric tables report means and sample standard deviations over the eight seed averages; percentages are in percentage points on the same 32 held-out instances.

\begin{table}[H]
\centering
\caption{Game-specific test metric on the five puzzles and navigation games, with standard deviations over eight seeds. Percentages are reported in percentage points. The metric is not comparable across columns.}
\small
\setlength{\tabcolsep}{4pt}
\begin{tabular}{@{}lccccc@{}}
\toprule
& 2048 & Minesweeper & Sliding Tile & Cleaner & Maze \\
\cmidrule(lr){2-6}
Method & largest tile & safe cells (\%) & solved (\%) & floor cleaned (\%) & success (\%) \\
\midrule
\model{} MC-FIFO & $42.54_{\pm 12.80}$ & $12.60_{\pm 1.54}$ & $46.88_{\pm 17.44}$ & $34.64_{\pm 2.37}$ & $23.05_{\pm 4.99}$ \\
ExtraTrees & $36.47_{\pm 12.46}$ & $14.92_{\pm 1.69}$ & $54.30_{\pm 7.27}$ & $29.53_{\pm 1.83}$ & $17.58_{\pm 4.07}$ \\
KNN-TD & $5.48_{\pm 0.98}$ & $9.20_{\pm 0.75}$ & $0.39_{\pm 1.10}$ & $25.21_{\pm 2.45}$ & $11.72_{\pm 5.96}$ \\
DQN & $96.26_{\pm 31.77}$ & $6.87_{\pm 2.92}$ & $35.16_{\pm 17.26}$ & $32.03_{\pm 1.41}$ & $25.39_{\pm 8.91}$ \\
Rainbow & $10.09_{\pm 4.93}$ & $6.43_{\pm 0.81}$ & $0.00_{\pm 0.00}$ & $21.86_{\pm 2.19}$ & $26.56_{\pm 3.34}$ \\
PPO & $3.88_{\pm 0.77}$ & $3.05_{\pm 0.91}$ & $0.00_{\pm 0.00}$ & $18.34_{\pm 4.30}$ & $15.63_{\pm 3.74}$ \\
TRPO & $8.62_{\pm 4.15}$ & $7.21_{\pm 1.63}$ & $12.11_{\pm 12.44}$ & $19.51_{\pm 5.19}$ & $21.48_{\pm 6.35}$ \\
Random Actions & $105.75_{\pm 9.81}$ & $13.28_{\pm 1.90}$ & $2.34_{\pm 2.21}$ & $6.83_{\pm 0.66}$ & $39.45_{\pm 6.46}$ \\
\bottomrule
\end{tabular}
\label{tab:game-metric-puzzles}
\end{table}

\begin{table}[H]
\centering
\small
\setlength{\tabcolsep}{4pt}
\caption{Game-specific test metric on the arcade games, MiniGrid FourRooms, and Donkey Warren, with standard deviations over eight seeds. Donkey progress is the highest simulator-reported track progress reached during each drive, averaged over the 32 held-out drives.}
\begin{tabular}{@{}lccccc@{}}
\toprule
& Tetris & Snake & PacMan & MiniGrid & Donkey \\
\cmidrule(lr){2-6}
Method & lines cleared & survival (decisions) & pellets (\%) & success (\%) & progress (\%) \\
\midrule
\model{} MC-FIFO & $0.88_{\pm 0.32}$ & $21.43_{\pm 4.06}$ & $15.82_{\pm 5.24}$ & $30.08_{\pm 15.93}$ & $70.25_{\pm 16.02}$ \\
ExtraTrees & $0.72_{\pm 0.24}$ & $28.64_{\pm 5.41}$ & $13.13_{\pm 2.17}$ & $27.34_{\pm 13.13}$ & $25.83_{\pm 6.91}$ \\
KNN-TD & $0.12_{\pm 0.13}$ & $44.12_{\pm 32.83}$ & $5.35_{\pm 2.47}$ & $7.42_{\pm 4.40}$ & $15.51_{\pm 0.02}$ \\
DQN & $0.64_{\pm 0.13}$ & $97.98_{\pm 19.19}$ & $5.46_{\pm 0.40}$ & $47.27_{\pm 11.38}$ & $10.41_{\pm 5.64}$ \\
Rainbow & $0.29_{\pm 0.19}$ & $61.42_{\pm 13.80}$ & $8.24_{\pm 3.59}$ & $16.02_{\pm 19.08}$ & $92.42_{\pm 10.07}$ \\
PPO & $0.04_{\pm 0.09}$ & $36.61_{\pm 4.48}$ & $2.32_{\pm 0.16}$ & $62.50_{\pm 14.94}$ & $10.43_{\pm 8.87}$ \\
TRPO & $0.26_{\pm 0.15}$ & $56.76_{\pm 11.17}$ & $4.10_{\pm 1.53}$ & $23.44_{\pm 17.12}$ & $94.47_{\pm 5.94}$ \\
Random Actions & $0.05_{\pm 0.04}$ & $7.82_{\pm 1.02}$ & $1.97_{\pm 0.10}$ & $15.63_{\pm 3.74}$ & $0.0034_{\pm 0.0093}$ \\
\bottomrule
\end{tabular}
\label{tab:game-metric-arcade}
\end{table}

\FloatBarrier

\FloatBarrier

\subsection{EEG Decoding}
\label{app:bci}

\paragraph{Data and predictive interface.}
We use dataset-specific processed EEG splits. A trial is represented as $e\in\mathbb R^{C\times T}$, or equivalently as $C\times S\times P$ stored samples with $T=SP$. A fixed, class-balanced subset of training trials supplies the labeled context. Test trials supply query features. Their labels are withheld from the predictor and used to compute evaluation metrics. We use $\ctx$, $\qry$, and the single-target schema $\delta$ as defined in Section~\ref{sec:notation}. A tabulation may expand one trial into multiple feature rows; the trial label is repeated over its context rows, and query probabilities are aggregated back to one prediction per original trial.

\paragraph{Implemented representations.}
The 25 conditions include waveform, per-trial normalization, Fourier magnitude, PCA, covariance/tangent-space, regional, temporal-view, and one-versus-rest constructions, including their implemented compositions. Operators can be composed: for example, \texttt{norm\_trial\_riemann} normalizes a trial before constructing its Riemannian features, and \texttt{fft\_riemann} constructs those features from Fourier magnitudes. Metric- and protocol-based routing selects the tabulation for each task from this candidate set.

In \texttt{norm\_trial}, the mean and population variance are computed over all channel--time entries of each trial, with denominator $\sqrt{\sigma^2(e)+10^{-8}}$. In \texttt{fft}, magnitude rFFT is computed separately within each stored length-$P$ window and divided by $P$ before concatenation. In \texttt{fft\_channel}, the windows are first concatenated within each channel, and magnitude rFFT is taken over the full length $T$ and divided by $T$. Regional constructions append pooled pseudo-channels; temporal constructions produce additional rows. Covariance features use OAS shrinkage~\citep{chen2010oas} and numerical SPD stabilization followed by a tangent-space transform related to Riemannian EEG representations~\citep{barachant2012riemannian}. The reference and any PCA projection are fitted on training-side data and reused unchanged for queries. One-versus-rest conditions fit one contextual binary classifier per class, normalize the positive-class scores, and then apply the same trial-level view aggregation when required.

\paragraph{Frozen inference and selection scope.}
All runs use the same S3 classifier checkpoint, eight ensemble members, at most 1,000 columns per member, data seed 42, and model base seed 0. The predictor's parameters remain fixed, with one complete-test evaluation per condition. The ten-dataset evaluation uses the fixed tabulations listed in Table~\ref{tab:eeg-retro}. For six datasets, all 25 tabulations in Table~\ref{tab:eeg-tabulations} were subsequently evaluated on the complete test split. These 150 conditions include six reused fixed-configuration results; together with the four other datasets they give 154 distinct evaluated conditions. The additional tabulation reported for each of the six datasets is selected by metric- and protocol-based routing. Support budgets can differ across tabulations, so comparisons can also reflect context-size differences.

\begin{table}[H]
\centering
\small
\caption{The 25 tabulations, grouped by dominant construction family. Families overlap: a name such as \texttt{riemann\_region} belongs both to the covariance and regional families.}
\label{tab:eeg-tabulations}
\begin{tabularx}{\linewidth}{@{}l>{\raggedright\arraybackslash}X@{}}
\toprule
Family & Tabulation names \\
\midrule
Raw / normalized & \texttt{raw}, \texttt{norm\_trial}, \texttt{norm\_trial\_ovr}, \texttt{norm\_trial\_riemann} \\
Spectral & \texttt{fft}, \texttt{fft\_channel}, \texttt{fft\_riemann}, \texttt{fft\_riemann\_region} \\
Covariance / Riemannian & \texttt{riemann}, \texttt{riemann\_patch}, \texttt{riemann\_region}, \texttt{riemann\_region\_patch}, \texttt{fft\_riemann}, \texttt{norm\_trial\_riemann}, \texttt{multiview\_riemann}, \texttt{ovr\_riemann}, \texttt{ovr\_max\_riemann} \\
Multi-view / temporal & \texttt{multiview}, \texttt{multiview\_ext}, \texttt{multiview\_ovr}, \texttt{multiview\_region}, \texttt{multiview\_riemann}, \texttt{multiview\_ext\_riemann}, \texttt{multiview\_riemann\_region} \\
Regional & \texttt{region}, \texttt{riemann\_region}, \texttt{riemann\_region\_patch}, \texttt{multiview\_region}, \texttt{multiview\_riemann\_region} \\
One-versus-rest & \texttt{ovr}, \texttt{ovr\_max}, \texttt{ovr\_riemann}, \texttt{ovr\_max\_riemann}, \texttt{multiview\_ovr}, \texttt{norm\_trial\_ovr} \\
Other & \texttt{pca} \\
\bottomrule
\end{tabularx}
\end{table}

\paragraph{The role of the input representation.}
Different tabulations expose different properties of the signal. Raw or normalized waveforms retain temporal structure; channel-wise Fourier magnitudes emphasize spectral content; and covariance-based tangent-space features encode cross-channel relationships. Regional pooling incorporates electrode groupings, while multiple temporal views allow evidence from different parts of a trial to contribute to the same prediction. Some configurations combine these operations or use one-versus-rest inference. These transformations change the input representation and the evidence presented through context, not the pretrained Lattice parameters.

We evaluate a fixed tabulation on each of ten datasets using eight ensemble members and a maximum of 1,000 feature columns per member. Their mean balanced accuracy is 69.99\% (Table~\ref{tab:eeg-retro}). For six datasets, we additionally evaluate 25 tabulations under the same inference configuration.

The routed representation varies by dataset. In the six-dataset representation study, normalized trials attain 43.92\% on BCIC-IV-2a and 57.35\% on PhysioNet-MI; spectral Riemannian features reach 68.53\% on BCIC2020-3, and PCA reaches 43.67\% on FACED. On MentalArithmetic, regional multi-view features achieve 85.76\%, while Riemannian features reach 95.16\% on Mumtaz2016. For CHB-MIT, HMC, ISRUC, and Siena, Table~\ref{tab:eeg-retro} reports the evaluated fixed tabulation; a 25-method sweep is not available for these four datasets.

\begin{table}[!htbp]
\centering
\small
\caption{EEG balanced accuracy on ten datasets. The fixed tabulation is evaluated for every dataset; an additional tabulation selected from 25 candidates through metric- and protocol-based routing is reported for six datasets. The mean weights the ten fixed-configuration results equally.}
\label{tab:eeg-retro}
\setlength{\tabcolsep}{4pt}
\begin{tabular}{@{}llrll@{}}
\toprule
Dataset & Fixed tabulation & BAcc (\%) & Routed tabulation & BAcc (\%) \\
\midrule
BCIC-IV-2a & \texttt{norm\_trial} & 43.92 & \texttt{norm\_trial} & 43.92 \\
BCIC2020-3 & \texttt{fft\_riemann} & 68.53 & \texttt{fft\_riemann} & 68.53 \\
CHB-MIT & \texttt{multiview\_ext\_riemann} & 84.77 & --- & --- \\
FACED & \texttt{pca} & 43.67 & \texttt{pca} & 43.67 \\
HMC & \texttt{fft\_channel} & 65.98 & --- & --- \\
ISRUC & \texttt{fft\_channel} & 70.19 & --- & --- \\
MentalArithmetic & \texttt{multiview\_region} & 85.76 & \texttt{multiview\_region} & 85.76 \\
Mumtaz2016 & \texttt{norm\_trial\_riemann} & 92.96 & \texttt{riemann} & 95.16 \\
PhysioNet-MI & \texttt{raw} & 56.80 & \texttt{norm\_trial} & 57.35 \\
siena & \texttt{riemann\_patch} & 87.32 & --- & --- \\
\midrule
Mean (fixed) & --- & 69.99 & --- & --- \\
\bottomrule
\end{tabular}
\end{table}

Table~\ref{tab:eeg-input-sizes} distinguishes original trials, expanded rows and feature dimensionality for the fixed representations. For example, the MentalArithmetic multi-view regional configuration expands 672 labeled trials into 3,360 backend rows with 9,800 feature columns before the per-member cap. Feature columns in the table are measured before the per-member cap of 1,000.

\begin{table}[!htbp]
\centering
\small
\caption{Input sizes for the ten fixed EEG configurations. Support trials count original labeled EEG trials; backend rows count their tabulated expansion. Rows per trial records the number of feature views. Feature columns are counted before the per-member cap of 1,000.}
\label{tab:eeg-input-sizes}
\begin{tabular}{@{}lrrrrr@{}}
\toprule
Dataset & Support trials & Backend rows & Rows per trial & Feature columns & Test trials \\
\midrule
BCIC-IV-2a & 2,476 & 2,476 & 1 & 17,600 & 1,152 \\
BCIC2020-3 & 4,095 & 4,095 & 1 & 2,080 & 750 \\
CHB-MIT & 430 & 8,170 & 19 & 136 & 16,964 \\
FACED & 4,095 & 4,095 & 1 & 2,000 & 1,932 \\
HMC & 3,660 & 3,660 & 1 & 12,004 & 23,871 \\
ISRUC & 2,460 & 2,460 & 1 & 18,006 & 8,700 \\
MentalArithmetic & 672 & 3,360 & 5 & 9,800 & 192 \\
Mumtaz2016 & 4,808 & 4,808 & 1 & 190 & 1,211 \\
PhysioNet-MI & 808 & 808 & 1 & 51,200 & 1,803 \\
Siena & 714 & 714 & 1 & 42,195 & 14,252 \\
\bottomrule
\end{tabular}
\end{table}

\paragraph{EEG decoder reference protocols.}

Tables~\ref{tab:eeg-domain} and~\ref{tab:eeg-domain-pretrained} report decoder reruns on the ten EEG datasets. Specialized models use task-specific supervised training, and EEG-specific pretrained models are fine-tuned on their downstream EEG tasks. BCIC2020-3 uses the competition's separate training, validation, and test partitions. The pretrained decoder runs use seed 42. Each dataset--method entry reports a single score, without across-seed standard deviations. The LaBraM rerun on CHB-MIT is unavailable because the physical channel coordinates required by the model were unavailable for the montage used in that run.

The ten datasets are BCIC-IV-2a~\citep{brunner2008graz}, PhysioNet-MI~\citep{schalk2009eegmmidb,schalk2004bci2000}, BCIC2020-3~\citep{jeong2022bcicompetition}, FACED~\citep{chen2023faced}, MentalArithmetic~\citep{zyma2019eegmat}, Mumtaz2016~\citep{mumtaz2016eegdata}, CHB-MIT~\citep{guttag2010chbmit}, Siena~\citep{detti2020siena}, ISRUC~\citep{khalighi2016isruc}, and HMC~\citep{alvarez2022hmcdataset}. BCIC2020-3 is the imagined-speech competition dataset described by Jeong et al.~\citep{jeong2022bcicompetition}. PhysioNet hosts EEGMMIDB and CHB-MIT~\citep{pollard2026physionet}.

Table~\ref{tab:eeg-external-macro} reports the ten-dataset aggregate comparison from \citet{cai2026eegcontext}, while Tables~\ref{tab:eeg-domain} and~\ref{tab:eeg-domain-pretrained} report dataset-level decoder reruns. The paper's Table~S3 gives complete per-dataset balanced accuracies for all eleven baselines, including 70.23\% for LaBraM on CHB-MIT; that entry is unavailable in the rerun table. For EEGNet on BCIC2020-3, the rerun reports 24.40\% and the paper reports 27.40\%.

\begin{table}[!htbp]
\centering
\small
\caption{Ten-dataset mean balanced accuracy and average rank of EEG baselines reported by \citet{cai2026eegcontext} (their Table~3).}
\label{tab:eeg-external-macro}
\begin{tabular}{@{}lrr@{}}
\toprule
Method & Mean BAcc (\%) & Mean rank \\
\midrule
EEGNet & 54.00 & 8.65 \\
ST-Transformer & 52.02 & 8.65 \\
ContraWR & 53.53 & 7.70 \\
CNN-Transformer & 49.15 & 7.60 \\
FFCL & 56.17 & 7.30 \\
SPaRCNet & 57.60 & 7.00 \\
EEGConformer & 59.05 & 6.90 \\
LaBraM & 58.31 & 6.70 \\
BIOT & 57.09 & 5.95 \\
CBraMod & 61.91 & 4.55 \\
CSBrain & 67.07 & 3.30 \\
\bottomrule
\end{tabular}
\end{table}

\FloatBarrier

\subsection{Algorithm Selection for SAT Solvers}
\label{app:sat-selection}

Both scenarios come from ASlib~\citep{bischl2016aslib}; their archived readmes attribute the data to the SATzilla project~\citep{xu2008satzilla}. The exact feature-extractor version is not recorded. We use repetition 1 and align features, run records, and status by the original instance identifier. The 50 features are those of the default \texttt{Pre/Basic/KLB/CG} steps, with features set to missing when a step or its dependency fails. For instance $i$ and solver $j$, the success label is $Q_{ij}=\mathbf{1}[\text{status}_{ij}=\text{ok} \land t_{ij}\le 5000]$ and the recorded cost is $C_{ij}=\min(t_{ij},5000)$. Instances solved during feature computation are removed (none in HAND, ten in INDU); instances where every solver fails are retained.

The fixed small-context round uses a frozen partition with support pools of 201 and 206 instances, held-out portions of 27 and 26, and test sets of 68 and 58. Three draws from each support pool supply nested contexts of size $K\in\{1,4,8,16,32,64\}$, so the 18 settings per scenario are repeated context samples rather than independent datasets. The second round merges all valid instances and draws $\lfloor0.4N\rfloor$ groups as context three times, giving 118/178 and 116/174 context--test splits; the first 64 context rows form a paired control. Round-one features use one frozen standard view fitted on the support pool; round-two features are re-fitted per episode on its own context (median imputation, standardization, clipping to $[-20,20]$), and test rows never contribute statistics.

ExtraTrees uses 32 trees and fits the solver success indicators jointly as numeric targets. The Lattice classifier uses eight ensemble members, native preprocessing, KV caching, and temperature 1.0. The Lattice regression comparator in Table~\ref{tab:sat-round1} uses the same binary success labels as scalar regression targets. Each candidate solver has its own target. When all context labels for a solver are identical, the predictor returns that constant. A fixed candidate order breaks score ties within each draw. The overall seed is 34{,}001, with per-request seeds derived from the episode and solver index.

For each budget $B\in\{1,10,30,100,300,1000,3000,5000\}$ seconds, the context labels are $Y^{(B)}_{ij}=Q_{ij}\mathbf{1}[C_{ij}\le B]$. We replay the selection of one solver per test instance. The score is $Y^{(B)}_{i\hat{j}_i}$ for the selected solver $\hat{j}_i$, and the post-hoc oracle scores $\max_j Y^{(B)}_{ij}$. Success rates weight test instances equally and then average across the three splits. The budget applies to the recorded solver runtime. Feature extraction, context acquisition, and predictor inference are outside that budget.

\begin{figure}[!htbp]
  \centering
  \includegraphics[width=\linewidth]{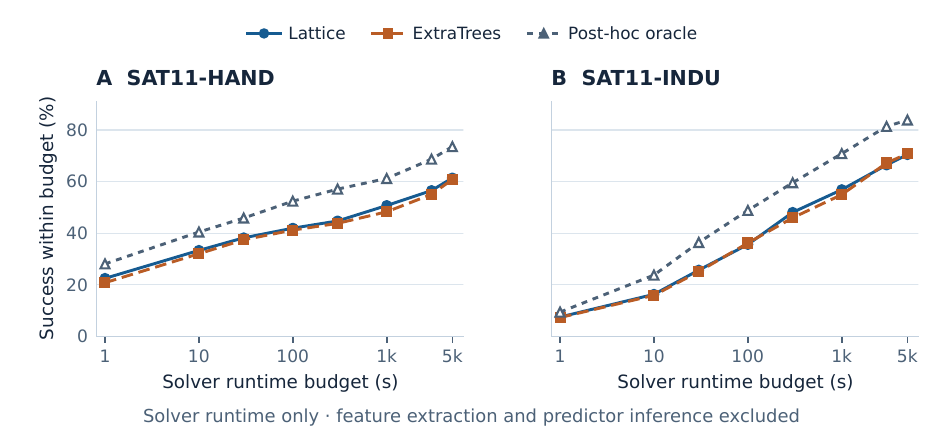}
  \caption{Solver-selection success on SAT11-HAND and SAT11-INDU across eight deadlines. Each point averages three held-out splits with 40\% labeled context. Success labels are reconstructed for each deadline. The post-hoc oracle counts instances solved by any candidate. The logarithmic horizontal axis measures solver runtime, excluding feature extraction and predictor inference.}
  \label{fig:sat-budget-pgf}
\end{figure}

\paragraph{Solver deadlines on the resplit test sets.}
We vary the solver deadline with the context fixed at 40\% in each of three resplits. This experiment uses the second-round train--test partition described above. At a 300-second deadline, Lattice and ExtraTrees achieve 44.76\% and 43.82\% on HAND, and 48.08\% and 45.98\% on INDU. The corresponding post-hoc oracle rates are 57.12\% and 59.58\%. Figure~\ref{fig:sat-budget-pgf} and Table~\ref{tab:sat-budget} report all eight deadlines.

\begin{table}[H]
\centering
\caption{Success rate (\%) within a solver time budget $B$ at 40\% context, averaged over three splits. Labels are rebuilt from the context's recorded runtimes for each budget, so the selected solver can change with $B$. The oracle is the post-hoc upper bound given by the fraction of test instances for which at least one candidate solver succeeds within $B$.}
\label{tab:sat-budget}
\small
\setlength{\tabcolsep}{4pt}
\begin{tabular}{@{}rrrrrrr@{}}
\toprule
& \multicolumn{3}{c}{SAT11-HAND} & \multicolumn{3}{c}{SAT11-INDU} \\
\cmidrule(lr){2-4}\cmidrule(lr){5-7}
$B$ (s) & \model{} & ExtraTrees & Oracle & \model{} & ExtraTrees & Oracle \\
\midrule
1 & 22.47 & 20.79 & 28.09 & 7.47 & 7.28 & 9.39 \\
10 & 33.33 & 32.02 & 40.45 & 16.28 & 15.90 & 23.75 \\
30 & 38.20 & 37.45 & 45.88 & 25.67 & 25.10 & 36.40 \\
100 & 41.95 & 41.20 & 52.43 & 35.63 & 36.21 & 48.85 \\
300 & 44.76 & 43.82 & 57.12 & 48.08 & 45.98 & 59.58 \\
1000 & 50.75 & 48.31 & 61.24 & 56.90 & 54.98 & 70.88 \\
3000 & 56.55 & 55.06 & 68.73 & 66.48 & 67.24 & 81.42 \\
5000 & 61.42 & 60.86 & 73.60 & 70.50 & 70.88 & 83.91 \\
\bottomrule
\end{tabular}
\end{table}

\paragraph{Context size and selector comparisons.}
We first vary the number of labeled formulas available to each solver-specific predictor. Under a 5,000-second cutoff, averaging the six context sizes from 1 to 64 over three draws per size, Lattice achieves 55.88\% success on HAND and 64.08\% on INDU, compared with 52.61\% and 60.82\% for ExtraTrees (Table~\ref{tab:sat-round1}). Both methods coincide at one labeled example under the constant-label rule; differences emerge as more context becomes available. A separate paired-resplit study compares 64 labeled rows with a 40\% context on matched test instances. The larger context raises HAND success by 3.18 percentage points, whereas INDU records 71.26\% at 64 rows and 70.50\% at 40\% context. %

\begin{table}[!htbp]
\centering
\caption{Algorithm selection on SAT11-HAND and SAT11-INDU under the fixed small-context protocol. Entries are mean solver success rates (\%) over 18 settings (context sizes $K\in\{1,4,8,16,32,64\}$ with three draws) on fixed test sets of 68 and 58 instances. The evaluated selectors share context rows, test instances, candidate order, and features. The post-hoc oracle counts a test instance as solved if at least one candidate solver succeeds within 5{,}000 seconds.}
\label{tab:sat-round1}
\small
\setlength{\tabcolsep}{5pt}
\begin{tabular}{@{}lrr@{}}
\toprule
Method & SAT11-HAND & SAT11-INDU \\
\midrule
\model{} (classification, eight views) & \textbf{55.88} & \textbf{64.08} \\
Lattice (regression) & 52.86 & 62.84 \\
ContextMean & 45.83 & 61.97 \\
1-NN & 49.10 & 58.81 \\
5-NN & 49.84 & 61.21 \\
Ridge & 48.04 & 60.82 \\
ExtraTrees & 52.61 & 60.82 \\
\midrule
Oracle upper bound & 79.41 & 82.76 \\
\bottomrule
\end{tabular}
\end{table}

\begin{table}[!htbp]
\centering
\caption{Enlarging the context on paired test instances. Each scenario uses the same test split, candidate set, and instance order at 64 labeled rows and at 40\% of the valid instances; $\Delta$ is the mean paired difference in success rate (percentage points). Values average three random splits.}
\label{tab:sat-context}
\small
\setlength{\tabcolsep}{5pt}
\begin{tabular}{@{}lrrrrrr@{}}
\toprule
& \multicolumn{3}{c}{SAT11-HAND} & \multicolumn{3}{c}{SAT11-INDU} \\
\cmidrule(lr){2-4}\cmidrule(lr){5-7}
Method & 64 & 40\% & $\Delta$ & 64 & 40\% & $\Delta$ \\
\midrule
\model{} & 58.24 & \textbf{61.42} & $+3.18$ & 71.26 & 70.50 & $-0.77$ \\
ContextMean & 45.13 & 48.88 & $+3.75$ & 68.01 & 69.35 & $+1.34$ \\
1-NN & 52.62 & 55.43 & $+2.81$ & 67.62 & 67.43 & $-0.19$ \\
5-NN & 55.24 & 58.43 & $+3.18$ & 67.05 & 68.58 & $+1.53$ \\
Ridge & 57.87 & 59.36 & $+1.50$ & 68.20 & 69.73 & $+1.53$ \\
ExtraTrees & 60.11 & 60.86 & $+0.75$ & 68.58 & 70.88 & $+2.30$ \\
\bottomrule
\end{tabular}
\end{table}

\FloatBarrier

\subsection{Causal Effect Estimation}
\label{app:causal-effects}

IHDP has 100 realizations with 25 covariates and 672 training and 75 test individuals each. The single-outcome S-learner uses observed treatment as a 26th input and factual outcomes as labels. For PEHE, the 672 training rows form context and both treatment values are queried for each test individual; the per-realization root mean squared error against simulated conditional effects is averaged across realizations. For sample ATE, all 747 individuals and their factual outcomes form context, and the predicted treatment differences are averaged over those same individuals. For each realization, we compute the reference sample ATE by subtracting each individual’s simulated control mean from their simulated treatment mean and averaging these differences over all 747 individuals.

The literature baselines in Table~\ref{tab:causal-effects} include TARNet~\citep{shalit2017tarnet}, DragonNet~\citep{shi2019dragonnet}, BART~\citep{chipman2010bart}, and generalized random forests~\citep{athey2019grf}. The T-Learner~\citep{kunzel2019metalearners} and
X-Learner~\citep{kunzel2019metalearners} are meta-learners. CausalPFN reports using EconML~\citep{pywhy2024econml} for the DA-Learner, Forest DML, and Forest DR Learner; DML~\citep{chernozhukov2018dml} and doubly robust learning~\citep{kennedy2023dr} provide method background. Its RA-Net uses regression-adjustment methods~\citep{curth2021metalearners} implemented in CATENets~\citep{curth2022catenets}. The reported literature scores are taken from CausalPFN~\citep{balazadeh2025causalpfn}.

For a realization, the PEHE call has a $672\times26$ context feature matrix, 672 factual outcome labels, and a $150\times26$ query matrix. Its 150 scalar predictions form 75 pairs, one for each test individual. The full-sample ATE call instead uses $747\times26$ context features and 1,494 query rows. The latter is an estimate for the observed sample and uses its factual outcomes as context; it is a separate task from held-out PEHE.

\FloatBarrier

\FloatBarrier
\subsection{Black-Box Optimization}
\label{app:bbo}

The acquisition harness uses a common \([0,1]^d\) encoding. It draws a candidate pool and scores it in a batch. It draws acquisition seeds without replacement with softmax weights from the expected improvement scores, then refines the seed coordinates by gradient ascent on the acquisition objective. It re-scores the refined candidates, evaluates the highest-ranked batch with the benchmark objective, and appends the returned values. On BBOB the Lattice surrogate uses the Plus acquisition configuration and rank-transformed observed targets. On HPO-B it uses normalized accuracy as the target. Each classical baseline uses its own Nevergrad ask/tell rule. The recorded baselines include random search~\citep{bergstra2012random}, Nevergrad's OnePlusOne, and TwoPointsDE. The HPO-B benchmark~\citep{arango2021} provides five fixed starting configurations per test task and initialization seed.

On BBOB the gap after an evaluation is \((f_{\mathrm{best}}-f^\star)/\lvert f^\star\rvert\), where \(f_{\mathrm{best}}\) is the incumbent and \(f^\star\) is the optimum provided by COCO. The archive averages the smallest \(\lceil 0.9N\rceil\) final gaps among the \(N\) tasks in each group. The pooled estimate trims across all 72 tasks directly. On HPO-B, final regret is \(1-\max_t y_t\) for the benchmark's normalized response \(y_t\in[0,1]\). Continuous and discrete runs query different response functions and are aggregated within each mode. Each entry in Table~\ref{tab:bbo} covers all 86 pairs per mode.

\begin{figure}[H]
  \centering
  \includegraphics[width=.7\linewidth]{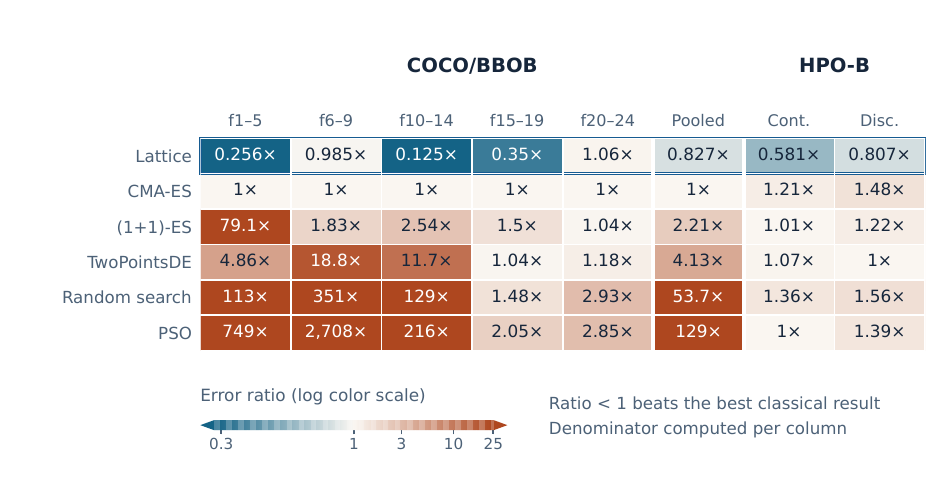}
  \caption{Final error relative to the best of five classical optimizers in each column. A ratio below one favors the displayed method. Columns use the BBOB trimmed relative gap or HPO-B normalized regret. Color has a log-ratio scale centered at one and saturates at the displayed bounds. Annotations give the actual ratios. The target-attainment figure reports budget use separately.}
  \label{fig:bbo-endpoint-quality}
\end{figure}

\begin{figure}[!htbp]
  \centering
  \includegraphics[width=0.7\linewidth]{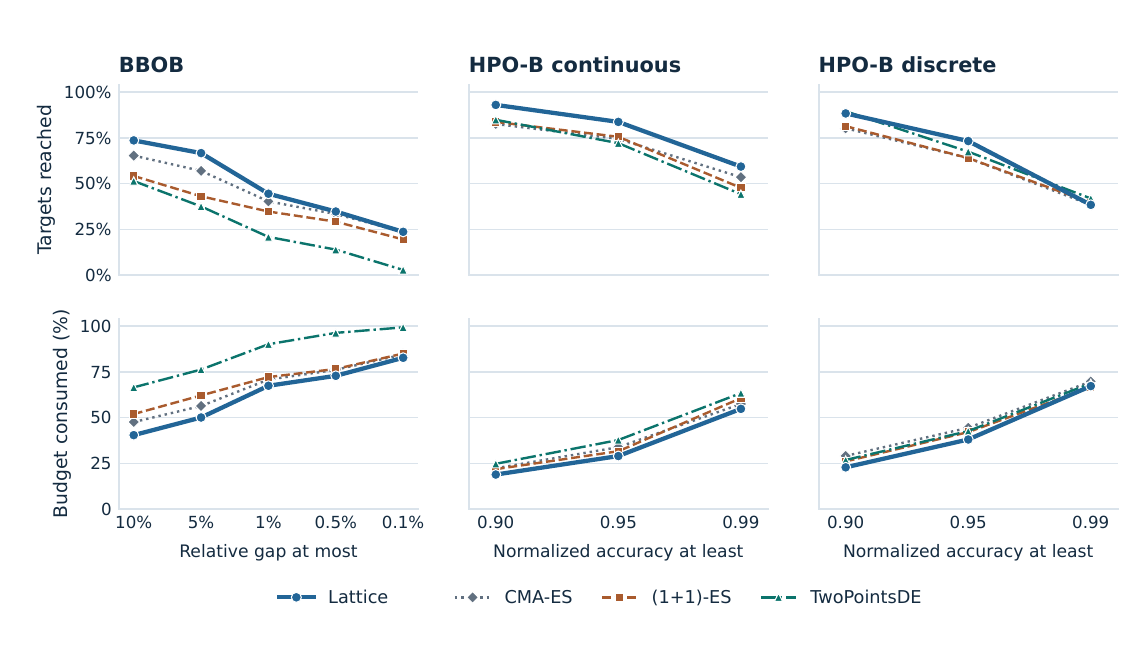}
  \caption{Target attainment and capped evaluation budgets on COCO/BBOB and HPO-B. Top: fraction of tasks reaching each target within the evaluation budget. Bottom: mean evaluations to first attainment, charging unsuccessful tasks the full budget. BBOB uses 72 tasks with $100d$ evaluations each; each HPO-B mode contains 86 tasks with 100 evaluations per task.}
  \label{fig:bbo-targets}
\end{figure}

Figure~\ref{fig:bbo-targets} reports the task fraction reaching each threshold and the mean capped evaluation budget. BBOB thresholds are relative gaps of 10\%, 5\%, 1\%, 0.5\%, and 0.1\%. HPO-B thresholds are normalized accuracies of 0.90, 0.95, and 0.99. A task that reaches the target contributes the first evaluation index. One that does not reach it contributes its full budget. The archive calls this quantity ERT and reports it as a percentage of \(100d\) on BBOB and in evaluations out of 100 on HPO-B.

\end{document}